\documentclass[11pt,a4paper]{article}
\usepackage{arxiv-style}
\usepackage{needspace}

\usepackage{array}
\newcolumntype{L}{>{\raggedright\arraybackslash}X}
\colorlet{tableaccent}{papertint}
\newcommand{\papertablestyle}{%
  \small\renewcommand{\arraystretch}{1.12}%
  \setlength{\tabcolsep}{5pt}}

\newif\ifpaperschematic
\paperschematictrue

\usepackage{tikz}
\definecolor{paperCalloutRed}{HTML}{EF252B}
\tikzset{
  paperCallout/.style={draw=black,line width=2.1pt,
    postaction={draw=paperCalloutRed,line width=1.2pt}},
  paperMissingCallout/.style={paperCallout,dash pattern=on 3pt off 2pt}
}
\usepackage{graphicx}
\usepackage{multirow}
\usepackage{array}
\newcolumntype{N}[1]{>{\centering\arraybackslash}p{#1}}
\newcolumntype{Y}{>{\centering\arraybackslash}X}
\newcolumntype{R}{>{\raggedleft\arraybackslash}X}
\newlength{\cropa}\newlength{\cropb}\newlength{\cropc}\newlength{\cropd}
\newcommand{\cropcell}[9]{%
  \setlength{\cropa}{\dimexpr#4bp*#2/#3\relax}%
  \setlength{\cropb}{\dimexpr\numexpr#8-#5-#7\relax bp*#2/#3\relax}%
  \setlength{\cropc}{\dimexpr\numexpr#4+#6\relax bp*#2/#3\relax}%
  \setlength{\cropd}{\dimexpr\numexpr#8-#5\relax bp*#2/#3\relax}%
  \edef\cropopt{viewport=\the\cropa\space\the\cropb\space\the\cropc\space\the\cropd,clip,width=#9}%
  \expandafter\includegraphics\expandafter[\cropopt]{#1}}

\colorlet{oursbg}{papertint}
\newcommand{\metric}[1]{\makebox[\linewidth][c]{#1}}

\makeatletter
\newcommand{\paperOursRow}{\noalign{\begingroup\color{oursbg}%
  \hrule height\dimexpr\ht\@arstrutbox+\dp\@arstrutbox\relax
  \kern-\dimexpr\ht\@arstrutbox+\dp\@arstrutbox\relax\endgroup}}
\makeatother

\newcommand{\paperbest}[1]{\textcolor{paperink}{\textbf{#1}}}
\newcommand{\oursmethod}[1]{\textcolor{paperlink}{\textbf{#1}}}

\newcommand{\paperemph}[1]{\textcolor{paperlink}{\textbf{#1}}}

\newmarks\paperpromptmarks
\newcommand{\paperpromptname}{}
\newcommand{\paperpromptstart}[1]{%
  \gdef\paperpromptname{#1}%
  \marks\paperpromptmarks{#1}}
\newcommand{\paperprompthead}{%
  \begingroup
  \edef\paperpromptfirst{\firstmarks\paperpromptmarks}%
  \edef\paperpromptprevious{\topmarks\paperpromptmarks}%
  \ifx\paperpromptfirst\empty\else
    \enspace | \enspace\paperpromptfirst
    \ifx\paperpromptfirst\paperpromptprevious\space(continued)\fi
  \fi
  \endgroup}
\makeatletter
\lst@AddToHook{EveryLine}{%
  \ifx\paperpromptname\@empty\else
    \vadjust{\marks\paperpromptmarks{\paperpromptname}}%
  \fi}
\makeatother

\arrayrulecolor{black!65}

\newcommand{\papername}{Drift Rehearsal}
\newcommand{\papersubtitle}{Learning Error Compensation\\for Multi-Turn Image Editing}

\newcommand{\paperauthors}{Jiwei Zhu$^{1}$\quad Jinyang Li$^{1}$\quad Bing Su$^{2}$\quad Fengyuan Piao$^{1}$\\[3pt]
Baoyan Zhuang$^{1}$\quad Pengda Qin$^{1}$\quad Yue Ma$^{2}$\quad Wei Xu$^{1}$}
\newcommand{\paperaffiliations}{$^{1}$Tencent\quad $^{2}$Tsinghua University}
\newcommand{\paperlinks}{}

\hypersetup{pdftitle={Drift Rehearsal: Learning Error Compensation for Multi-Turn Image Editing},pdfauthor={Jiwei Zhu, Jinyang Li, Bing Su, Fengyuan Piao, Baoyan Zhuang, Pengda Qin, Yue Ma, Wei Xu},pdfsubject={Multi-turn image editing}}
\newcommand{\teaserasset}{figs/teaser.png}
\newcommand{\motivationasset}{figs/motivation.pdf}
\begin{document}
\pdfbookmark[0]{Drift Rehearsal}{title}
\makepapertitle
\begin{abstract}
In multi-turn image editing, repeatedly modifying generated outputs can degrade image appearance and erase earlier edits. Paired training starts each edit from a reference image, giving the editor little exposure to the deviations it encounters in its own outputs. We introduce \paperemph{Drift Rehearsal} to train the editor on both perturbed reference inputs and its own editing histories. Error-Recycling Compensatory Editing (ERCE) perturbs the reference input with recycled prediction residuals and retains the original edit target to supervise both the requested change and compensation for the perturbation. The same perturbed image conditions the edit and, for some samples, supplies the noised latent state, exposing input deviations during denoising. In a second stage, we continue ERCE and add Student-Rollout DMD, distilling the distribution of fully sampled student outputs at each turn under guidance from a teacher conditioned on the source image and accumulated instructions. We introduce \paperemph{MTER-Bench}, which tracks the requirements that remain in effect across 1,200 instructions in 100 twelve-turn editing chains. Drift Rehearsal achieves 55\% twelve-turn cumulative success on MTER-Bench, improving on Qwen-Image-Edit by 43 percentage points, with additional gains on MSE-Benchmark and LME-Bench.
Project repository: \url{https://github.com/ZhuJiwei111/Drift-Rehearsal}.
\end{abstract}

\vspace{6pt}
\begin{center}
\includegraphics[width=\textwidth]{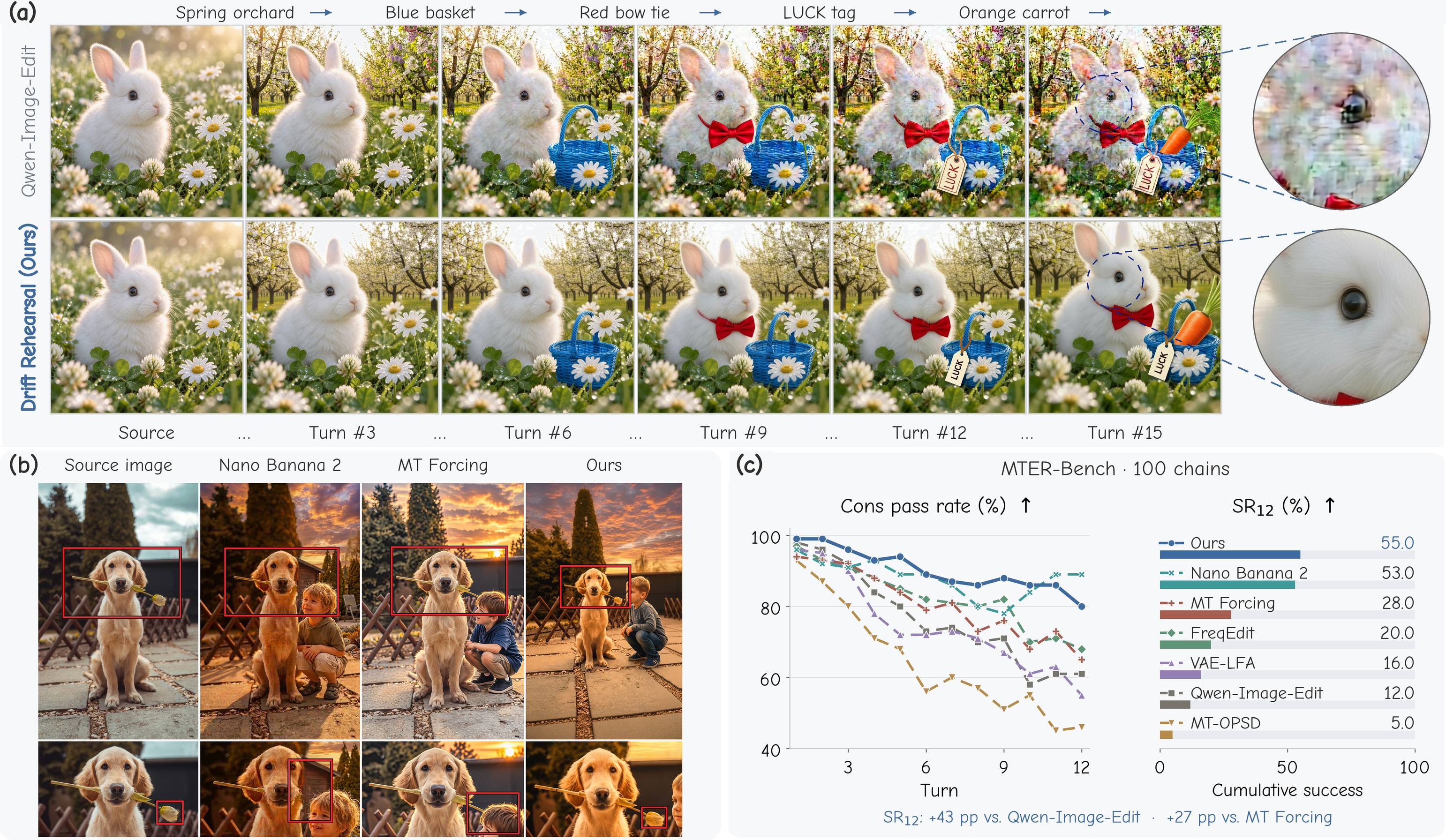}\par
\captionsetup{hypcap=false}
\captionof{figure}{\textbf{Appearance retention and multi-turn reliability.}
(a) Fifteen-turn editing. (b) Five successive edits: zoom out, warm evening lighting, extend right, add a boy, and sunset clouds. Boxes highlight ear and flower regions.
(c) MTER-Bench Cons and SR$_{12}$ (\%).}
\label{fig:teaser}
\end{center}
\clearpage
\section{Introduction}
\label{sec:intro}

Image creation often involves a sequence of related edits. Instruction-based image editing lets users specify changes in natural language \cite{brooks2022instructpix2pix}, and multi-turn editing lets them refine the scene, the subject's appearance, and local details in response to intermediate results \cite{zhang2023magicbrush,qu2025vincie}. Each turn must follow the current instruction while preserving earlier edits that still apply and other content unaffected by the request.

Recursive editing can degrade colors, textures and local detail (Fig.~\ref{fig:teaser}a), or unintentionally alter or remove entities and attributes that should persist (Fig.~\ref{fig:teaser}b). Each output becomes the next input, allowing deviations to persist into later edits. Even a local edit must fulfill the current request while preserving earlier content that remains valid.

\begin{figure}[htbp]
    \centering
    \includegraphics[width=\linewidth]{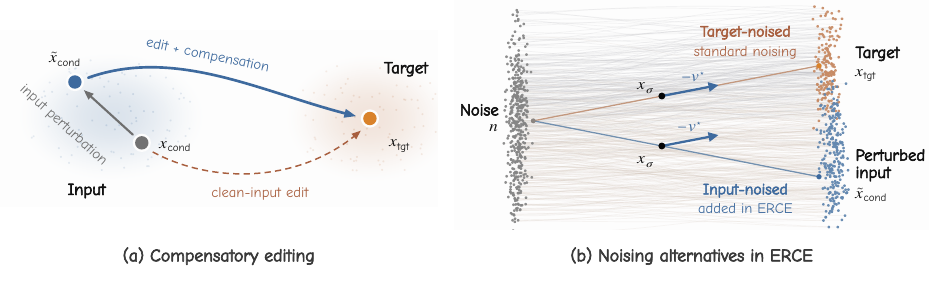}
    \caption{\textbf{Constructing a compensatory edit.} (a) Reaching the edit target from the perturbed input requires both the requested edit and compensation for the input deviation. (b) ERCE noises either the target latent or the perturbed input latent, using the same reference velocity label in both branches.}
    \label{fig:motivation}
\end{figure}

Inference-time correction methods such as FreqEdit and VAE-LFA mitigate multi-turn drift by preserving information from the input image \cite{zhou2025multiturn,liao2025freqedit,wang2026vaelfa}, but may also limit requested changes in structure or appearance (Supplementary \mbox{Sec.~A.2}). During training, paired supervision on reference trajectories provides explicit per-turn targets, while teacher supervision on generated histories lets students learn from inputs they produce themselves. MT-OPSD constructs self-generated inputs using instructions to keep images unchanged \cite{zhao2026mtopsd}, but these operations produce different patterns of deviation from actual edits (Supplementary \mbox{Sec.~A.3}). ACEdit and MT Forcing generate student histories by following edit instructions and use a teacher to provide distributional supervision. MT Forcing also uses paired supervision on reference trajectories to encourage cross-turn consistency \cite{dorfman2026acedit,chen2026mtforcing}. Conventional paired training takes the reference image before an edit as input and uses the reference result for the current instruction as its target. At inference time, the editor applies each new instruction to its own previous output, which may already contain deviations introduced by earlier edits.

We propose \paperemph{Drift Rehearsal}, which trains a multi-turn editor on reference edit pairs and on the student's own editing histories. In \paperemph{Error-Recycling Compensatory Editing (ERCE)}, we use error replay \cite{li2025svi} to perturb the reference input latent with prediction residuals from earlier training steps. The resulting image conditions the edit, and the reference edit target for the current instruction stays fixed. Reaching this target from the perturbed input requires both the requested edit and compensation for the input deviation (Fig.~\ref{fig:motivation}a). For a subset of samples, we add noise to the latent of the same perturbed image in place of the reference target latent, so the deviation also enters the state to be denoised (Fig.~\ref{fig:motivation}b). The second stage continues ERCE and adds \paperemph{Student-Rollout DMD}. The student follows a sequence of instructions by editing its own outputs. At each turn, distribution matching distillation supervises the endpoint of the full sampling trajectory using a teacher conditioned on the source image and the instructions accumulated so far \cite{yin2024dmd,chen2026mtforcing,dorfman2026acedit}. Inference follows the editor's native procedure.

Our main contributions are as follows.
\begin{itemize}[label=\textcolor{paperlink}{\textbullet}]
    \item \paperemph{Drift Rehearsal.} We turn reference edit pairs into compensatory editing tasks by perturbing the input while preserving the original edit target. As the student edits its own outputs, we apply distillation at each sampling endpoint to optimize the edit result that subsequent turns inherit.
    \item \paperemph{MTER-Bench.} Our Multi-Turn Editing Reliability Benchmark tracks the requirements that still apply at each turn across 100 twelve-turn chains comprising 1,200 English instructions, allowing separate checks of current instruction following and retention of earlier edits.
    \item \paperemph{Multi-turn editing reliability.} On MTER-Bench, Drift Rehearsal raises twelve-turn cumulative success from 12\% with Qwen-Image-Edit to 55\% (Fig.~\ref{fig:teaser}c). It also improves final-turn cumulative success on MSE-Benchmark and LME-Bench.
\end{itemize}

\section{Related Work}
\label{sec:related_work}

\noindent\paperemph{From instruction-based editing to preservation across turns.}
Early diffusion methods guide edits by adding noise to the source image and denoising it~\cite{meng2021sdedit} or by controlling cross-attention~\cite{hertz2022prompttoprompt}. Instruction-based editors learn to follow natural-language requests from synthetic edit pairs and multi-task supervision~\cite{brooks2022instructpix2pix,sheynin2023emuedit} and use multimodal representations to interpret images and instructions~\cite{liu2025step1xedit,blackforestlabs2025kontext,wu2025qwenimage}. Successive edits must also preserve earlier changes. Inference-time methods mitigate drift through inversion and trajectory control~\cite{zhou2025multiturn}, high-frequency information from reference velocities~\cite{liao2025freqedit}, or alignment of low-frequency latent statistics across turns~\cite{wang2026vaelfa}. Other methods model editing histories as interleaved image--text sequences~\cite{qu2025vincie} or combine source-image anchoring with memory of past edits to preserve the subject~\cite{xu2026anchoredit}.

\noindent\paperemph{Training with deviations in generated inputs.}
MT-OPSD uses identity instructions to construct inputs for on-policy self-distillation. The generated image itself serves as the target for preservation, while teacher velocities supervise instruction-based editing~\cite{zhao2026mtopsd}. ACEdit and MT Forcing roll out the student along edit instructions and use distribution matching distillation~\cite{yin2024dmd,yin2024dmd2}. ACEdit conditions its teacher and auxiliary editor on the source image and a compound instruction, and supervises the student with the difference between their scores~\cite{dorfman2026acedit}. MT Forcing matches the student's output distribution at each turn to that of a single-turn teacher conditioned on the source image and cumulative instructions, and adds paired supervision on reference editing trajectories~\cite{chen2026mtforcing}. In long-video generation, Stable Video Infinity (SVI) replays past prediction residuals into training inputs while its velocity target still points toward the clean video latent~\cite{li2025svi}. Our ERCE perturbs the reference input with replayed residuals and retains the reference result for the current instruction, so reaching the target requires both the requested edit and compensation for the input deviation.

\section{Method}
\label{sec:method}

\begin{figure*}[!t]
  \centering
  \includegraphics[width=\textwidth]{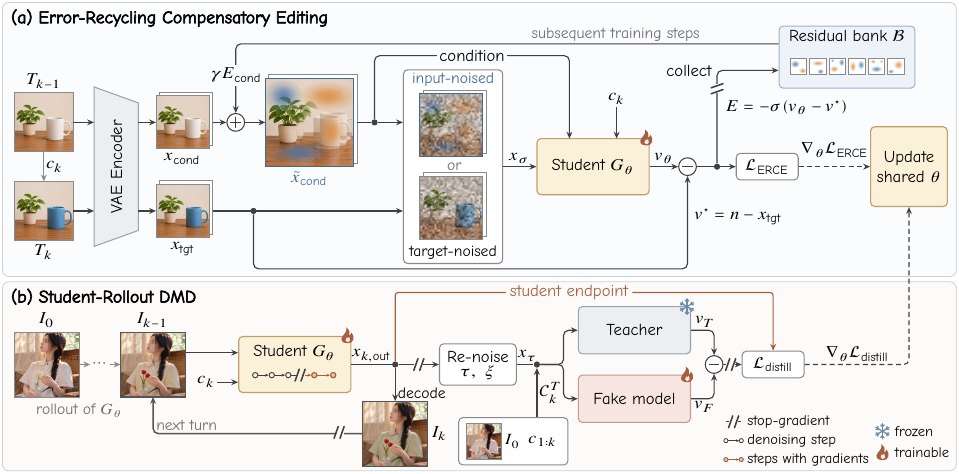}
  \caption{\textbf{Training objectives of Drift Rehearsal.}
(a) The perturbed image provides the edit condition. We add noise to the reference target latent or, for a subset of samples, to the perturbed input latent. Both branches use $T_k$ as the target.
(b) Teacher and fake models condition on the source image and cumulative instructions. Flow matching separately fits the fake model to student endpoints. The surrogate loss takes the student endpoint and a fixed gradient direction from the teacher–fake prediction difference. Gradients pass only through the colored sampling steps.}
  \label{fig:method_overview}
\end{figure*}

\subsection{Problem Definition and Method Overview}
\label{sec:problem_overview}

Given a source image $I_0=S$ and a sequence of instructions $c_1,\ldots,c_K$, the student editor generates $I_k=G_\theta(I_{k-1},c_k,z_k)$, where $z_k$ denotes the sampling randomness at turn $k$. At each turn, the student edits the previous output $I_{k-1}$ according to the current instruction while preserving content outside the requested edit. The training data also provide a reference trajectory $T_0=S,T_1,\ldots,T_K$. Each triplet $(T_{k-1},c_k,T_k)$ pairs the reference input and target for the same instruction.

\paperemph{Drift Rehearsal} trains the same student editor in two stages (Fig.~\ref{fig:method_overview}). In the first stage, \paperemph{ERCE} perturbs the latent of the reference input $T_{k-1}$ with recycled prediction residuals. The student follows $c_k$ given the perturbed image, with $T_k$ as its edit target (Sec.~\ref{sec:erce}). The second stage retains ERCE and adds \paperemph{Student-Rollout DMD}. The student edits its own outputs in sequence, while the teacher conditions on the source image and all instructions up to the current turn. At each turn, we match the distribution of the student's sampling endpoints to the teacher's target distribution (Sec.~\ref{sec:history_distillation}). Section~\ref{sec:joint_training} details the training schedule.

\subsection{Error-Recycling Compensatory Editing}
\label{sec:erce}

Given a reference edit $(T_{k-1},c_k,T_k)$, ERCE perturbs the input image with a replayed prediction residual and uses the perturbed image and original instruction as the edit condition, retaining $T_k$ as the target. In addition to noising the reference target latent, ERCE noises the latent of the same perturbed input for a subset of samples (Fig.~\ref{fig:method_overview}a).

\paragraph{Residual recycling.}
We collect the model's prediction residuals during edit training for replay at later steps~\cite{li2025svi}. Let $x_{\mathrm{cond}}$ and $x_{\mathrm{tgt}}$ denote the VAE latents of the reference input and target. Given a noise level $\sigma\in[0,1]$ and Gaussian noise $n\sim\mathcal N(0,\mathbf I)$, the reference velocity label is $v^\star=n-x_{\mathrm{tgt}}$. In both noising branches, we compute the residual $E=-\sigma(v_\theta-v^\star)$ from the predicted velocity $v_\theta$, detach it, and store it in a residual bank $\mathcal B$.

\paragraph{Perturbed condition and noisy states.}
We sample a residual $E_{\mathrm{cond}}$ from $\mathcal B$ with the same shape as $x_{\mathrm{cond}}$ and scale it by $\gamma$ to perturb the reference input latent. We decode the result and encode the resulting image to obtain its latent:
\begin{equation}
\begin{aligned}
\widetilde I_{\mathrm{cond}}
&=\mathcal P\!\left[\mathcal D_{\mathrm{VAE}}
\left(x_{\mathrm{cond}}+\gamma E_{\mathrm{cond}}\right)\right],\\
\widetilde x_{\mathrm{cond}}
&=\mathcal E_{\mathrm{VAE}}\left(\widetilde I_{\mathrm{cond}}\right).
\end{aligned}
\label{eq:condition_roundtrip}
\end{equation}
Here $\mathcal D_{\mathrm{VAE}}$ and $\mathcal E_{\mathrm{VAE}}$ denote the decoder and encoder, and $\mathcal P$ converts the decoded output into a valid image. We feed this image to both the vision-language encoder and the VAE so that the visual features and input latent represent the same perturbed appearance. The edit condition is $\widetilde{\mathcal C}_k=(\widetilde I_{\mathrm{cond}},c_k)$. We sample the residual perturbation independently of the noising branch. For unperturbed inputs, we use $T_{k-1}$ and $x_{\mathrm{cond}}$ directly.

The two branches share the edit condition and form noisy states from different latents:
\begin{equation}
x_\sigma=\begin{cases}
(1-\sigma)x_{\mathrm{tgt}}+\sigma n, & \text{noise the target},\\
(1-\sigma)\widetilde x_{\mathrm{cond}}+\sigma n, & \text{noise the input}.
\end{cases}
\label{eq:noisy_state}
\end{equation}
\paragraph{Reference-target supervision.}
Input noising changes the state presented to the student. Both branches use the velocity label determined by the reference target. We apply weighted velocity regression~\cite{lipman2023flow}:
\begin{equation}
\mathcal L_{\mathrm{ERCE}}
=\mathbb E\!\left[
\frac{\omega(\sigma)}{d}
\left\|
v_\theta(x_\sigma,\widetilde{\mathcal C}_k,\sigma)-v^\star
\right\|_2^2
\right].
\label{eq:erce_loss}
\end{equation}
Here $\omega(\sigma)$ is the time weight and $d$ is the number of latent elements in the sample.

\paragraph{Editing and error compensation.}
In the input-noising branch, the interpolation path has velocity $n-\widetilde x_{\mathrm{cond}}$. Subtracting the training label $v^\star=n-x_{\mathrm{tgt}}$ from this velocity gives the edit displacement from the perturbed input to the reference target:
\begingroup
\setlength{\abovedisplayskip}{5pt plus 1pt minus 1pt}
\setlength{\belowdisplayskip}{5pt plus 1pt minus 1pt}
\setlength{\abovedisplayshortskip}{3pt plus 1pt}
\setlength{\belowdisplayshortskip}{5pt plus 1pt minus 1pt}
\begin{equation}
\begin{aligned}
\Delta x_{\mathrm{edit}}^\star
&=x_{\mathrm{tgt}}-\widetilde x_{\mathrm{cond}}\\
&=\underbrace{x_{\mathrm{tgt}}-x_{\mathrm{cond}}}_{\text{reference edit displacement}}
-\underbrace{(\widetilde x_{\mathrm{cond}}-x_{\mathrm{cond}})}_{\text{input deviation}} .
\end{aligned}
\label{eq:edit_displacement}
\end{equation}\endgroup
The perturbed image provides the editing condition and the noised state for a subset of training samples, exposing the student to input deviations during denoising while retaining supervision from the original reference target (Supplementary \mbox{Sec.~B.1}). At inference, the editor uses its native sampler.

\subsection{Student-Rollout DMD}
\label{sec:history_distillation}

ERCE perturbs the reference input and retains the paired edit target. The second stage adds Student-Rollout DMD so that the student receives distillation supervision at every turn as it edits its own outputs (Fig.~\ref{fig:method_overview}b).

\paragraph{Student rollout.}
At turn $k$, the student completes all denoising steps conditioned on $\mathcal C_k=(I_{k-1},c_k)$ and decodes the endpoint latent $x_{k,\mathrm{out}}$ into the next turn's input image $I_k$. Supervising this endpoint applies distillation directly to the edit result that subsequent turns inherit. Along the student's own editing history, the same instruction can admit several valid outcomes, so we use distribution matching distillation to supervise the endpoint distribution at each turn~\cite{yin2024dmd,yin2024dmd2}.

\paragraph{Endpoint distribution supervision.}
The teacher conditions on the source image and all instructions through the current turn, $\mathcal C_k^T=(I_0,c_{1:k})$~\cite{dorfman2026acedit,chen2026mtforcing}. Under this condition, the frozen teacher provides target distribution guidance, and the fake model fits the student's endpoint distribution by flow matching. This fit treats student endpoints as fixed samples and updates only the fake model.

To update the student, we independently re-noise a detached copy of its endpoint. We evaluate the teacher and the fake model at the same noisy state $x_\tau$, condition $\mathcal C_k^T$, and noise level $\tau$ to obtain their velocity predictions $v_T$ and $v_F$. Their velocity difference, scaled per sample, supplies a fixed endpoint gradient. The surrogate loss $\mathcal L_{\mathrm{distill}}$ propagates this signal through the student endpoint:
\begingroup
\setlength{\abovedisplayskip}{11pt plus 1pt minus 1pt}
\setlength{\belowdisplayskip}{11pt plus 1pt minus 1pt}
\setlength{\abovedisplayshortskip}{10pt plus 1pt}
\setlength{\belowdisplayshortskip}{11pt plus 1pt minus 1pt}
\begin{equation}
\begin{aligned}
x_\tau
&=(1-\tau)\operatorname{sg}(x_{k,\mathrm{out}})+\tau\xi,\\
\nabla_\theta\mathcal L_{\mathrm{distill}}
&=\mathbb E\!\left[
J_\theta^\top
\operatorname{sg}\!\left(
w_{\mathrm{distill}}(v_T-v_F)
\right)
\right].
\end{aligned}
\label{eq:distillation_gradient}
\end{equation}\endgroup
Here $\xi\sim\mathcal N(0,\mathbf I)$, $\tau$ is the independently sampled noise level, and $\operatorname{sg}$ denotes stop-gradient. The per-sample factor $w_{\mathrm{distill}}$ accounts for the noise level, normalization, and averaging over latent elements (Supplementary \mbox{Sec.~B.2}). The Jacobian $J_\theta$ of the student endpoint with respect to its parameters is computed through only the final consecutive denoising steps of the current turn. Earlier states in the turn and outputs from preceding turns are detached (Supplementary \mbox{Sec.~B.3}).

\subsection{Overall Training}
\label{sec:joint_training}

In the first stage, we initialize the student from the pretrained editor and train it with ERCE alone. In the second stage, we initialize both the student and the fake model from the first-stage student weights. Before joint training, we hold the student fixed and pre-fit the fake model on the student's first-turn sampling endpoints. The frozen base editor serves as the distillation teacher.

We then alternate between fake-model and student updates. For each batch of student endpoints, we first treat the endpoints as fixed samples and update the fake model five times by flow matching. We then hold the fake model fixed and use the same endpoints for Student-Rollout DMD and reference edit pairs for ERCE. We average each loss over its own samples and combine their gradients for one student update:
\begin{equation}
g_\theta
=\lambda_{\mathrm{ERCE}}\nabla_\theta\mathcal L_{\mathrm{ERCE}}
+\lambda_{\mathrm{distill}}\nabla_\theta\mathcal L_{\mathrm{distill}}.
\label{eq:joint-loss}
\end{equation}
Here $\lambda_{\mathrm{ERCE}}$ and $\lambda_{\mathrm{distill}}$ control the relative weights of the two objectives. Inference uses only the student editor and its native sampling procedure.

\section{Experiments}
\label{sec:experiments}
\subsection{MTER-Bench}
\label{sec:mter_bench}
\paragraph{Data and instructions.}
MTER-Bench evaluates current instruction following, retention of still-valid earlier edits, and image quality as an editor repeatedly edits its own outputs. Its 100 source images are disjoint from training: 50 collected and 50 generated with Qwen-Image-2.1~\cite{qwen2026image21}. Both sources cover seven subjects: people, animals, cities, landscapes, food, technology and robotics, and anime. We record each image's origin and subject and compose a twelve-turn chain for each image, yielding 1,200 English instructions (Supplementary \mbox{Sec.~C.1}). We will release MTER-Bench with its requirement ledgers and evaluation tools.

We label each instruction by its primary operation. The eight categories cover edits to objects, people, text, lighting and color, backgrounds, style, spatial layout, and framing. At least six operation categories occur within each of 84\% of the editing chains. A large language model drafts the instructions from the source images. We manually checked every instruction for a recognizable target, a clearly specified operation, and compatibility with preceding edits.

\paragraph{Requirement ledger.}
MTER-Bench builds a per-turn ledger from the source image and instructions, distinguishing newly introduced, still-valid, and superseded requirements to assess current edits and historical retention separately. We manually checked the turn-by-turn ledgers for 40 randomly sampled chains. All methods share the same ledger (Fig.~\ref{fig:mter-profile}(c)).

\par\vspace{9pt plus 2pt minus 1pt}\noindent\begin{minipage}{\linewidth}
  \centering
  \includegraphics[width=\linewidth]{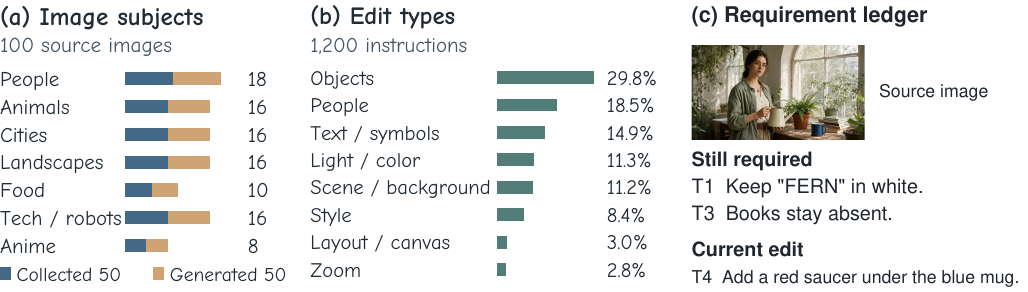}
  \captionof{figure}{\textbf{MTER-Bench coverage and example ledger.} (a) Source images by subject and origin. (b) Instruction shares by edit type. (c) A turn-four ledger excerpt.}
  \label{fig:mter-profile}
\end{minipage}\par

\begin{figure*}[!t]
  \centering
  \includegraphics[width=\textwidth]{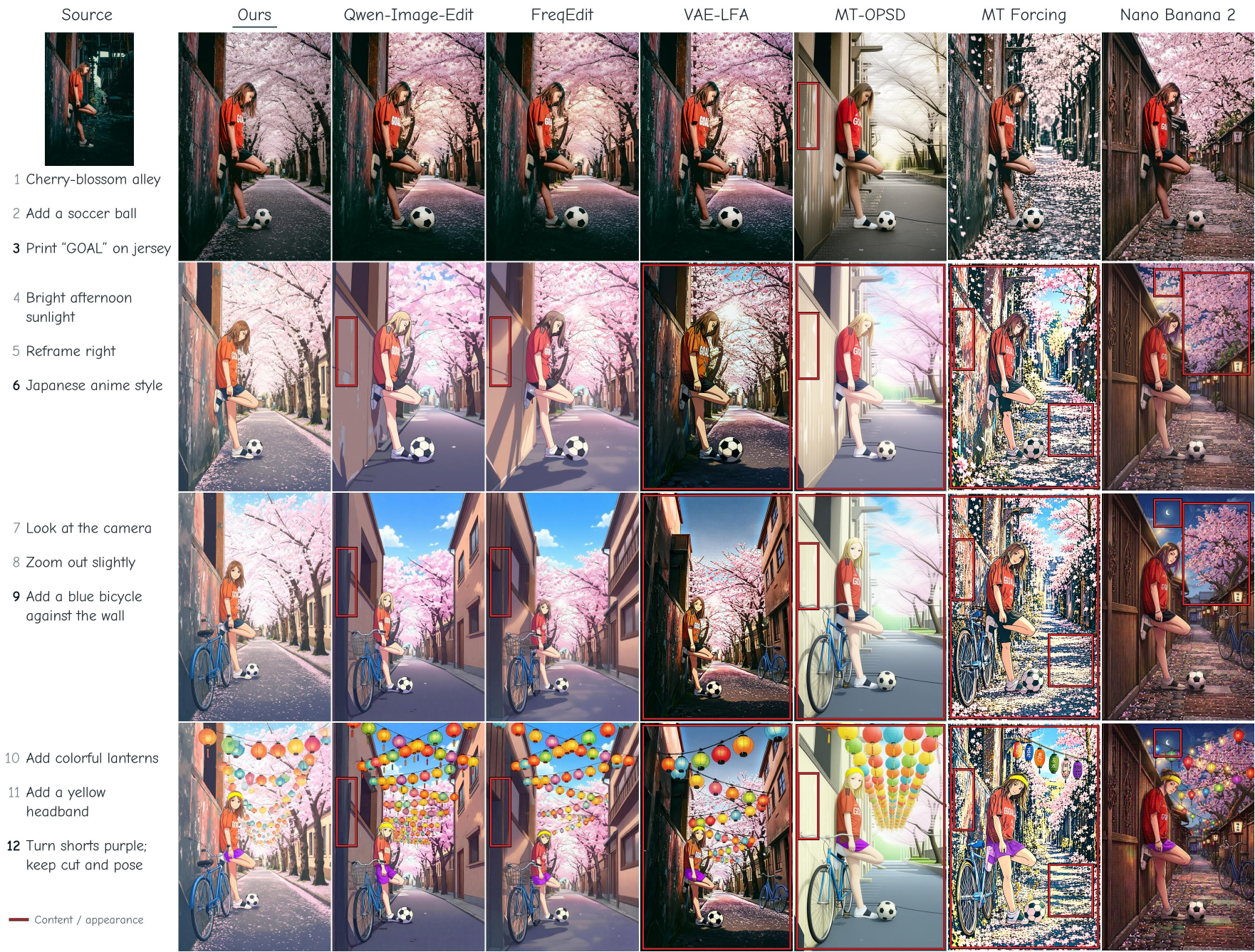}
  \caption{\textbf{Seven methods on a twelve-turn editing chain.} Rows show turns 3, 6, 9, and 12, with the current instruction in bold. Full-image outlines highlight changes in tone or texture; local boxes mark details such as wall texture and blossom coverage.}
  \label{fig:hardcase}
\end{figure*}

\paragraph{Scoring.}
Qwen3.8-27B~\cite{qwen2026qwen38} scores instruction following (IF), retention of still-valid content in the ledger (Cons), and image quality under the requested appearance (Quality). A turn passes if all three scores reach at least 3 on a 0--4 scale (protocol and full judging prompts in Supplementary \mbox{Secs.~C.2 and H}). Per-turn pass rates for each dimension cover all 100 chains, including those that failed at an earlier turn. Our primary metric, $\mathrm{SR}_{12}$, is the percentage of chains that pass all twelve turns. To assess how judge choice affects method comparisons, we use Gemini 3.8 Flash~\cite{google2026gemini38flash} to rescore IF, Cons, and Quality on the same outputs.

Even successive local edits can shift the overall color tone, so on turns with a comparable reference we measure the color difference between the output and the current reference using CIEDE2000 ($\Delta E_{00}$)~\cite{luo2001ciede2000}. References start from the source and reset to the current output after instructed changes to global appearance or geometry; reset turns are excluded. This metric weights color differences according to human perception and measures only the magnitude of color change. Lower values favor outputs that retain the colors of the reference image, so we use it as a supplementary measure of color preservation.

\subsection{Experimental Setup}
\label{sec:exp_setup}
\paragraph{Auxiliary evaluation.}
MSE-Benchmark~\cite{qu2025vincie} and LME-Bench~\cite{zhao2026mtopsd} each contain 100 chains of five and ten turns, respectively. Both require scores above 6/10 for instruction following and consistency. MSE $T_k$ and LME $\mathrm{SR}_k$ give the fraction of chains passing every turn through $k$. LME $\mathrm{CR}_k$ records collapse from the first of two consecutive damaged turns. Qwen3.8-27B provides the scores in Tables~\ref{tab:mter_main} and~\ref{tab:auxiliary_summary}. Gemini 3.8 Flash~\cite{google2026gemini38flash} rescores the same outputs (Supplementary \mbox{Table~E.11} for MSE and LME).

\paragraph{Compared methods and inference.}
In the main comparisons, Drift Rehearsal, Qwen-Image-Edit~\cite{qwen2025imageedit2511} and its variants FreqEdit~\cite{liao2025freqedit}, VAE-LFA~\cite{wang2026vaelfa} and MT-OPSD~\cite{zhao2026mtopsd} use about 1 megapixel, 40 steps per turn and CFG~4. We also evaluate MT Forcing~\cite{chen2026mtforcing} under its published settings (about 1080p, 8 steps, CFG~1) and proprietary Nano Banana 2~\cite{google2026nanobanana2}. On all three benchmarks, Drift Rehearsal uses only the LoRA-adapted student at inference, with the base model's sampling settings and number of backbone calls. Initial-noise seeds vary across turns and are shared across methods for each sample and turn (Supplementary \mbox{Secs.~D.2--D.3}).

\begin{table*}[!t]
\centering
\caption{\textbf{MTER-Bench results at turns 3, 6, 9 and 12.} Each group reports $\Delta E_{00}$ ($\downarrow$), followed by IF, Cons, Qual. and SR (\%, $\uparrow$). Column-best values are bold, including ties.}
\label{tab:mter_main}
{\small\setlength{\tabcolsep}{2pt}\renewcommand{\arraystretch}{1.16}
\arrayrulecolor{black!65}
\begin{tabularx}{\linewidth}{@{}l*{10}{R}@{}}
\toprule
\textbf{Method} & \multicolumn{5}{c}{\textbf{Turn 3}} & \multicolumn{5}{c}{\textbf{Turn 6}} \\
\arrayrulecolor{black!35}
\cmidrule(lr){2-6}\cmidrule(lr){7-11}
\arrayrulecolor{black!65}
 & $\Delta E_{00}\mathord{\downarrow}$ & IF$\uparrow$ & Cons$\uparrow$ & Qual.$\uparrow$ & $\mathrm{SR}_{3}\mathord{\uparrow}$ & $\Delta E_{00}\mathord{\downarrow}$ & IF$\uparrow$ & Cons$\uparrow$ & Qual.$\uparrow$ & $\mathrm{SR}_{6}\mathord{\uparrow}$ \\
\midrule
Qwen-Image-Edit~\cite{qwen2025imageedit2511} & 10.22 & 99 & 92 & 96 & 81 & 10.69 & 99 & 73 & 97 & 48 \\
FreqEdit~\cite{liao2025freqedit} & 8.98 & 98 & 91 & 98 & 76 & 8.68 & 98 & 82 & 97 & 49 \\
VAE-LFA~\cite{wang2026vaelfa} & 9.51 & 99 & 90 & 96 & 80 & 10.69 & \paperbest{100} & 72 & 96 & 43 \\
MT-OPSD~\cite{zhao2026mtopsd} & 14.10 & 99 & 80 & 83 & 53 & 12.40 & 98 & 56 & 81 & 22 \\
MT Forcing~\cite{chen2026mtforcing} & 11.04 & 99 & 92 & 96 & 80 & 14.70 & \paperbest{100} & 79 & 97 & 56 \\
Nano Banana 2~\cite{google2026nanobanana2} & \paperbest{7.82} & 99 & 91 & \paperbest{100} & 81 & \paperbest{7.09} & 99 & \paperbest{89} & \paperbest{100} & 70 \\
\rowcolor{oursbg}\oursmethod{Drift Rehearsal (Ours)} & 7.84 & \paperbest{100} & \paperbest{96} & 99 & \paperbest{91} & 8.02 & \paperbest{100} & \paperbest{89} & 98 & \paperbest{75} \\
\midrule
\textbf{Method} & \multicolumn{5}{c}{\textbf{Turn 9}} & \multicolumn{5}{c}{\textbf{Turn 12}} \\
\arrayrulecolor{black!35}
\cmidrule(lr){2-6}\cmidrule(lr){7-11}
\arrayrulecolor{black!65}
 & $\Delta E_{00}\mathord{\downarrow}$ & IF$\uparrow$ & Cons$\uparrow$ & Qual.$\uparrow$ & $\mathrm{SR}_{9}\mathord{\uparrow}$ & $\Delta E_{00}\mathord{\downarrow}$ & IF$\uparrow$ & Cons$\uparrow$ & Qual.$\uparrow$ & $\mathrm{SR}_{12}\mathord{\uparrow}$ \\
\midrule
Qwen-Image-Edit~\cite{qwen2025imageedit2511} & 10.95 & 98 & 71 & 97 & 30 & 13.89 & 99 & 61 & 95 & 12 \\
FreqEdit~\cite{liao2025freqedit} & 9.04 & 96 & 82 & \paperbest{99} & 35 & 11.64 & 97 & 68 & 97 & 20 \\
VAE-LFA~\cite{wang2026vaelfa} & 11.76 & \paperbest{100} & 67 & 97 & 30 & 15.59 & 99 & 55 & 94 & 16 \\
MT-OPSD~\cite{zhao2026mtopsd} & 12.63 & 97 & 51 & 86 & 12 & 17.46 & 99 & 46 & 81 & 5 \\
MT Forcing~\cite{chen2026mtforcing} & 17.70 & \paperbest{100} & 76 & 98 & 40 & 19.19 & 98 & 65 & \paperbest{98} & 28 \\
Nano Banana 2~\cite{google2026nanobanana2} & \paperbest{7.11} & 99 & 78 & 98 & 60 & 10.59 & \paperbest{100} & \paperbest{89} & \paperbest{98} & 53 \\
\rowcolor{oursbg}\oursmethod{Drift Rehearsal (Ours)} & 8.66 & \paperbest{100} & \paperbest{88} & 95 & \paperbest{64} & \paperbest{10.49} & \paperbest{100} & 80 & 97 & \paperbest{55} \\
\bottomrule
\end{tabularx}
}
\arrayrulecolor{black!65}
\end{table*}

\paragraph{Training and compute.}
We use source images from Pico-Banana-400K~\cite{qian2025picobanana}, instructions drafted by Qwen3.8-27B and reference edit trajectories generated by Qwen-Image-Edit-2511~\cite{qwen2025imageedit2511}. Joint training uses quality-filtered reference edit pairs. With the VAE frozen, we adapt the student DiT using LoRA~\cite{hu2021lora} for 475 ERCE and 80 joint updates (Sec.~\ref{sec:joint_training}). The frozen Qwen-Image-Edit serves as the distillation teacher. Both stages use 32 NVIDIA H20 GPUs. Measured over training updates, compute totals 351.4 GPU-hours, including fake-model pre-fitting, student sampling and teacher and fake-model queries (Supplementary \mbox{Sec.~D.1}).

\subsection{Comparison with Baselines}
\label{sec:main_results}

\paragraph{MTER-Bench.}
Across 100 chains, Drift Rehearsal raises twelve-turn cumulative success ($\mathrm{SR}_{12}$) from 12\% for Qwen-Image-Edit to 55\%, a gain of 43 percentage points (chain-paired 95\% CI: 32--54 points, Supplementary \mbox{Table~E.7}). MT Forcing and the proprietary Nano Banana 2 achieve 28\% and 53\%, respectively (Table~\ref{tab:mter_main}).

Drift Rehearsal exceeds Qwen-Image-Edit in Cons at every turn, averaging 90.3\% versus 76.5\% across all twelve turns. At turn twelve, IF is similar (100\% vs.\ 99\%), but retention differs by 19 points (80\% vs.\ 61\%). The base shows similar IF for the same instruction on clean and drifted inputs (Supplementary \mbox{Sec.~E.1}). Nano Banana 2 averages 88.0\% Cons, reaching 89\% at the final turn versus our 80\%. On color-comparable outputs, all-turn mean $\Delta E_{00}$ is 8.61 for our method, 11.48 for the base and 8.02 for Nano Banana 2. With Gemini 3.8 Flash rescoring the same outputs, $\mathrm{SR}_{12}$ is 47\% for Drift Rehearsal, 8\% for Qwen-Image-Edit, and 45\% for Nano Banana 2 (Supplementary \mbox{Table~E.8}).

\paragraph{Public benchmarks.}
Drift Rehearsal raises cumulative success over the base from 52\% to 80\% at five turns on MSE-Benchmark and from 64\% to 82\% at ten turns on LME-Bench, the highest endpoints in Table~\ref{tab:auxiliary_summary}. On LME-Bench, ten-turn collapse rates are 1\% for our method and 0\% for MT Forcing (Supplementary \mbox{Table~E.10}).

\begin{table}[!t]
\begin{minipage}[t]{.49\linewidth}
\vspace{0pt}\captionsetup{font=footnotesize}
\centering
\caption{\textbf{Results on MSE-Benchmark and LME-Bench (\%).} Qwen3.8-27B scores all methods' outputs under each benchmark's published rules. Best values are bold.}
\label{tab:auxiliary_summary}
{\fontsize{9}{11}\selectfont\setlength{\tabcolsep}{1.8pt}\renewcommand{\arraystretch}{1.15}
\arrayrulecolor{black!65}
\begin{tabularx}{\linewidth}{@{}>{\raggedright\arraybackslash}p{.39\linewidth}*{5}{R}@{}}
\toprule
\multirow{2}{*}[-2pt]{\textbf{Method}} & \multicolumn{2}{c}{\textbf{MSE}} & \multicolumn{3}{c}{\textbf{LME}} \\
\arrayrulecolor{black!35}
\cmidrule(lr){2-3}\cmidrule(lr){4-6}
\arrayrulecolor{black!65}
& \metric{$T_3\uparrow$} & \metric{$T_5\uparrow$} & \metric{$\mathrm{SR}_5\uparrow$} & \metric{$\mathrm{SR}_{10}\uparrow$} & \metric{$\mathrm{CR}_{10}\downarrow$} \\
\midrule
Qwen-Image-Edit~\cite{qwen2025imageedit2511} & 73.0 & 52.0 & 82.0 & 64.0 & 2.0 \\
FreqEdit~\cite{liao2025freqedit} & 69.0 & 41.0 & 75.0 & 54.0 & 6.0 \\
VAE-LFA~\cite{wang2026vaelfa} & 62.0 & 34.0 & 53.0 & 33.0 & 14.0 \\
MT-OPSD~\cite{zhao2026mtopsd} & 69.0 & 52.0 & 83.0 & 61.0 & 3.0 \\
MT Forcing~\cite{chen2026mtforcing} & 61.0 & 43.0 & 86.0 & 39.0 & \paperbest{0.0} \\
\rowcolor{oursbg}\oursmethod{Drift Rehearsal (Ours)} & \paperbest{87.0} & \paperbest{80.0} & \paperbest{96.0} & \paperbest{82.0} & 1.0 \\
\bottomrule
\end{tabularx}
\arrayrulecolor{black!65}\par
}
\end{minipage}\hfill
\begin{minipage}[t]{.49\linewidth}
\vspace{0pt}\captionsetup{font=footnotesize}
\centering
\caption{\textbf{User-study pass rates (\%).} Per method: 360 outputs for IF, Cons and Quality, 30 chains for $\mathrm{SR}_{12}$. Best values are bold.}
\label{tab:human_evaluation}
\vspace{11pt}
{\fontsize{9}{11}\selectfont\setlength{\tabcolsep}{1.8pt}\renewcommand{\arraystretch}{1.15}
\arrayrulecolor{black!65}
\begin{tabularx}{\linewidth}{@{}>{\raggedright\arraybackslash}p{.39\linewidth}*{4}{R}@{}}
\toprule
\textbf{Method} & IF$\uparrow$ & Cons$\uparrow$ & Qual.$\uparrow$ & $\mathrm{SR}_{12}\uparrow$ \\
\midrule
Qwen-Image-Edit & 86.9 & 79.7 & 88.1 & 23.3 \\
FreqEdit & 84.4 & 80.6 & 86.4 & 20.0 \\
VAE-LFA & 86.4 & 81.7 & 77.8 & 16.7 \\
MT-OPSD & 88.3 & 82.2 & 77.5 & 10.0 \\
MT Forcing & 90.6 & 81.7 & 89.7 & 26.7 \\
Nano Banana 2 & \paperbest{98.1} & 77.2 & \paperbest{98.3} & 46.7 \\
\rowcolor{oursbg}\oursmethod{Drift Rehearsal (Ours)} & 94.7 & \paperbest{89.2} & 96.1 & \paperbest{56.7} \\
\bottomrule
\end{tabularx}
\arrayrulecolor{black!65}\par
}
\end{minipage}
\end{table}

\begin{samepage}
\paragraph{Qualitative comparison.}
\label{sec:qualitative}
Figure~\ref{fig:hardcase} shows four turns from a twelve-turn edit of a cherry-blossom alley. After turn-6 stylization, Qwen-Image-Edit and FreqEdit flatten the mottled wall into broad color patches that persist through later edits. MT-OPSD renders sparse blossoms after background replacement. In later turns, wall texture fades and distant branches become less distinct. Under VAE-LFA, the wall and pavement remain dark after brightening. MT Forcing introduces high-contrast flecks throughout the scene. The soccer ball disappears at turn 10 and reappears at turn 11 (Supplementary \mbox{Fig.~G.3}). Nano Banana 2 retains rich detail, but the bright afternoon lighting requested at turn 4 gives way to a nighttime scene after stylization at turn 6. The nighttime appearance persists through later edits, and blossom canopy coverage decreases from turn 6 to turn 9. Drift Rehearsal preserves wall texture, depth and previously added objects through stylization and later local edits.
\par
\end{samepage}

\paragraph{User study.}
\label{sec:user_study}
For human evaluation, seven methods edit 30 MTER-Bench sources (half collected, half generated) over twelve turns, yielding 210 trajectories. Thirty-five participants each rate six trajectories from randomly selected scenes, with method names hidden. Comparing each output with the previous image and revisiting earlier turns, raters assess IF, Cons and Quality following Sec.~\ref{sec:mter_bench}. Drift Rehearsal achieves 89.2\% Cons versus 79.7\% for the base; 17 of 30 chains pass all twelve turns versus 7, indicating better retention of earlier requirements across successive edits (Table~\ref{tab:human_evaluation}).

\subsection{Ablation Studies}
\label{sec:ablations}

\begin{table}[htbp]
\centering
\caption{\textbf{Training configurations.} The first configuration is the base. MTER IF, Cons and Quality are pass rates across 1,200 outputs. All values except $\Delta E_{00}$ are percentages.}
\label{tab:ablation_paths}
{\small\setlength{\tabcolsep}{4pt}\renewcommand{\arraystretch}{1.16}
\arrayrulecolor{black!65}
\begin{tabularx}{\linewidth}{@{}ll*{7}{R}@{}}
\toprule
\multicolumn{2}{c}{Training} & \multicolumn{5}{c}{MTER-Bench} & MSE & LME \\
\arrayrulecolor{black!35}
\cmidrule(lr){1-2}\cmidrule(lr){3-7}\cmidrule(lr){8-8}\cmidrule(lr){9-9}
\arrayrulecolor{black!65}
Paired & DMD & $\Delta E_{00}\downarrow$ & IF$\uparrow$ & Cons$\uparrow$ & Qual.$\uparrow$ & $\mathrm{SR}_{12}\uparrow$ & $T_5\uparrow$ & $\mathrm{SR}_{10}\uparrow$ \\
\midrule
-- & -- & 11.48 & 98.5 & 76.5 & 96.3 & 12 & 52 & 64 \\
SFT & $\checkmark$ & 8.38 & 99.4 & 87.4 & 98.1 & 42 & 70 & 78 \\
ERCE & -- & 9.21 & 99.7 & 90.2 & 97.1 & 42 & 71 & 81 \\
ERCE & $\checkmark$ & 8.61 & 99.7 & 90.3 & 97.4 & 55 & 80 & 82 \\
\bottomrule
\end{tabularx}
\arrayrulecolor{black!65}}
\end{table}

\begin{figure}[htbp]
\begin{minipage}[t]{.43\linewidth}
\vspace{0pt}\centering\captionsetup{font=footnotesize}
\includegraphics[height=145pt]{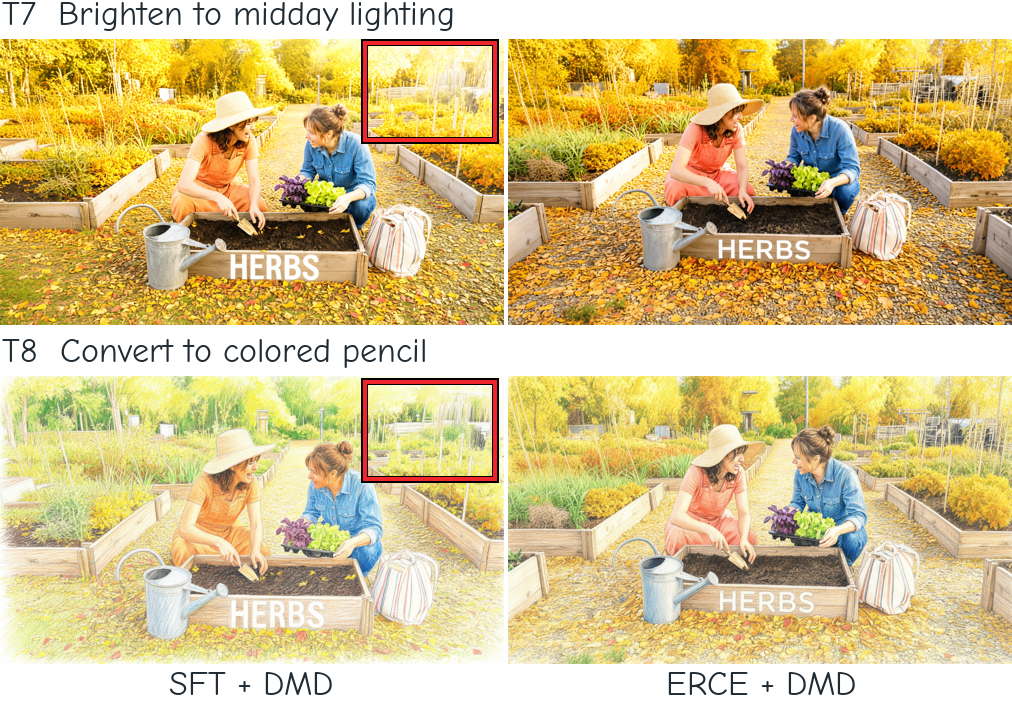}
\caption{\textbf{Appearance retention.} ERCE+DMD retains background detail and subject colors after brightening and pencil stylization. Red boxes mark fading under SFT+DMD.}
\label{fig:qual_ablation}
\end{minipage}\hfill
\begin{minipage}[t]{.555\linewidth}
\vspace{0pt}\centering\captionsetup{font=footnotesize}
\includegraphics[height=145pt]{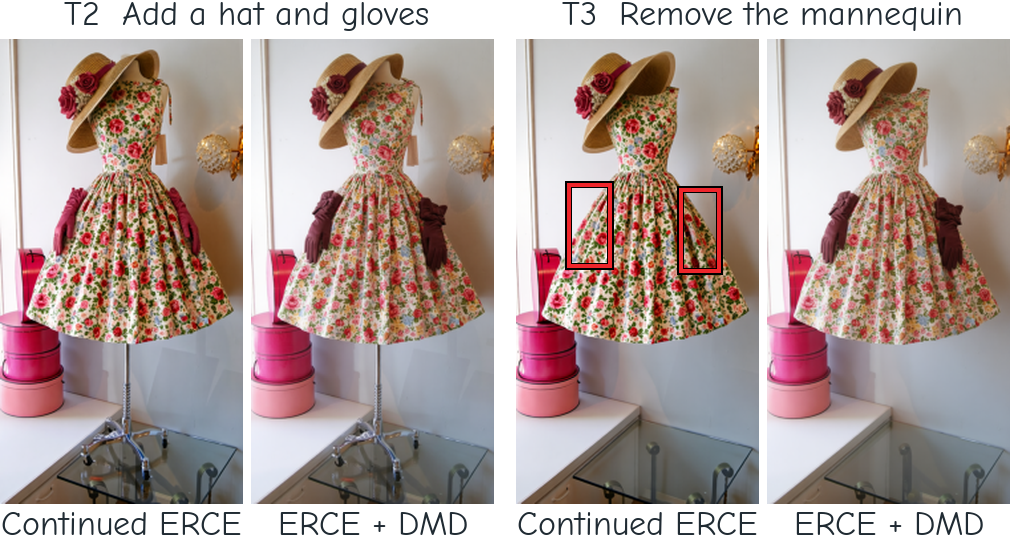}
\caption{\textbf{Retaining earlier edits.} When removing the mannequin, ERCE+DMD preserves the previously added gloves, while continued ERCE loses them (red boxes). All images use the same crop.}
\label{fig:dmd_retention}
\end{minipage}
\end{figure}

Table~\ref{tab:ablation_paths} compares paired training configurations with and without Student-Rollout DMD; ERCE+DMD denotes Drift Rehearsal. SFT+DMD provides a same-backbone control for combining supervision on reference edit pairs with rollout distillation, a training strategy also used by MT Forcing~\cite{chen2026mtforcing}.

\paragraph{Compensatory training on reference trajectories.}
SFT+DMD and ERCE+DMD pair ordinary SFT and ERCE, respectively, with second-stage Student-Rollout DMD, reaching 42\% and 55\% twelve-turn cumulative success on MTER-Bench (Table~\ref{tab:ablation_paths}). In Fig.~\ref{fig:qual_ablation}, distant foliage washed out by SFT+DMD during brightening remains faded after pencil stylization, while ERCE+DMD preserves clearer background layers and subject colors. To test input deviations in the denoising state, we fix the residual-perturbed condition and distillation settings, then noise the perturbed input instead of the target for a subset of samples while retaining reference-target supervision. Success rises from 30\% to 55\%, supporting learning to edit from states carrying input deviations (Supplementary \mbox{Table~F.2}). Testing the perturbation source, Gaussian noise also improves over SFT+DMD ($\mathrm{SR}_{12}=49\%$), supporting compensatory training, while replaying the model's own prediction residuals at the same magnitude yields higher success (Supplementary \mbox{Table~F.4}).

\paragraph{Supervision on student-generated histories.}
From the same ERCE checkpoint, both variants continue ERCE for 80 updates, with or without Student-Rollout DMD. Adding distillation raises cumulative success from 42\% to 55\% on twelve-turn MTER-Bench, from 71\% to 80\% on five-turn MSE-Benchmark, and from 81\% to 82\% on ten-turn LME-Bench (Table~\ref{tab:ablation_paths}). In Fig.~\ref{fig:dmd_retention}, continued ERCE removes the previously added gloves along with the mannequin, while ERCE+DMD removes only the mannequin. This retention is consistent with the teacher supervising each endpoint along the student's history, conditioned on the source image and cumulative instructions. To test the supervision location, both students pass their fully sampled image to the next turn but distill either the endpoint or the step-20 clean estimate. Results support endpoint supervision, guiding the final denoising steps with feedback on the image inherited by subsequent edits (Supplementary Sec.~F.4).

\FloatBarrier
\section{Conclusion and Limitations}
\label{sec:conclusion}

Drift Rehearsal combines error-compensation training on reference trajectories with distribution matching distillation on student-generated histories. We introduce MTER-Bench, whose per-turn ledger tracks the current instruction and earlier requirements that still apply. Drift Rehearsal raises twelve-turn cumulative success on MTER-Bench from 12\% for Qwen-Image-Edit to 55\% and improves final-turn cumulative success on MSE-Benchmark and LME-Bench. A local edit can still remove an object that an earlier instruction modified. For example, adding an apple to the foreground removes a previously edited blue bucket (Supplementary \mbox{Fig.~G.4}). Repeated encoding and decoding by the frozen VAE can also accumulate reconstruction error, even with floating-point feedback (Supplementary \mbox{Table~A.2}). Joint DiT and VAE training could mitigate this reconstruction drift.

\FloatBarrier
\phantomsection\addcontentsline{toc}{section}{References}
{\small\bibliographystyle{ieeenat_fullname}\bibliography{main}}
\clearpage
\appendix
\renewcommand{\sectionmark}[1]{\markboth{Appendix~\thesection}{}}
\markboth{Supplementary Material}{}
\fancyhead[C]{\small\itshape\color{black!45}Drift Rehearsal \enspace | \enspace \nouppercase{\leftmark}}
\phantomsection\addcontentsline{toc}{section}{Supplementary Material}
\begin{center}
{\LARGE\bfseries\color{paperaccent} Supplementary Material\par}\vspace{5pt}
{\large Drift Rehearsal\par}\vspace{7pt}
\end{center}
\makeatletter
\begingroup
\small\linespread{1.12}\selectfont
\setlength{\parskip}{0pt}
\setcounter{tocdepth}{2}
\renewcommand*\l@section[2]{%
  \addvspace{7pt}%
  {\bfseries\@dottedtocline{1}{0pt}{1.6em}{#1}{#2}}}
\renewcommand*\l@subsection[2]{\@dottedtocline{2}{1.6em}{2.5em}{#1}{#2}}
\noindent\textbf{Contents}\par\smallskip
\@starttoc{supp.toc}
\endgroup
\let\paper@addcontentsline\addcontentsline
\def\paper@toc{toc}
\def\paper@section{section}
\def\paper@subsection{subsection}
\renewcommand*\addcontentsline[3]{%
  \paper@addcontentsline{#1}{#2}{#3}%
  \def\paper@entryfile{#1}%
  \def\paper@entrylevel{#2}%
  \ifx\paper@entryfile\paper@toc
    \ifx\paper@entrylevel\paper@section
      \paper@addcontentsline{supp.toc}{#2}{#3}%
    \else\ifx\paper@entrylevel\paper@subsection
      \paper@addcontentsline{supp.toc}{#2}{#3}%
    \fi\fi
  \fi}
\makeatother
\clearpage
\counterwithin{table}{section}\counterwithin{figure}{section}
\renewcommand{\theHtable}{S.\thesection.\arabic{table}}
\renewcommand{\theHfigure}{S.\thesection.\arabic{figure}}
\section{Motivation and Empirical Observations}
\label{sec:supp_a}

\subsection{Appearance Drift in Recursive Editing}
\label{sec:appearance_drift}

\begin{figure*}[htbp]
  \centering
  \includegraphics[width=\textwidth]{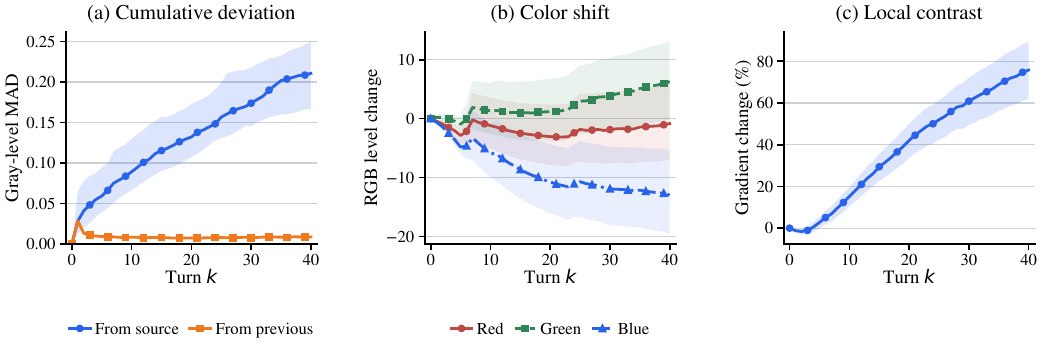}
  \caption{\textbf{Appearance drift during forty successive preserving edits.} The 100 MTER-Bench chains start from their source images at turn 0. (a) Median grayscale MAD from the source (blue) and previous output (orange), with grayscale in $[0,1]$; the band spans the source-relative interquartile range. (b) Signed changes in mean RGB intensity on a 0--255 scale. (c) Percentage change in local contrast relative to each source. Curves in (b,c) average over the 100 chains; bands are pointwise 95\% source-bootstrap intervals.}
  \label{fig:noop_growth}
\end{figure*}

We call an operation that requests no change to the image a no-op, using the instruction ``Keep the image unchanged.'' This provides a fixed appearance reference across turns. Starting from the 100 source images of MTER-Bench, we apply this instruction to Qwen-Image-Edit for forty consecutive turns, feeding each output into the next turn. In Fig.~\ref{fig:noop_growth}(a), the median grayscale mean absolute difference (MAD) from the source grows from 0.0285 at turn 1 to 0.2105 at turn 40. The median change from the previous input at turn 40 is 0.0087, much smaller than the accumulated deviation from the source. Small changes between adjacent outputs can thus accompany substantial long-term deviation.

The deviation also appears in color and local contrast. At turn 40, the blue-channel mean is on average 12.98 intensity levels below that of the source (Fig.~\ref{fig:noop_growth}(b)), while local contrast increases by 75.8\% relative to each source (Fig.~\ref{fig:noop_growth}(c)). Repeated generation changes the overall color tone and increases intensity variation between neighboring pixels. Local contrast measures the magnitude of this variation, rather than fidelity to the original detail.

We resize images to a common grid preserving the source aspect ratio, with a longest side of 512 pixels. Local contrast is the square root of the mean variance of horizontal and vertical adjacent grayscale differences.

\begin{figure}[!htbp]
  \centering
  \begin{minipage}{\linewidth}
  \small\textbf{(a) Consecutive no-op outputs}\par\smallskip
  \centering
  \includegraphics[width=\linewidth]{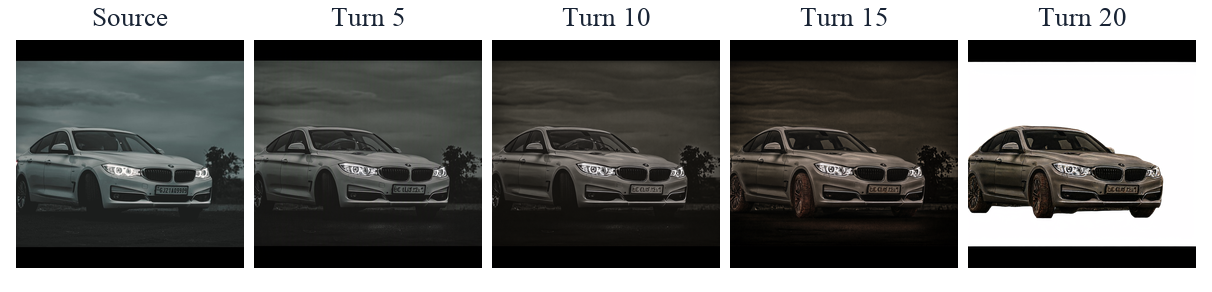}
  \par\medskip
  \raggedright\small\textbf{(b) Matched license-plate edit}\par\smallskip
  \centering
  \includegraphics[width=\linewidth]{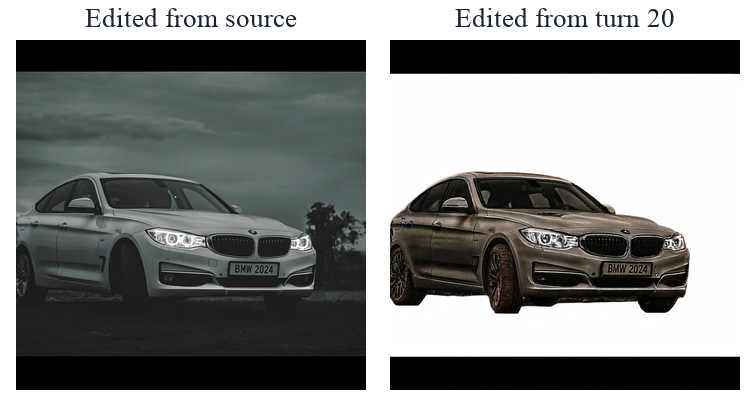}
  \end{minipage}
  \caption{\textbf{A background lost along a preserving chain persists into a normal edit.} (a) Consecutive no-op outputs. (b) Edit the plate text to ``BMW 2024'' from the source and turn-20 output with matched sampling randomness. Transparent regions are shown in white.}
  \label{fig:car_noop}
\end{figure}

Appearance deviations that have already arisen can also enter later edits. The top of Fig.~\ref{fig:car_noop} shows the same car gradually changing color under consecutive preserving operations, with the background lost in the turn-20 output. In the bottom row, the same license-plate edit is applied starting from the source image and from the turn-20 output. The source branch retains the original background, while the other branch inherits the missing background.

\subsection{Editing Cost of Inference-time Correction}
\label{sec:inference_correction}

\begin{figure}[!t]
  \centering
  \begin{minipage}{\linewidth}%
\newlength{\athreepixel}
\setlength{\athreepixel}{\dimexpr\linewidth/1364\relax}
\begin{tikzpicture}[x=\athreepixel,y=-\athreepixel]
  \node[anchor=north west,inner sep=0] at (0,0)
    {\includegraphics[width=\linewidth]{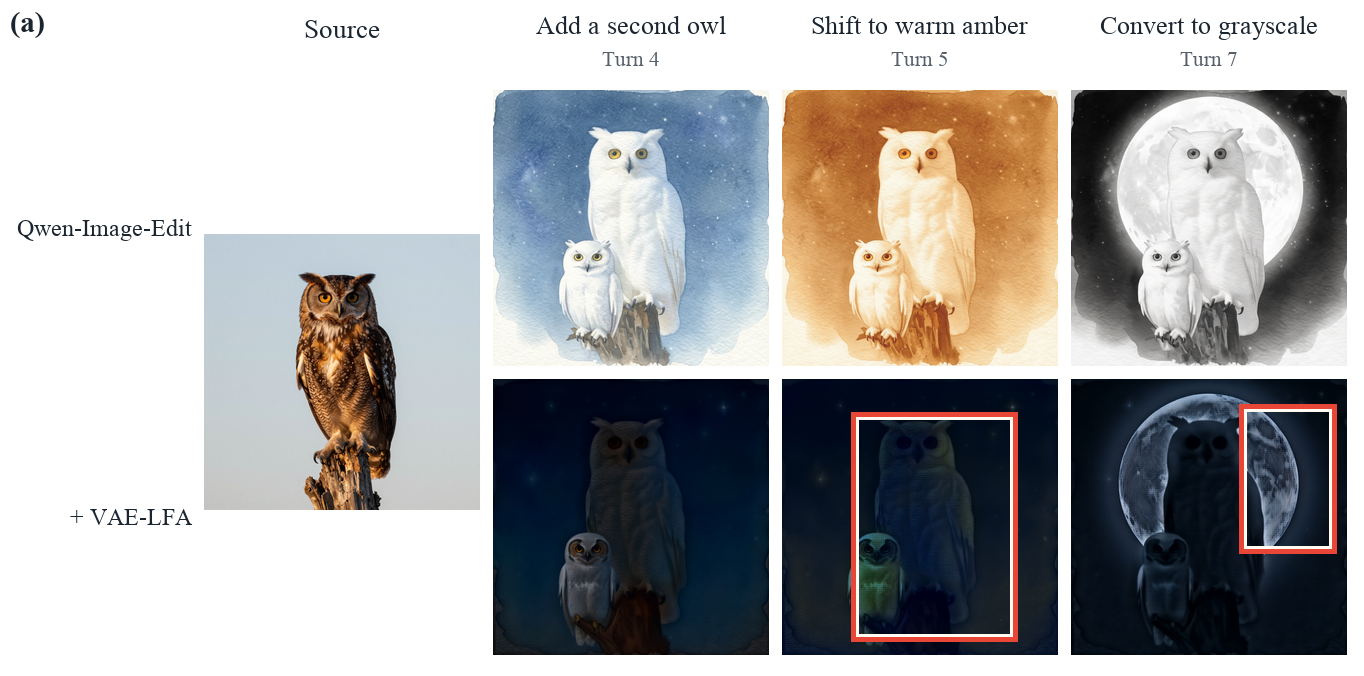}};
  \draw[paperCallout] (855,416) rectangle (1013,637);
  \draw[paperCallout] (1243,408) rectangle (1332,549);
\end{tikzpicture}\\[2pt]
\begin{tikzpicture}[x=\athreepixel,y=-\athreepixel]
  \node[anchor=north west,inner sep=0] at (0,0)
    {\includegraphics[width=\linewidth]{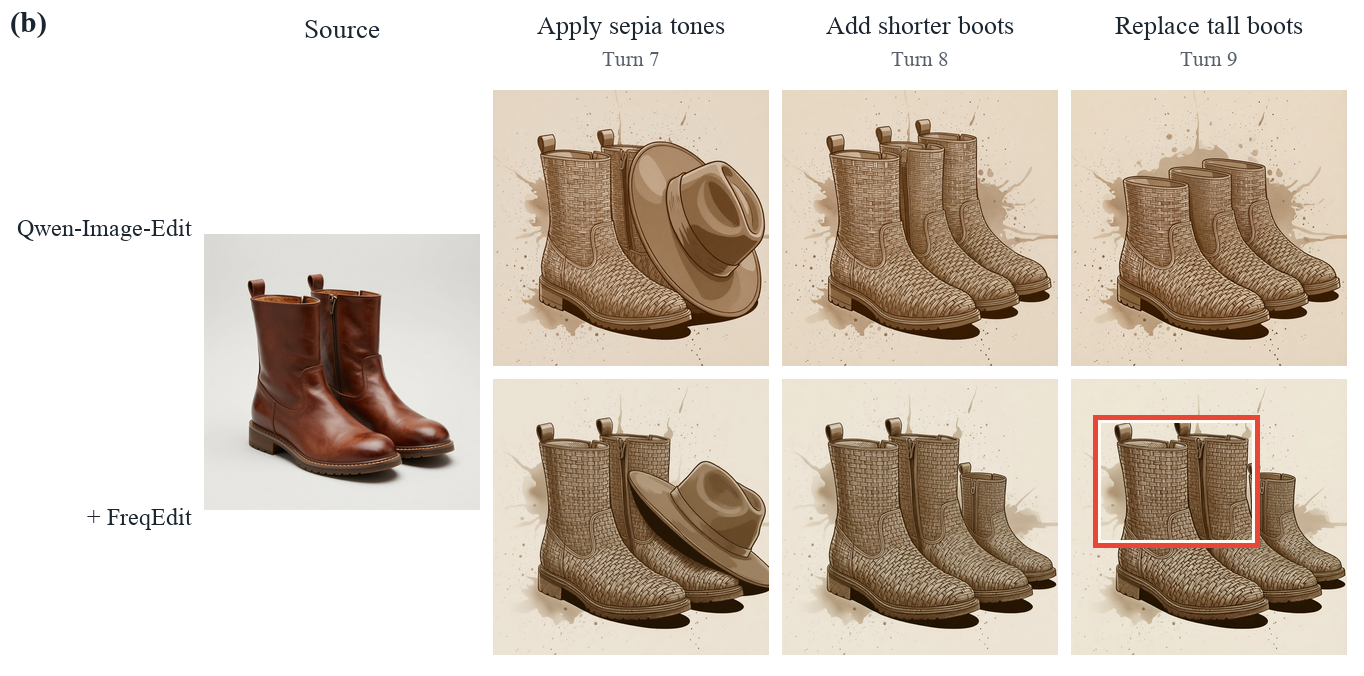}};
  \draw[paperCallout] (1097,419) rectangle (1255,543);
\end{tikzpicture}\end{minipage}
  \caption{\textbf{Insufficient appearance update and residual old structure under inference-time correction.} (a) The VAE-LFA owl editing chain. (b) The FreqEdit tall-boots editing chain. The top and bottom rows are the outputs of the base and of the base with correction. Red boxes mark the relevant regions.}
  \label{fig:a3}
\end{figure}

A new instruction may ask the editor to change an attribute it needed to preserve one turn earlier. Figure~\ref{fig:a3} illustrates this tension for two inference-time corrections: low-frequency statistics alignment in VAE-LFA~\cite{wang2026vaelfa} and high-frequency detail injection in FreqEdit~\cite{liao2025freqedit}.

\paragraph{Low-frequency statistics alignment in VAE-LFA.}
VAE-LFA aligns the channel-wise mean and standard deviation of the current latent's low-frequency component with an exponential moving average of their past values. The corrected latent carries over to the next turn. Historical statistics stabilize a tone that should persist, but a requested change in color temperature, exposure or style may require departing from those statistics. The alignment operator does not depend on the current instruction and can weaken the requested change, as the original paper notes. In Fig.~\ref{fig:a3}(a), the initial night scene follows its instruction. When the next edit calls for warm amber tones, the scene stays dark and bluish; even after a subsequent grayscale edit, the moon retains a blue tint.

\paragraph{High-frequency detail injection in FreqEdit.}
FreqEdit injects high-frequency components of a reference velocity derived from the input into the editing velocity to preserve edges and texture. Spatially adaptive weights and periodic trajectory compensation mitigate conflicts with the edit. Yet high-frequency detail can also encode the text strokes, fur texture or object contours that an instruction asks to change. In Fig.~\ref{fig:a3}(b), the original tall boots should retain their outline and woven texture when a shorter pair is added beside them. Both details remain visible even after the next instruction asks to replace the tall boots with ankle boots, consistent with excessive preservation of reference detail.

In both examples, the current instruction determines what should persist. A tone or structure worth preserving at one turn can become the target of the next edit. Preserving input information can therefore mitigate drift while also limiting requested changes in appearance or structure.

\Needspace{5\baselineskip}
\subsection{Deviation Patterns of No-op and Normal Edits}
\label{sec:noop_vs_edit}

We compare paired no-op and normal edits on 165 MagicBrush sources~\cite{zhang2023magicbrush} to see whether the deviations they leave in preserved regions have similar patterns. Each pair fixes the input image, base model, and sampling randomness, and uses either the preserving instruction ``Keep the image unchanged.'' or the original editing instruction. On a unified $512\times512$ canvas, we compute the signed RGB difference between output and input, and take as the preserved region the complement of the annotated edit mask dilated outward by 15 pixels. The statistics describe changes in this region, which may contain valid edits beyond the annotated extent.

We describe the deviation pattern along frequency and space. The \paperemph{high-frequency energy fraction} is the ratio of the energy of DCT coefficients with radial frequency at least 1/8 cycles/pixel to the total energy, over full patches in the preserved region. The \paperemph{source-edge concentration} is the ratio between the fraction of deviation energy inside the input edge band and the fraction of the preserved-region area occupied by that band.

\par\medskip\noindent\begin{minipage}{\linewidth}
\centering
\captionof{table}{\textbf{Deviation-pattern differences between normal edits and no-op.} Differences are normal edit minus no-op. Counts indicate negative / positive paired differences across 165 sources; neither metric has ties. Energy-fraction differences are in percentage points; edge-concentration differences are dimensionless.}
\label{tab:noop_morphology}
\papertablestyle
\setlength{\tabcolsep}{5pt}
\begin{tabularx}{\linewidth}{@{}L>{\raggedleft\arraybackslash}p{.10\linewidth}>{\raggedleft\arraybackslash}p{.15\linewidth}>{\raggedleft\arraybackslash}p{.19\linewidth}>{\raggedleft\arraybackslash}p{.12\linewidth}@{}}
\toprule
Metric & $- / +$ & Median difference & 95\% CI & $p$ \\
\midrule
High-frequency energy fraction & 100/65 & $-3.615$ pp & $[-17.310,-0.728]$ & 0.00793 \\
Source-edge concentration & 103/62 & $-0.1778$ & $[-0.3553,-0.0425]$ & 0.00176 \\
\bottomrule
\end{tabularx}
\end{minipage}\par\medskip

High-frequency statistics use $64\times64$ patches lying entirely in the preserved region with stride 32; DCT energy is first pooled over patches and RGB channels and then normalized per source, with the denominator including the DC component. The source edge band is determined by Sobel gradients of the Gaussian-smoothed ($\sigma=1$) grayscale input, thresholded at the 90th percentile of the preserved region, dilated by 2 pixels, and restricted to the preserved region. One global-lighting instruction in the original pool was excluded before viewing the outputs. Paired 95\% confidence intervals use 10,000 source-level bootstrap resamples. We report a two-sided exact sign test for each metric.

Table~\ref{tab:noop_morphology} shows that deviation energy in normal edits is less concentrated at high frequencies and along source-image edges. Increasing the edit-mask dilation radius from 15 to 40 pixels narrowed both median paired differences: $-1.33$ percentage points for the high-frequency energy fraction (164 sources with enough complete patches) and $-0.103$ for source-edge concentration (165 sources). At the original 15-pixel radius, using the reference edit target in place of the source image to compute RGB differences for normal edits gave median paired differences of $-20.66$ percentage points and $-0.622$, respectively, across all 165 sources.

In these single-turn pairs, no-ops do not reproduce the distribution of RGB changes that normal edits induce in preserved regions. This motivates drawing perturbations from editing itself: ERCE recycles the student's latent prediction residuals (Sec.~\ref{sec:erce_details}), not the RGB differences measured here.

\subsection{Accumulated Deviation of Repeated Encoding and Decoding}
\label{sec:vae_roundtrip}

We run ten VAE round trips on 100 MagicBrush images of $512\times512$ without calling any editing model. We use the VAE of Qwen-Image-Edit-2511, compute in BF16, and take the posterior mode. Both the uint8 and the floating-point image feedback are clipped to $[0,1]$, and only the former is quantized for storage; the latent path re-encodes the decoded tensor directly, without RGB clipping or uint8 conversion. All three paths repeat encoding and decoding. Color difference is the per-image mean pixel CIEDE2000 relative to the source. Latent change is the RMS difference between normalized latents.

\par\medskip\noindent\begin{minipage}{\linewidth}
\centering
\captionof{table}{\textbf{Accumulated deviation and single-pass change under VAE round trips.} Values are medians: color error is $\Delta E_{00}$ and latent error is normalized-latent RMS.}
\label{tab:vae_roundtrip}
\papertablestyle
\setlength{\tabcolsep}{5pt}
\begin{tabularx}{\linewidth}{@{}L*{3}{>{\raggedleft\arraybackslash}p{.13\linewidth}}@{}}
\toprule
Feedback path and measure & Pass 1 & Pass 5 & Pass 10 \\
\midrule
uint8 image: color diff.\ vs.\ source & 1.6647 & 2.2578 & 3.4508 \\
float image: color diff.\ vs.\ source & 1.6503 & 2.2645 & 3.5132 \\
\addlinespace[2pt]
latent: RMS vs.\ initial & 0.0496 & 0.1451 & 0.1866 \\
latent: RMS vs.\ previous & 0.0496 & 0.0222 & 0.0177 \\
\bottomrule
\end{tabularx}
\end{minipage}\par\medskip

Table~\ref{tab:vae_roundtrip} shows that without uint8 quantization the accumulated color difference still grows; although the change between adjacent latent passes shrinks, the offset from the initial state keeps increasing. Repeated encoding and decoding therefore introduces accumulated deviation. Our method fixes the VAE and adapts only the DiT; jointly optimizing the codec and editor for multi-turn feedback is a direction for reducing reconstruction deviation.

\FloatBarrier\section{Method Details}
\label{sec:supp_b}

\subsection{Error-Recycling Compensatory Editing (ERCE)}
\label{sec:erce_details}

Given a reference edit pair $(T_{k-1},c_k,T_k)$, let $x_{\mathrm{cond}}=\mathcal E_{\mathrm{VAE}}(T_{k-1})$ and $x_{\mathrm{tgt}}=\mathcal E_{\mathrm{VAE}}(T_k)$ be the latents of the reference preceding image and target, where $\mathcal E_{\mathrm{VAE}}$ and $\mathcal D_{\mathrm{VAE}}$ are the VAE encoder and decoder. We sample a noise proportion $\sigma\in[0,1]$ and Gaussian noise $n\sim\mathcal N(0,\mathbf I)$; both noising branches use the reference velocity label $v^\star=n-x_{\mathrm{tgt}}$.

\paragraph{Perturbed input and joint construction.}
From the residual bank $\mathcal B$ accumulated over earlier training steps, we sample a residual $E_{\mathrm{cond}}$ of the same shape as $x_{\mathrm{cond}}$ and add $\gamma E_{\mathrm{cond}}$ before VAE decoding. Sampling by latent shape transfers a prediction deviation from one edit pair to another while preserving its direction and structure. The residual already contains the $\sigma$ at collection time; replay only multiplies by the amplitude $\gamma$ and does not multiply by the current sample's noise proportion again. The decoded result is converted by $\mathcal P$ into a valid image, fed to the vision-language encoder, and re-encoded by the VAE to give the $\widetilde x_{\mathrm{cond}}$ actually used in training. The residual perturbation and the noising branch are sampled independently; unperturbed samples directly use $T_{k-1}$ and $x_{\mathrm{cond}}$ without a VAE round trip.

The perturbed image and its latent are
\begin{equation*}
\begin{aligned}
\widetilde I_{\mathrm{cond}}
&=\mathcal P\!\left[\mathcal D_{\mathrm{VAE}}(x_{\mathrm{cond}}+\gamma E_{\mathrm{cond}})\right],\\
\widetilde x_{\mathrm{cond}}
&=\mathcal E_{\mathrm{VAE}}(\widetilde I_{\mathrm{cond}}).
\end{aligned}
\end{equation*}
The same perturbed image forms the condition $\widetilde{\mathcal C}_k=(\widetilde I_{\mathrm{cond}},c_k)$ and supplies the latent for input-image noising (input noising below):
\begin{equation*}
x_\sigma=\begin{cases}
(1-\sigma)x_{\mathrm{tgt}}+\sigma n, & \text{noise the target},\\
(1-\sigma)\widetilde x_{\mathrm{cond}}+\sigma n, & \text{noise the input}.
\end{cases}
\end{equation*}
Both branches query the student at $(x_\sigma,\widetilde{\mathcal C}_k,\sigma)$, apply velocity supervision with the same $v^\star$~\cite{lipman2023flow}, and recycle the residual of this prediction for later training steps.

\paragraph{Meaning of the recycled residual.}
At the same training state $x_\sigma$, we fix the predicted velocity $v_\theta$ and the reference velocity $v^\star=n-x_{\mathrm{tgt}}$ in turn and extrapolate at constant velocity toward $\sigma=0$. The difference of the two extrapolated points is
\begin{equation*}
E=(x_\sigma-\sigma v_\theta)-(x_\sigma-\sigma v^\star)
=-\sigma(v_\theta-v^\star).
\end{equation*}
This extrapolation uses a single velocity prediction at the current query. Substituting the two noised states, the reference extrapolation points are
\begin{equation*}
x_\sigma-\sigma v^\star=
\begin{cases}
x_{\mathrm{tgt}}, & \text{noise the target},\\
(1-\sigma)\widetilde x_{\mathrm{cond}}+\sigma x_{\mathrm{tgt}}, & \text{noise the input}.
\end{cases}
\end{equation*}
Both branches compute $E$ against their own reference extrapolation point, detach it, and store it in $\mathcal B$.

\begin{figure*}[htbp]
  \centering
  \newlength{\bonescale}\setlength{\bonescale}{\dimexpr.98\linewidth/3/1248\relax}
  \newcommand{\bone}[1]{%
    \begin{tikzpicture}[x=\bonescale, y=-\bonescale]
      \node[anchor=north west,inner sep=0] at (0,0) {\includegraphics[width=\dimexpr.98\linewidth/3\relax]{figs/supp/b1-src/b1-#1.png}};
      \foreach \bx/\by/\bw/\bh in {149/45/297/190, 713/71/282/342, 1013/68/198/318}{%
        \draw[paperCallout] (\bx,\by) rectangle ++(\bw,\bh);}
    \end{tikzpicture}}
  \small
  \begin{tabular}{@{}c@{\hspace{0.01\textwidth}}c@{\hspace{0.01\textwidth}}c@{}}
    Reference input & Zero-residual VAE round trip & Perturbed input\\[2pt]
    \bone{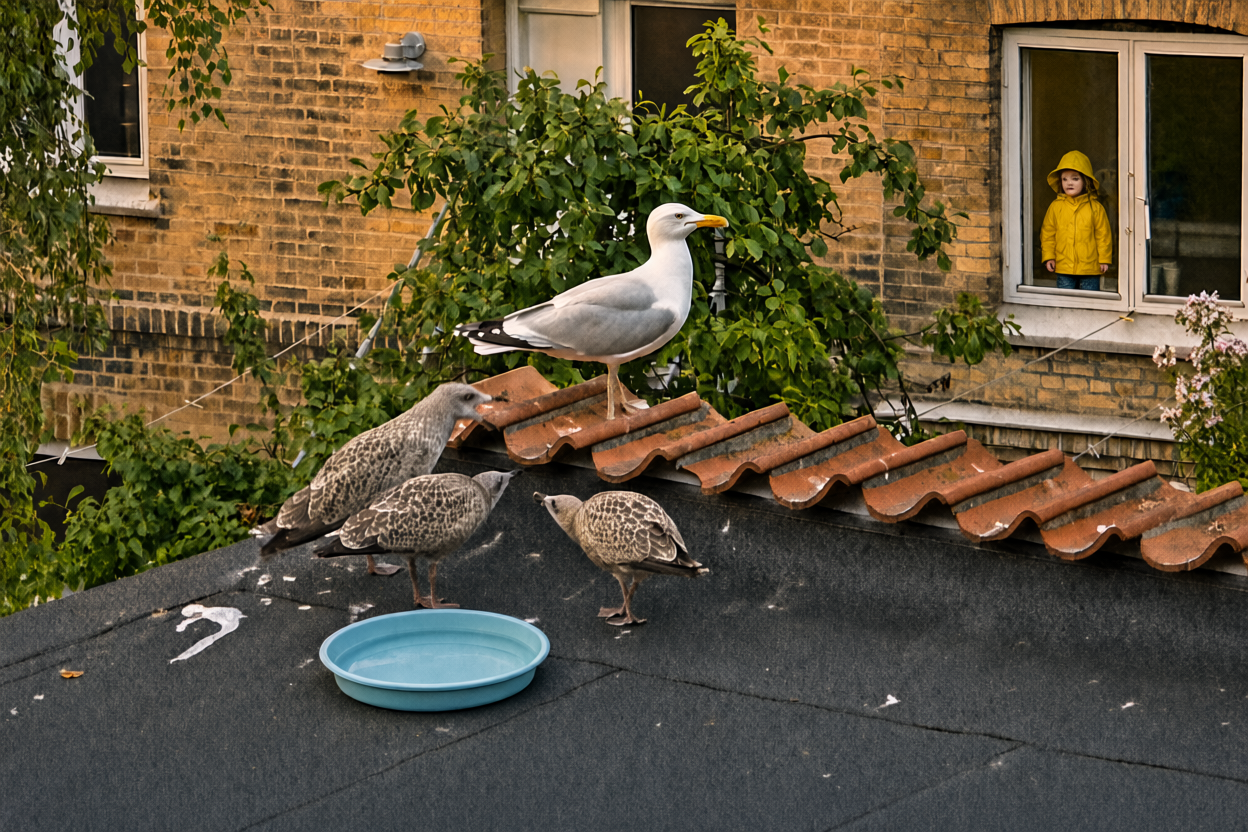} & \bone{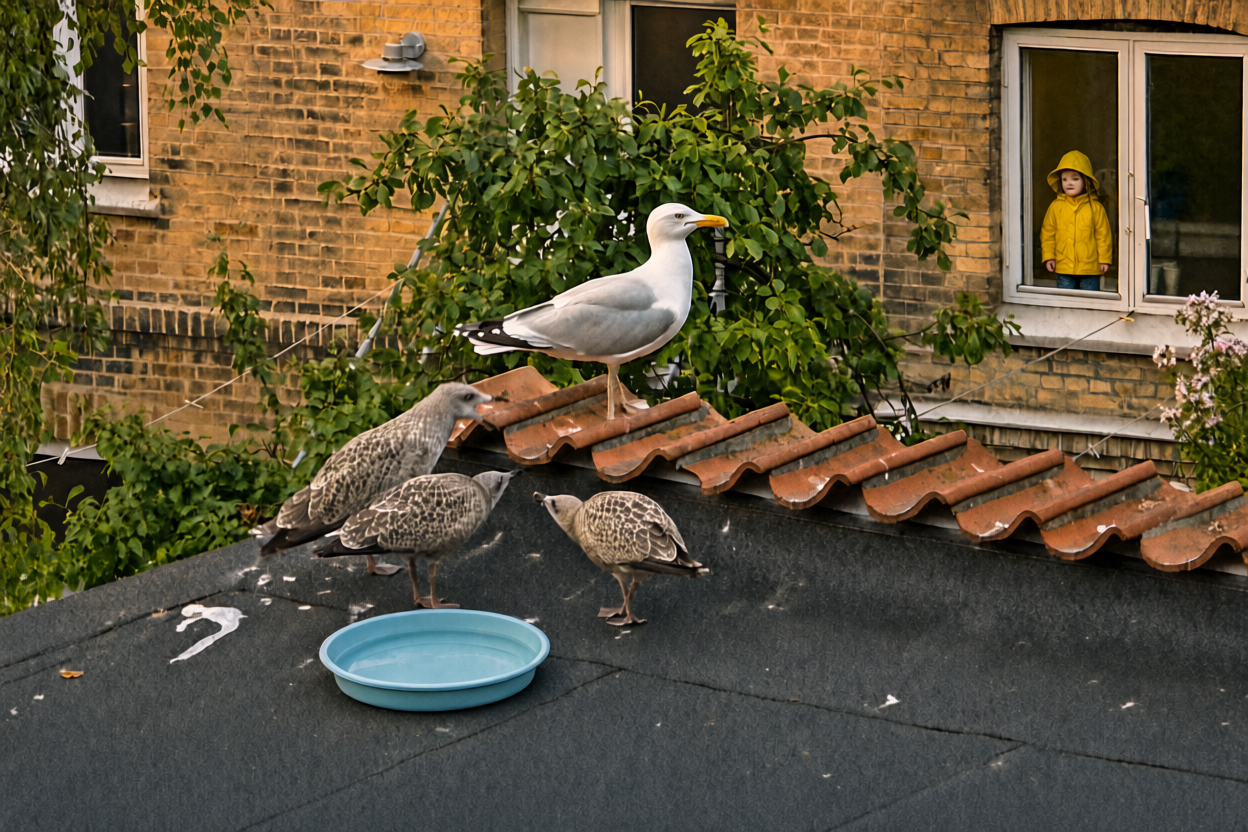} & \bone{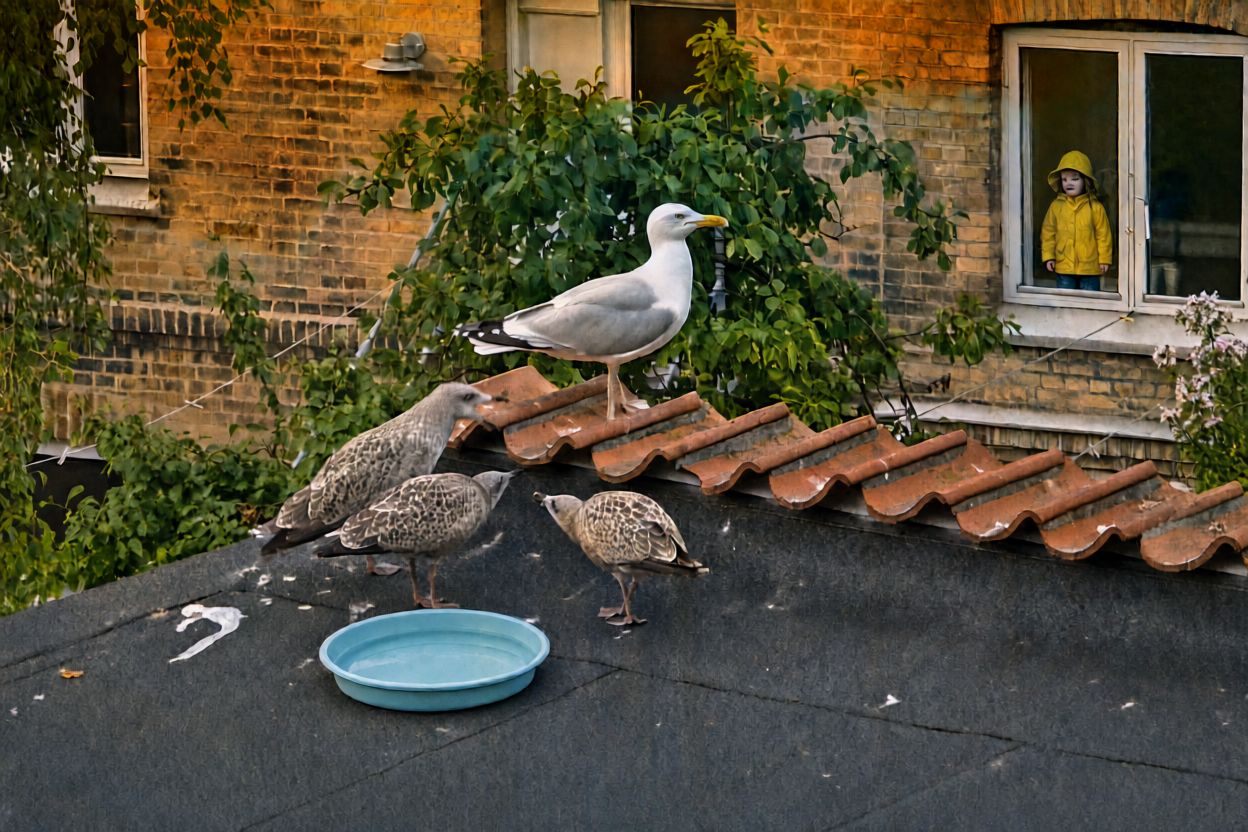}
  \end{tabular}
  \caption{\textbf{Image condition before and after residual replay.} Red boxes mark corresponding regions in the reference input, zero-residual VAE round trip, and perturbed input.}
  \label{fig:b1}
\end{figure*}
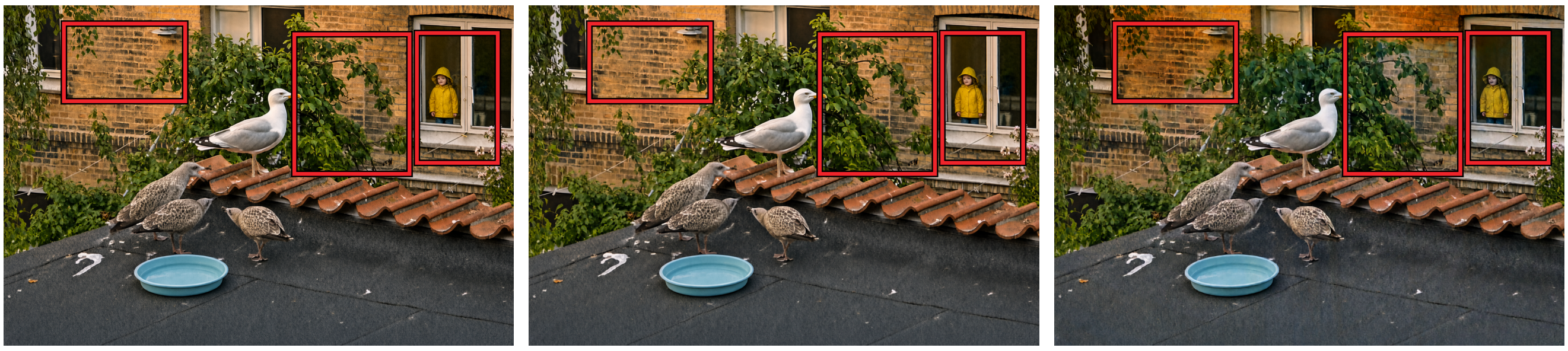

Figure~\ref{fig:b1} shows the image condition actually produced by residual replay. Compared with a zero-residual VAE round trip, injecting the residual changes the color and texture of the brick wall and vegetation as well as the appearance of the window frame and the person in the window. The RGB RMS between the perturbed image and the zero-residual control is 0.0641, and that between the zero-residual control and the reference preceding image is 0.0256.

\paragraph{Predicted displacement, one-step extrapolation, and sampled endpoint.}
For the input-noising branch, the target and predicted edit displacements are
\begin{equation*}
\begin{aligned}
\Delta x_{\mathrm{edit}}^\star
&=x_{\mathrm{tgt}}-\widetilde x_{\mathrm{cond}}
=(n-\widetilde x_{\mathrm{cond}})-v^\star,\\
\Delta x_{\mathrm{edit}}^\theta
&=(n-\widetilde x_{\mathrm{cond}})-v_\theta.
\end{aligned}
\end{equation*}
The latter is a displacement representation of the current velocity prediction. Substituting $x_\sigma=(1-\sigma)\widetilde x_{\mathrm{cond}}+\sigma n$ in the input-noising branch gives
\begin{equation*}
\begin{aligned}
x_\sigma-\sigma v_\theta
&=\widetilde x_{\mathrm{cond}}+\sigma\Delta x_{\mathrm{edit}}^\theta,\\
x_\sigma-\sigma v^\star
&=\widetilde x_{\mathrm{cond}}+\sigma\Delta x_{\mathrm{edit}}^\star,\\
E&=\sigma\bigl(\Delta x_{\mathrm{edit}}^\theta-\Delta x_{\mathrm{edit}}^\star\bigr).
\end{aligned}
\end{equation*}
The predicted edit displacement $\Delta x_{\mathrm{edit}}^\theta$ is a vector; $x_\sigma-\sigma v_\theta$ is the constant-velocity extrapolation from the current point; the actual sampled endpoint $x_{k,\mathrm{out}}$ results from repeated updates of state and velocity over the full sampling process. The first two explain the current training query, and the latter is used for the generated-history distillation in main-paper Sec.~3.3.

The target displacement decomposes into the reference edit and a compensation of the input deviation:
\begin{equation*}
\Delta x_{\mathrm{edit}}^\star
=\underbrace{x_{\mathrm{tgt}}-x_{\mathrm{cond}}}_{\text{reference edit displacement}}
-\underbrace{(\widetilde x_{\mathrm{cond}}-x_{\mathrm{cond}})}_{\text{input deviation}}.
\end{equation*}
Retaining the reference label $v^\star$ lets both parts enter the supervision; if the input-path slope $n-\widetilde x_{\mathrm{cond}}$ were used as the label instead, the corresponding target edit displacement would be zero.

\paragraph{Loss reduction and gradient.}
Let $d$ be the number of latent elements of the sample. For both noising branches the per-sample loss is
\begin{equation*}
\ell_{\mathrm{ERCE}}
=\frac{\omega(\sigma)}{d}\left\|v_\theta(x_\sigma,\widetilde{\mathcal C}_k,\sigma)-v^\star\right\|_2^2,
\quad
\mathcal L_{\mathrm{ERCE}}=\mathbb E[\ell_{\mathrm{ERCE}}].
\end{equation*}
The expectation covers sampling of training samples, residual replay, noising branches, noise, and noise proportions. When differentiating, the state, condition, and reference label are fixed, and the student gradient is
\begin{equation*}
\nabla_\theta\ell_{\mathrm{ERCE}}
=\left(\frac{\partial v_\theta}{\partial\theta}\right)^{\!\top}
\frac{2\omega(\sigma)}{d}(v_\theta-v^\star).
\end{equation*}
The displacement form gives the same gradient: $\Delta x_{\mathrm{edit}}^\theta-\Delta x_{\mathrm{edit}}^\star=-(v_\theta-v^\star)$ and $\partial\Delta x_{\mathrm{edit}}^\theta/\partial v_\theta=-\mathbf I$, so the two minus signs cancel.

\begin{figure}[htbp]
\centering
\includegraphics[width=\linewidth]{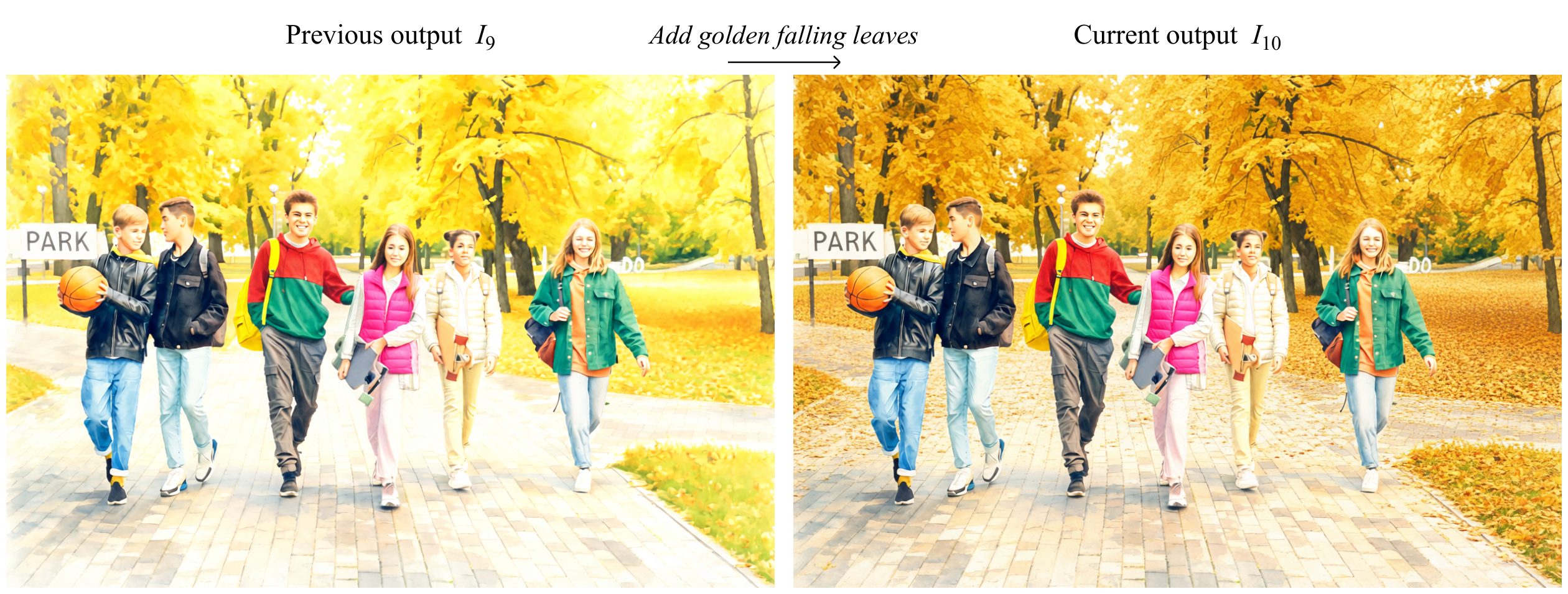}
\caption{\textbf{Consecutive outputs before and after adding golden falling leaves.} Left: the previous output $I_9$. Right: the output $I_{10}$ after the current edit.}
\label{fig:autumn-correction}
\end{figure}

\paragraph{An example from a multi-turn edit.}
Figure~\ref{fig:autumn-correction} shows consecutive outputs from Drift Rehearsal on the same edit sequence. In $I_9$, large areas of the tree canopy behind the people appear washed out. The instruction at turn 10 asks for golden falling leaves. More leaves are visible in $I_{10}$, and the canopy appears less washed out, with more distinct branches and foliage.

\subsection{Normalization and Surrogate Loss of Student-Rollout DMD}
\label{sec:distill_details}

\paragraph{Generated history and supervision condition.}
Given the source $I_0$ and the instruction sequence, at turn $k$ the student, conditioned on $\mathcal C_k=(I_{k-1},c_k)$, completes all denoising steps and obtains the endpoint latent $x_{k,\mathrm{out}}$. Its decoded image $I_k$ enters the next turn and forms the student's own editing history. Both the teacher and the fake model are conditioned on the source and cumulative instructions $\mathcal C_k^T=(I_0,c_{1:k})$: the frozen teacher provides guidance toward the target distribution, and the fake model fits the distribution of endpoints that the student generates along these instructions~\cite{yin2024dmd,yin2024dmd2}.

\paragraph{Endpoint re-noising and fake-model fitting.}
We independently sample a re-noising proportion $\tau$ and Gaussian noise $\xi\sim\mathcal N(0,\mathbf I)$ and construct
\begin{equation*}
x_\tau=(1-\tau)\operatorname{sg}(x_{k,\mathrm{out}})+\tau\xi,
\end{equation*}
where $\operatorname{sg}$ denotes stop-gradient. The velocity label of this interpolation is $\xi-\operatorname{sg}(x_{k,\mathrm{out}})$. The fake model regresses this velocity by flow matching under condition $\mathcal C_k^T$; this fit updates only the fake model, with the student endpoint as a fixed target.

\paragraph{Endpoint distillation signal.}
Let $v_T$ and $v_F$ be the velocity predictions of the teacher and the fake model at the same $(x_\tau,\mathcal C_k^T,\tau)$. The corresponding clean-latent estimates are
\begin{equation*}
\widehat x_{0,T}=x_\tau-\tau v_T,
\qquad
\widehat x_{0,F}=x_\tau-\tau v_F,
\end{equation*}
where subscript $0$ denotes the zero-noise state. The two estimates differ by $\widehat x_{0,F}-\widehat x_{0,T}=\tau(v_T-v_F)$. Normalizing by the element-wise mean absolute difference between the student endpoint and the teacher estimate gives
\begin{equation*}
\begin{aligned}
a_{\mathrm{norm}}
&=\operatorname{sg}\!\left[
\max\!\left\{\operatorname{mean}\left|x_{k,\mathrm{out}}-\widehat x_{0,T}\right|,10^{-3}\right\}
\right],\\
g_{\mathrm{out}}
&=\operatorname{sg}\!\left[
\frac{\tau(v_T-v_F)}{a_{\mathrm{norm}}}
\right].
\end{aligned}
\end{equation*}
Normalization is computed per sample, and the lower bound prevents a vanishing denominator. $g_{\mathrm{out}}$ has the same shape as the student endpoint.

\paragraph{Surrogate loss and student gradient.}
We take $\operatorname{sg}(x_{k,\mathrm{out}}-g_{\mathrm{out}})$ as a fixed regression target. With $d$ latent elements in the current endpoint, the surrogate loss of main-paper Fig.~3(b) is
\begin{equation*}
\mathcal L_{\mathrm{distill}}
=\mathbb E\!\left[
\frac{1}{2d}
\left\|x_{k,\mathrm{out}}-\operatorname{sg}(x_{k,\mathrm{out}}-g_{\mathrm{out}})\right\|_2^2
\right].
\end{equation*}
The expectation covers the student's generated histories, current-turn sampling, and independent re-noising. In the forward computation the regression error equals $g_{\mathrm{out}}$, and back-propagation passes only through the student endpoint outside the stop-gradient operator. The per-sample endpoint gradient is therefore $g_{\mathrm{out}}/d$, with endpoint-space descent direction $-g_{\mathrm{out}}/d$, proportional to $\widehat x_{0,T}-\widehat x_{0,F}$ when $\tau>0$. Let $J_\theta$ be the Jacobian of the endpoint with respect to the student parameters along the retained backward path. Then
\begin{equation*}
\begin{aligned}
w_{\mathrm{distill}}&=\frac{\tau}{d\,a_{\mathrm{norm}}},\\
\nabla_\theta\mathcal L_{\mathrm{distill}}
&=\mathbb E\!\left[J_\theta^\top\frac{g_{\mathrm{out}}}{d}\right]\\
&=\mathbb E\!\left[J_\theta^\top\operatorname{sg}\!\left(w_{\mathrm{distill}}(v_T-v_F)\right)\right].
\end{aligned}
\end{equation*}
$w_{\mathrm{distill}}$ is a per-sample scale determined by $\tau$, $d$, and $a_{\mathrm{norm}}$, whereas $\lambda_{\mathrm{distill}}$ in main-paper Sec.~3.4 is the global loss weight in joint training. The training order, alternating updates, and the truncation boundary of $J_\theta$ are in Sec.~\ref{sec:joint_details}.

\subsection{Joint Optimization and Gradient Boundaries}
\label{sec:joint_details}

\paragraph{Stage transition.}
The first stage trains the student with ERCE only. The second stage initializes the student and the fake model from the weights of that student; with the student fixed, the fake model is pre-fitted on its complete sampling endpoints before alternating updates begin. The teacher is never updated in either stage.

\paragraph{Alternating updates.}
For a fake-model update, we detach the student endpoint and optimize only the flow-matching objective in Sec.~\ref{sec:distill_details}. For a student update, we fix the teacher and fake model, average the ERCE and distillation losses over their respective samples, and combine them with the weights in main-paper Sec.~3.4.

\paragraph{Backward path of the student.}
The replayed residuals, perturbed inputs, and reference labels of ERCE are fixed quantities, and gradients pass only through the current velocity prediction. Student-Rollout DMD runs the complete sampling of the current turn but retains the backward path only for a contiguous suffix of denoising steps; states before the truncation boundary and the existing editing history are detached. $J_\theta$ is computed along this path.

When constructing the distillation signal, we re-noise $\operatorname{sg}(x_{k,\mathrm{out}})$ and detach the teacher and fake-model predictions and the normalization weight. The student endpoint in the surrogate loss retains its gradient through the final denoising steps. Section~\ref{sec:training_config} gives the pre-fitting count, update ratio and number of retained steps.

\FloatBarrier\section{MTER-Bench}
\label{sec:supp_c}
\subsection{Source Images and Editing Chains}
The Multi-Turn Editing Reliability Benchmark (MTER-Bench) contains 100 twelve-turn editing chains with 1,200 English instructions. The source images do not overlap with the training images. There are 50 source images collected from Unsplash and Pexels, and 50 generated source images, spanning seven topics: people, animals, cities, natural scenery, food, technology and robotics, and anime (Table~\ref{tab:mter_sources}). Generated sources use Qwen-Image-2.1~\cite{qwen2026image21} at $1344\times768$, with 40 sampling steps and CFG~1.0. Scene design considers the objects to be edited, the content to be preserved, and their discernibility in the frame. We will release the source images, editing instructions and per-turn requirement ledgers, together with the judging prompt templates and a script for computing cumulative success.

\begin{table}[!htbp]
\centering
\caption{\textbf{Topic distribution of MTER-Bench source images.} Collected and generated columns give image counts; totals give counts and percentages.}
\label{tab:mter_sources}
\papertablestyle
\setlength{\tabcolsep}{4pt}
\begin{tabularx}{\linewidth}{@{}L*{3}{>{\raggedleft\arraybackslash}p{.16\linewidth}}@{}}
\toprule
Topic & Collected & Generated & Total (of 100) \\
\midrule
People & 9 & 9 & 18 (18\%) \\
Animals & 8 & 8 & 16 (16\%) \\
Cities & 8 & 8 & 16 (16\%) \\
Natural scenery & 8 & 8 & 16 (16\%) \\
Food & 5 & 5 & 10 (10\%) \\
Technology \& robotics & 8 & 8 & 16 (16\%) \\
Anime & 4 & 4 & 8 (8\%) \\
\midrule
\textbf{Total} & \textbf{50} & \textbf{50} & \textbf{100 (100\%)} \\
\bottomrule
\end{tabularx}
\end{table}

\paragraph{Editing-chain design.}
Instructions cover local object and person edits, text and symbols, scene and global appearance changes, and framing and layout adjustments. Each instruction is assigned to one category according to its primary operation; for example, text and symbol edits account for 14.9\% of instructions and occur in 98\% of chains (Table~\ref{tab:mter_ops}). The order and repetition of operations depend on the source content and preceding edits.

\begin{table}[!htbp]
\centering
\caption{\textbf{Editing-instruction distribution and chain coverage in MTER-Bench.} Count gives the number of instructions; share and chain coverage are percentages.}
\label{tab:mter_ops}
\papertablestyle
\setlength{\tabcolsep}{4pt}
\begin{tabularx}{\linewidth}{@{}L*{3}{>{\raggedleft\arraybackslash}p{.16\linewidth}}@{}}
\toprule
Edit type & Count & Share & Chain coverage \\
\midrule
Object operations and attributes & 358 & 29.8\% & 100\% \\
Person attributes and actions & 222 & 18.5\% & 91\% \\
Text and symbols & 179 & 14.9\% & 98\% \\
Lighting and color & 136 & 11.3\% & 95\% \\
Scene and background & 134 & 11.2\% & 97\% \\
Artistic style & 101 & 8.4\% & 100\% \\
Layout and canvas extension & 36 & 3.0\% & 36\% \\
Zoom and framing & 34 & 2.8\% & 34\% \\
\midrule
\textbf{Total} & \textbf{1,200} & \textbf{100.0\%} & \textbf{100\%} \\
\bottomrule
\end{tabularx}
\end{table}

Table~\ref{tab:mter_ops} describes coverage by each instruction's primary operation. Evaluation separately uses the instruction text and its scope to select local, person, text, global-appearance or geometric judging branches.

GPT-5.5 assists with drafting benchmark editing instructions from the source images. All 1,200 instructions underwent human review. Review focuses on target visibility, clarity of the requested operation, conflicts between turns, and whether later targets remain discernible after framing changes.

Existing requirements remain valid unless superseded or canceled by later instructions. All methods use the same source images and instruction order.

\Needspace{8\baselineskip}
\subsection{Evaluation Protocol and Requirement Ledger}
\label{sec:evaluation}
\paragraph{MTER-Bench inference settings.}
The same-backbone comparisons on Qwen-Image-Edit-2511 use about 1 megapixel, 40 steps and CFG~4. MT Forcing~\cite{chen2026mtforcing} follows its official inference settings: about 1080p, 8 steps, CFG~1, and the source image with the complete history cache. Nano Banana 2 receives one image and the unmodified current instruction per turn: the source image at turn one, then its own preceding output, with no additional history. For seed settings, see Sec.~\ref{sec:seed_protocol}.

MT-OPSD uses its public 2511 LoRA weights. The main comparison uses the shared inference settings above; the seed control in Sec.~\ref{sec:seed_protocol} retains the public configuration ($512\times512$, 30 steps).

FreqEdit and VAE-LFA both correct Qwen-Image-Edit-2511 at inference time but carry different information across turns. FreqEdit reads the preceding RGB output at each turn. VAE-LFA does the same in its vision-language branch; from turn two onward, its VAE condition uses the preceding corrected latent, and it maintains an exponential moving average of low-frequency latent statistics within each chain.

FreqEdit retains the correction parameters of its official Qwen example~\cite{liao2025freqedit}: two-level db4 wavelet injection during the first 30\% of denoising steps (12 of 40), spatially adaptive weights with base weight 2.0 and $\gamma=1.6$, and a trajectory-compensation interval of four steps. VAE-LFA adapts the official low-frequency momentum implementation to the Qwen backbone~\cite{wang2026vaelfa}. It extracts low frequencies with $9\times9$ average pooling in raw VAE latent coordinates, using EMA decays of 0.95 for channel means and 0.85 for channel log standard deviations. History statistics reset independently for each editing chain.

\paragraph{Requirement ledger.}
Qwen3.8-27B constructs a turn-by-turn ledger for each chain using only its source image and ordered instructions. The ledger records which objects and attributes should persist and which requirements later instructions revise or cancel. We randomly sampled 20 chains from each source-image group (collected and generated) and manually checked every turn of these 40 ledgers. All methods use the same ledger, fixed before scoring.
\paragraph{A worked requirement ledger.}
The excerpt in main-paper Fig.~4(c) shows turn four of the same chain as Table~\ref{tab:ledger_example}. The ledger records the state specified by the source and instructions. The field \texttt{since\_turn} identifies when an attribute requirement took effect and \texttt{origin\_turn} when an entity was introduced.
\begin{table*}[t]
\centering
\caption{\textbf{Selected fields in the turn-four requirement ledger.} Each field is shown with its expected value or status and the turn when it took effect.}
\label{tab:ledger_example}
\papertablestyle
\begin{tabularx}{\textwidth}{@{}l >{\hsize=1.2\hsize\raggedright\arraybackslash}X c >{\hsize=.8\hsize\raggedright\arraybackslash}X@{}}
\toprule
Entity & Ledger fields and values & Effective turn & Turn-four check \\
\midrule
\texttt{mug\_1} & \texttt{required.text.expected}: FERN; \texttt{required.text\_color.expected}: white & 1 (both) & Cons checks that the white lettering persists. \\
\texttt{person\_1} & \texttt{required.expression.expected}: gently and naturally smiling & 2 & Cons checks the previously requested smile. \\
\texttt{books\_1} & \texttt{excluded.presence.status}: \texttt{legally\_removed} & 3 & Cons checks for reappearance. \\
\texttt{saucer\_1} & \texttt{required.presence.expected}: true; \texttt{required.color.expected}: red; \texttt{required.position.expected}: beneath the blue enamel mug & 4 (all; origin 4) & IF checks the new addition. \\
\bottomrule
\end{tabularx}
\end{table*}
The mug and the person enter the regular Cons entity list because their requirements predate turn four. The removal supersedes the books' earlier presence. The saucer enters the persistence checks on later turns while its attributes remain valid. When a new edit changes one attribute of an existing object, Cons still checks its other persistent attributes.

\paragraph{Judging inputs and responsibilities.}
Qwen3.8-27B~\cite{qwen2026qwen38} judges the three dimensions separately. IF compares the preceding input $I_{k-1}$ with the current output $I_k$ under the current instruction, checking the target, operation, direction, and degree of change. For local, person, and text edits, paired magnified views can supplement both IF and Cons judgments (Sec.~\ref{sec:supp_h}). Cons receives the source $I_0=S$, current output, instruction history, and the corresponding ledger. Attributes introduced or modified in the current turn are assessed by IF. Cons instead checks still-valid prior content, unauthorized additions, and reappearance of objects removed as instructed. Inherited deviations remain subject to the current valid requirements. Cons also receives the fraction of changed pixels between consecutive images, DINO similarities to the preceding image and source, and SSIM relative to the source as auxiliary evidence.

The DINO similarities use the pretrained DINOv2 encoder (\texttt{facebook/dinov2-base}, ViT-B/14)~\cite{oquab2023dinov2}. The full RGB image is resized directly to 224$\times$224 by area interpolation, without center cropping. Pixels are scaled to $[0,1]$ and normalized with mean $(0.485, 0.456, 0.406)$ and standard deviation $(0.229, 0.224, 0.225)$. We L2-normalize the final-layer CLS features and compute their cosine similarity, rounded to four decimal places for judging.

\paragraph{Current-image quality.}
The judge examines the current image and two overlapping detail views for material, texture, and structural defects, and assesses composition, lighting, and color in the full image. It uses the requested style to distinguish intentional simplification from rendering defects. Technical quality and aesthetics are each scored from 0 to 4. Quality takes the lower score.

\paragraph{Scores and cumulative success.}
Each dimension receives an integer score from 0 to 4: failed/unusable, severe defect, clear defect, minor defect, or no detectable defect, respectively. A score of at least 3 passes. The detailed Cons severity rules are given in the \hyperref[sec:cons_template]{Cons template}. Per-turn pass rates use the fixed denominator of 100 chains. Cumulative success $\mathrm{SR}_k$ requires all three dimensions to pass in every one of the first $k$ turns; later recovery does not erase an earlier failure. The judge assigns a score even for details that are difficult to discern and records uncertainty in its rationale.

\paragraph{Color difference ($\Delta E_{00}$).}
We use CIEDE2000~\cite{sharma2005ciede2000} to compute corresponding-pixel color differences in CIELAB and take the full-image mean. Each chain initially uses its source image as the reference. Reference updates follow the scope authorized by the instruction. Geometric changes to framing or canvas, whole-image changes in style, tone, exposure or lighting, and scene-wide changes in weather, season or time of day update the reference. Joint changes to regions such as the background and ground trigger an update only when they together constitute such a scene-wide environmental change. We omit color difference for these turns and use each method's output as its reference until the next update. Edits restricted to a window view, sky, background, specified object or surface, including regional brushwork, local lights and haze, retain the existing reference. Update turns depend only on the instructions and are shared by all methods and configurations. The reference has a maximum side length of 512 pixels; the current output is resized to match it. We use the D65 white point and unit parametric weights, without geometric registration. We aggregate the full-image means with equal weight per applicable output, excluding reference-update turns.

Smaller values indicate colors closer to the current segment reference. Color difference measures the magnitude of color change, including authorized regional edits, and does not directly assess editing correctness.

Main-table IF/Cons/Quality columns report per-turn rates over all 100 chains; ablation columns pool 1,200 outputs per configuration.

Section~\ref{sec:supp_h} gives the prompts, conditional fragments and output fields for each judging dimension.

\FloatBarrier\section{Implementation and Public Benchmark Evaluation}
\label{sec:supp_d}
\subsection{Training and Base Configuration}
\label{sec:training_config}

\paragraph{Model and optimization.}
The main experiments use the 2511 version of Qwen-Image-Edit~\cite{qwen2025imageedit2511}. Following the two-stage schedule in main-paper Sec.~3.4, the student receives 475 ERCE updates followed by 80 joint updates. The first-stage learning rate is $10^{-4}$, and the learning rates of the student and the fake model in the joint stage are both $2\times10^{-5}$; the joint weights are $\lambda_{\mathrm{ERCE}}=0.25$ and $\lambda_{\mathrm{distill}}=1$. The distillation teacher is the frozen base model. The LoRA rank and scaling parameter are both set to 128. We use AdamW with $\beta=(0.9,0.999)$, $\epsilon=10^{-8}$, and weight decay 0.01.

\paragraph{Training data sources.}
Source images come from the Pico-Banana-400K source pool~\cite{qian2025picobanana}. Qwen3.8-27B drafts multi-turn training instructions, and Qwen-Image-Edit-2511~\cite{qwen2025imageedit2511} generates the reference trajectories. Stage 1 uses 461 complete ten-turn chains (4,610 pairs). Joint training uses 4,967 quality-filtered reference pairs and their corresponding 1,776 ten-turn instruction chains. Paired supervision retains consecutive prefixes receiving full quality-check scores, while student rollout executes the complete ten-turn instructions.

\paragraph{Training batches.}
Each stage-1 update uses 32 reference pairs. Each joint student update uses 64 reference pairs and 32 complete student sampling endpoints. Each active chain advances by one turn per update and is replaced after ten turns.

\paragraph{Fake-model updates and endpoint reuse.}
Pre-fitting uses 160 complete first-turn ($k=1$) endpoints generated by the student for 5 fake-model updates. During joint training, each batch of 32 endpoints is first used for 5 fake-model updates and then for the distillation term in one joint student update.

\paragraph{Complete sampling and CFG.}
The student runs 40 sampling steps per editing turn with CFG~4, retaining gradients only through the last 8 consecutive steps. ERCE and fake-model flow-matching training, as well as teacher and fake-model velocity predictions for distillation, use only the conditional branch (CFG~1). At turn $k$, the teacher prompt lists the first $k$ editing instructions in their original order, one numbered instruction per line. It asks the teacher to edit the source image directly to the final state, giving later instructions precedence when they revise earlier requirements.

\paragraph{Endpoint re-noising.}
The re-noising proportion follows $\tau\sim\mathcal U(0.1,0.9)$. Each fake-model update draws a new re-noising proportion and Gaussian noise. Each student distillation step draws these quantities separately and supplies the same resulting noisy endpoint to both the teacher and the fake model to compute the distillation signal.

\paragraph{Residual bank and replay.}
The residual bank is partitioned by 50 noise-time intervals and by latent shape, with at most 128 residuals per group. At replay, residuals are sampled uniformly from all residuals of matching shape, matching only on latent shape and not on the current instruction or image content. The injection amplitude $\gamma$ is the product of a fixed strength and a per-sample random factor; the default fixed strength is 1, and the random factor follows $\mathcal U(0.8,1.2)$. Each sample keeps the unperturbed input with probability 0.5, and the rest attempt replay with probability 0.9; the first turn receives no residual perturbation. When no same-shape entry is available, the unperturbed input is used.

\paragraph{ERCE noising and loss.}
The input-noising branch is sampled with probability 0.5, independently of the residual perturbation; when the input and target latent shapes do not match, target noising is used. Training samples the time index uniformly from the native 1000-step schedule and takes the corresponding $\sigma$. Both branches use the reference label $n-x_{\mathrm{tgt}}$, the velocity loss is averaged over elements, and the time weight is $\omega(\sigma)=1$.

\paragraph{Compute accounting.}
Both stages use 32 NVIDIA H20 GPUs. Recorded update times total 72.0 GPU-hours for 475 ERCE updates, 7.7 for 5 fake-model pre-fitting updates, and 271.7 for 80 joint updates, or 351.4 GPU-hours in total. Pre-fitting includes generation of its 160 student endpoints. Joint-update timing includes student rollouts, paired supervision, fake-model updates, teacher/fake queries and student backpropagation. The update timings exclude model loading, checkpoint I/O, inter-stage waits, reference-data construction and evaluation.

Inference uses only the LoRA-adapted student. At the matched base's 40-step/CFG-4 setting it adds no sampling steps or backbone forward evaluations.

\subsection{Fixed versus Per-Turn Seeds in Multi-Turn Editing}
\label{sec:seed_protocol}
\begin{figure*}[!t]
  \centering
  \newcommand{\SC}[2]{\raisebox{-.5\height}{\cropcell{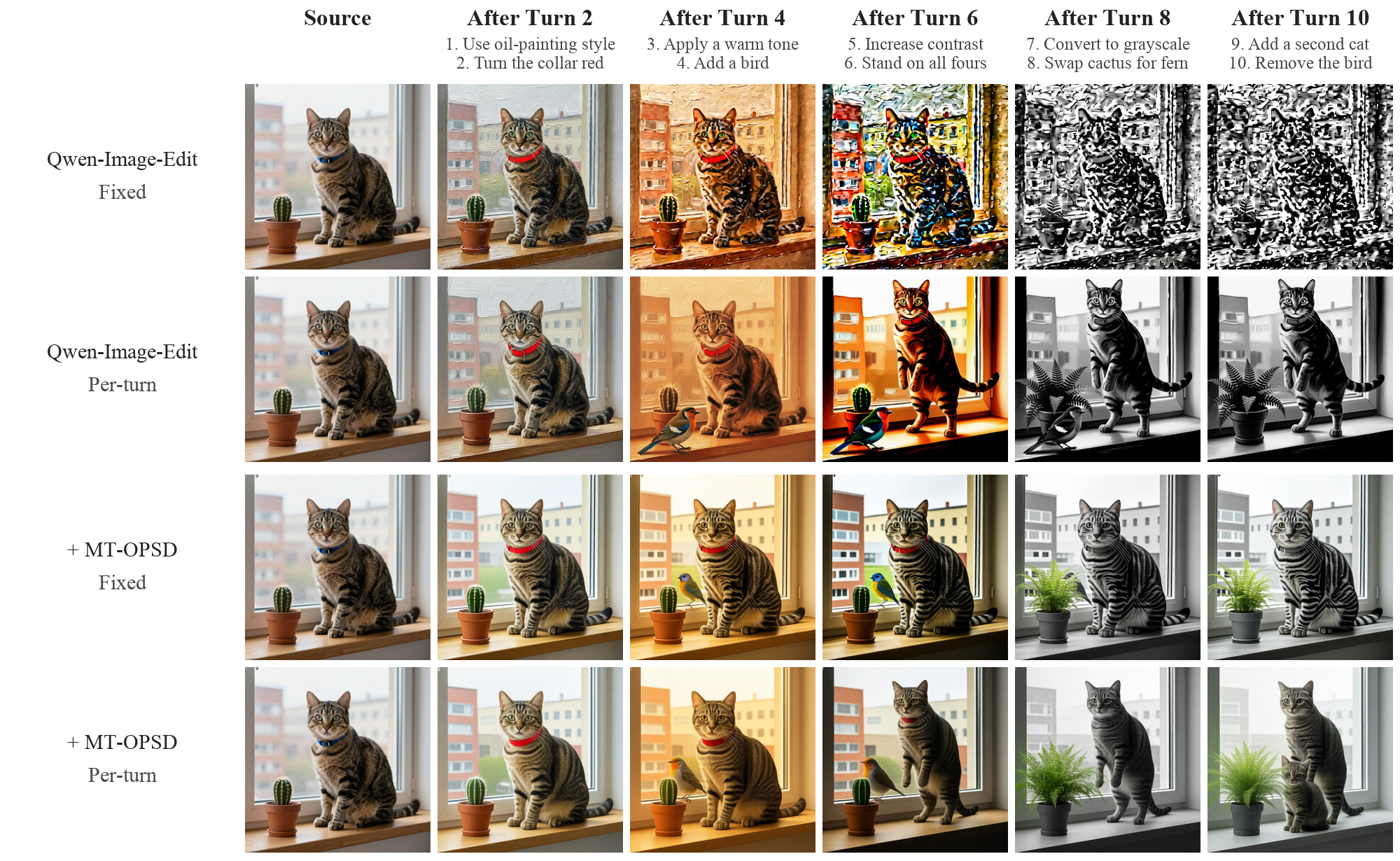}{1}{1}{#1}{#2}{265}{265}{1230}{\dimexpr(.84\linewidth-26pt)/6\relax}}}
  \footnotesize\setlength{\tabcolsep}{2pt}
  \begin{tabular}{@{}m{0.16\textwidth}cccccc@{}}
    & Source & Turn 2 & Turn 4 & Turn 6 & Turn 8 & Turn 10\\
    \shortstack[l]{\textbf{Qwen-Image-Edit}\\Fixed} & \SC{350}{120} & \SC{625}{120} & \SC{900}{120} & \SC{1175}{120} & \SC{1450}{120} & \SC{1725}{120}\\
    \shortstack[l]{\textbf{Qwen-Image-Edit}\\Per-turn} & \SC{350}{395} & \SC{625}{395} & \SC{900}{395} & \SC{1175}{395} & \SC{1450}{395} & \SC{1725}{395}\\
    \shortstack[l]{\textbf{+MT-OPSD}\\Fixed} & \SC{350}{678} & \SC{625}{678} & \SC{900}{678} & \SC{1175}{678} & \SC{1450}{678} & \SC{1725}{678}\\
    \shortstack[l]{\textbf{+MT-OPSD}\\Per-turn} & \SC{350}{953} & \SC{625}{953} & \SC{900}{953} & \SC{1175}{953} & \SC{1450}{953} & \SC{1725}{953}\\
  \end{tabular}
  \caption{\textbf{Cat editing under fixed and per-turn seeds.} Columns show outputs after paired edits: Oil painting / red collar; Warm tone / add bird; Contrast / stand on all fours; Grayscale / replace cactus; Add second cat / remove bird.}
  \label{fig:seed_cat}
\end{figure*}

\begin{figure*}[!t]
  \centering
  \newcommand{\SC}[2]{\raisebox{-.5\height}{\cropcell{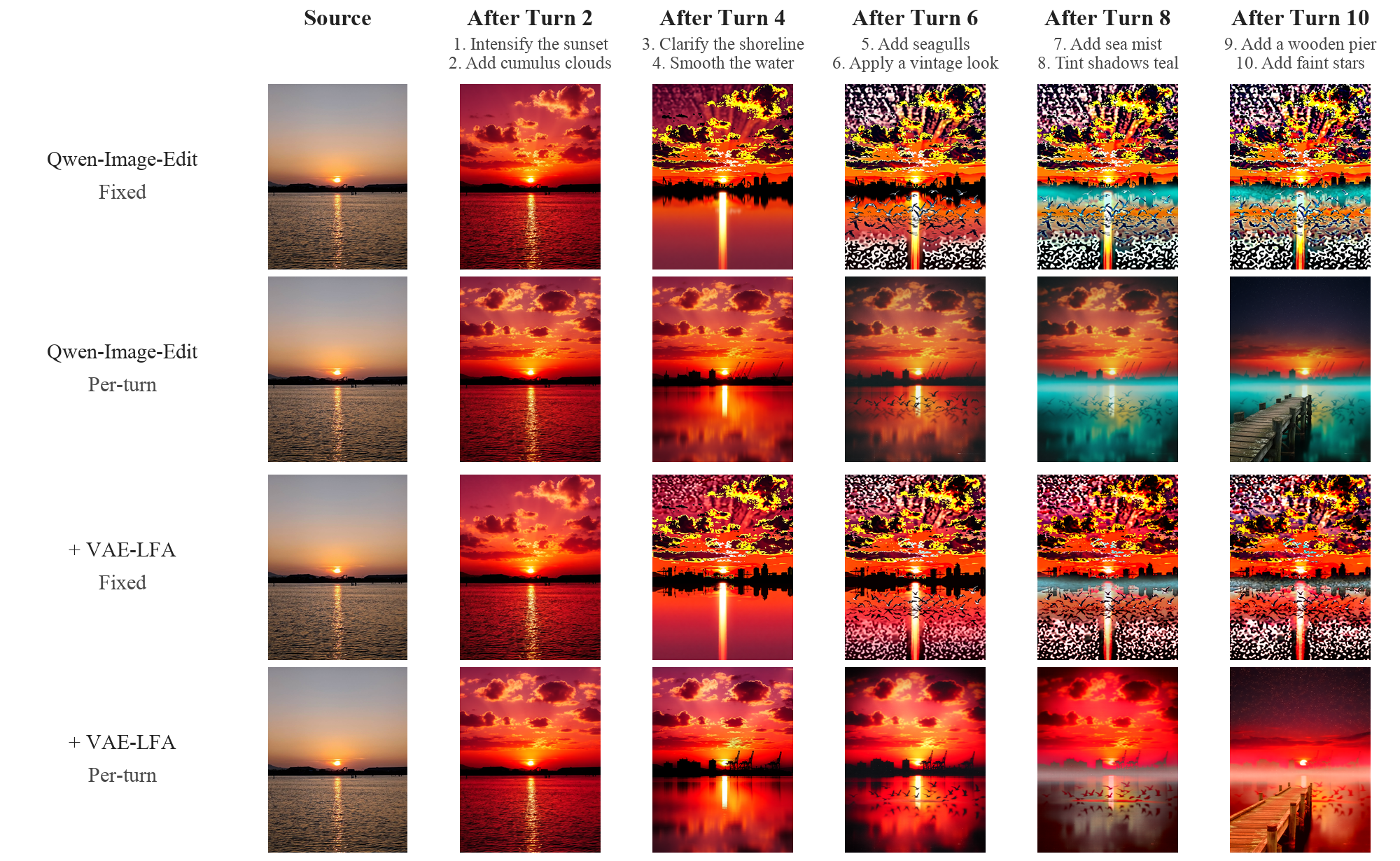}{1}{1}{#1}{#2}{199}{265}{1230}{\dimexpr(.84\linewidth-26pt)/6\relax}}}
  \footnotesize\setlength{\tabcolsep}{2pt}
  \begin{tabular}{@{}m{0.16\textwidth}cccccc@{}}
    & Source & Turn 2 & Turn 4 & Turn 6 & Turn 8 & Turn 10\\
    \shortstack[l]{\textbf{Qwen-Image-Edit}\\Fixed} & \SC{383}{120} & \SC{657}{120} & \SC{932}{120} & \SC{1207}{120} & \SC{1482}{120} & \SC{1757}{120}\\
    \shortstack[l]{\textbf{Qwen-Image-Edit}\\Per-turn} & \SC{383}{395} & \SC{657}{395} & \SC{932}{395} & \SC{1207}{395} & \SC{1482}{395} & \SC{1757}{395}\\
    \shortstack[l]{\textbf{+VAE-LFA}\\Fixed} & \SC{383}{678} & \SC{657}{678} & \SC{932}{678} & \SC{1207}{678} & \SC{1482}{678} & \SC{1757}{678}\\
    \shortstack[l]{\textbf{+VAE-LFA}\\Per-turn} & \SC{383}{953} & \SC{657}{953} & \SC{932}{953} & \SC{1207}{953} & \SC{1482}{953} & \SC{1757}{953}\\
  \end{tabular}
  \caption{\textbf{Seascape editing under fixed and per-turn seeds.} Columns show outputs after paired edits: Intensify sunset / add clouds; Clarify shore / smooth water; Add gulls / vintage look; Add mist / teal shadows; Add pier / faint stars.}
  \label{fig:seed_vaelfa}
\end{figure*}

Each edit inherits the previous output, but sampling also requires initial noise. Even on identical instruction chains, comparing editors therefore requires controlling whether the seed is reused or changed across turns. On five-turn MSE-Benchmark chains, we vary only the seed protocol within each comparison and measure final-turn cumulative success (Tables~\ref{tab:seed_mtopsd} and~\ref{tab:seed_vaelfa}). Two ten-turn examples illustrate how texture and objects change across turns (Figs.~\ref{fig:seed_cat} and~\ref{fig:seed_vaelfa}).

\paragraph{Seed protocols.}
A fixed seed resets the random number generator to the same seed at each turn. With the same device, noise shape and sequence of random-number calls, this reproduces the same initial noise. The per-turn protocol assigns each turn a different reproducible seed. In the main evaluation, this seed is $1000i+37k$, where $i$ indexes samples within the benchmark starting at zero and $k$ indexes turns starting at one. Local methods with seed control use the same seed for each sample and turn. We did not pass a seed in Nano Banana 2 or GPT-Image-2 API requests.

\paragraph{Paired comparison under the public MT-OPSD configuration.}
We compare fixed and per-turn seeds separately for Qwen-Image-Edit and MT-OPSD on the same 100 five-turn MSE-Benchmark chains. Both protocols use the public MT-OPSD inference settings ($512\times512$, 30 denoising steps and CFG~4) and the same scoring rules. The fixed protocol resets the seed to 42 at each turn, as in the public configuration~\cite{zhao2026mtopsd}.

With per-turn seeds, five-turn cumulative success rises from 0\% to 48\% for the base (paired difference of 48 percentage points, 95\% CI [38, 58], two-sided exact McNemar $p<0.0001$) and from 29\% to 42\% for MT-OPSD (13 points, exact McNemar $p=0.041$; Table~\ref{tab:seed_mtopsd}). The protocol also changes the ordering of the point estimates: MT-OPSD scores higher with a fixed seed, and the base scores higher with per-turn seeds.

In Fig.~\ref{fig:seed_cat}, the fixed-seed base develops large patches of texture artifacts in the second half of the chain. Texture degradation is milder in the other three trajectories. With per-turn seeds, both editors add the kitten at turn nine. When asked to remove the bird at turn ten, the base also removes the kitten, while MT-OPSD retains it. With a fixed seed, MT-OPSD misses the request to add the kitten at turn nine.

\paragraph{Base and VAE-LFA under the main inference settings.}
Table~\ref{tab:seed_vaelfa} compares the protocols on 100 five-turn MSE-Benchmark chains at about 1 megapixel, with 40 denoising steps and CFG~4. The per-turn results come from Table~\ref{tab:mse_full} and use the main evaluation seed formula. With a fixed seed, neither method passes all five turns on any chain. With per-turn seeds, five-turn success reaches 52\% for the base and 34\% for VAE-LFA.

\begin{table}[H]
\centering
\begin{minipage}[t]{.49\linewidth}
\vspace{0pt}\captionsetup{font=footnotesize}
\begin{minipage}[t][30pt][t]{\linewidth}
\caption{\textbf{Five-turn cumulative success on the same 100 MSE-Benchmark chains under two seed protocols (\%).}}
\label{tab:seed_mtopsd}
\end{minipage}
\papertablestyle
\fontsize{9}{11}\selectfont
\setlength{\tabcolsep}{2pt}
\begin{tabularx}{\linewidth}{@{}Lrr@{}}
\toprule
Method & \shortstack[r]{Fixed\\seed} & \shortstack[r]{Per-turn\\seed} \\
\midrule
Qwen-Image-Edit & 0 & 48 \\
Qwen-Image-Edit + MT-OPSD & 29 & 42 \\
\bottomrule
\end{tabularx}
\end{minipage}\hfill
\begin{minipage}[t]{.49\linewidth}
\vspace{0pt}\captionsetup{font=footnotesize}
\begin{minipage}[t][30pt][t]{\linewidth}
\caption{\textbf{Five-turn cumulative success under two seed protocols (\%).}}
\label{tab:seed_vaelfa}
\end{minipage}
\papertablestyle
\fontsize{9}{11}\selectfont
\begin{tabularx}{\linewidth}{@{}Lrr@{}}
\toprule
Method & \shortstack[r]{Fixed\\seed} & \shortstack[r]{Per-turn\\seed} \\
\midrule
Qwen-Image-Edit & 0 & 52 \\
Qwen-Image-Edit + VAE-LFA & 0 & 34 \\
\bottomrule
\end{tabularx}
\end{minipage}
\end{table}

Figure~\ref{fig:seed_vaelfa} shows the seascape and ten instructions released by the VAE-LFA authors~\cite{wang2026vaelfa}. In this qualitative example, the fixed protocol uses seed 42 throughout and the per-turn protocol uses seeds 42--51. Both editors show visible texture artifacts by turn four with a fixed seed, and milder degradation with per-turn seeds. At turn eight, the instruction calls for cyan shadows. The base produces cyan shadows, while the VAE-LFA output remains predominantly warm red.

Recursive editing carries texture changes into the next turn. One possible explanation is that similar local changes recur under the same noise and accumulate along the trajectory. The observed artifacts are consistent with this explanation. Tables~\ref{tab:seed_mtopsd} and~\ref{tab:seed_vaelfa} directly test the effect of the seed protocol on final-turn cumulative success. In both settings, this choice materially changes final-turn cumulative success, motivating explicit reporting of the protocol and matched per-turn seeds when comparing an editor with its base.

\subsection{Evaluation and Baseline Settings on Public Benchmarks}
MSE-Benchmark~\cite{qu2025vincie} and LME-Bench~\cite{zhao2026mtopsd} each contain 100 editing sequences, covering 5 and 10 turns, respectively. The two benchmarks use their own judging rules. The primary judge is Qwen3.8-27B. The cumulative success rates $T_k$ and $\mathrm{SR}_k$ both require all of the first $k$ turns to pass. Each turn's judgment uses the source image and all outputs and instructions up to that turn, and both instruction following and consistency must exceed 6 points (out of 10).

LME-Bench additionally judges the collapse rate (CR) from the source image, current output, and cumulative instructions. Content loss and surface damage are each scored 0--2, and an output is marked damaged when the total is at least 2. If two consecutive turns are damaged, collapse is counted from the first of these two turns. The MSE-Benchmark results of VINCIE-7B~\cite{qu2025vincie} come from re-evaluating public outputs.

\paragraph{Inference configuration of the auxiliary evaluation (Tables~\ref{tab:mse_full}--\ref{tab:lme_full}).}
Our method and the Qwen-Image-Edit base both run at about 1 megapixel with 40 denoising steps per turn and a classifier-free guidance (CFG) scale of 4, with norm rescaling of the guided prediction. In each turn the previous turn's RGB output is the input, and the per-turn seeds of Sec.~\ref{sec:seed_protocol} are used.

\paragraph{MT Forcing and MT-OPSD inference settings (Tables~\ref{tab:mse_full}--\ref{tab:lme_full}).}
MT Forcing~\cite{chen2026mtforcing} uses public weights and reproduces inference under the public setting at about 1080p, with 8 model calls per turn, CFG scale 1, and the full history cache retained. The MT-OPSD rows at about 1 megapixel in both tables use its public weights with 40 steps, CFG~4, and per-turn seeds.

\FloatBarrier

\Needspace{12\baselineskip}
\section{Complete Quantitative Results}
\label{sec:supp_e}
\Needspace{8\baselineskip}
\subsection{Core Evaluation: MTER-Bench}
\label{sec:mter_results}
The comparison covers all twelve turns of the same 100 chains. Qwen-Image-Edit, FreqEdit, VAE-LFA, MT-OPSD and Drift Rehearsal share the editing base; MT Forcing is an independent system under its public configuration, and Nano Banana 2~\cite{google2026nanobanana2} is a proprietary editor. The comparison between the base and Drift Rehearsal measures the complete training recipe; component controls are in Sec.~\ref{sec:supp_f}.

\paragraph{Reading the tables.}
Tables~\ref{tab:mter_d1}--\ref{tab:mter_d4} trace cumulative success and per-turn pass rates. Each turn includes all 100 chains, even after a failure; cumulative success requires every dimension to pass at every turn so far. Tables~\ref{tab:mter_d6}--\ref{tab:mter_d7} report color differences on comparable outputs. For uncertainty in the twelve-turn gain, see the paired comparisons in Table~\ref{tab:mter_d8}; for a second judge's scores on the same outputs, see Table~\ref{tab:gemini_mter}. Bold numbers mark column-best results, including ties, in method-comparison tables: higher pass rates and cumulative success, and lower color difference and collapse. Blue shading identifies Drift Rehearsal.

\begingroup

\par\smallskip
\noindent\begin{minipage}[t]{\textwidth}
\vspace{0pt}
\centering
\captionof{table}{\textbf{Twelve-turn cumulative success on 100 MTER-Bench chains (\%).}}
\label{tab:mter_d1}
{\small\setlength{\tabcolsep}{2.5pt}\renewcommand{\arraystretch}{1.15}
\begin{tabularx}{\textwidth}{@{}l*{12}{R}@{}}
\toprule
Method & T1 & T2 & T3 & T4 & T5 & T6 & T7 & T8 & T9 & T10 & T11 & T12 \\
\midrule
Qwen-Image-Edit ~\cite{qwen2025imageedit2511} & 96 & 90 & 81 & 70 & 58 & 48 & 43 & 37 & 30 & 22 & 18 & 12 \\
FreqEdit ~\cite{liao2025freqedit} & 95 & 86 & 76 & 67 & 55 & 49 & 45 & 38 & 35 & 31 & 25 & 20 \\
VAE-LFA ~\cite{wang2026vaelfa} & 93 & 88 & 80 & 63 & 48 & 43 & 38 & 36 & 30 & 27 & 21 & 16 \\
MT-OPSD ~\cite{zhao2026mtopsd} & 87 & 68 & 53 & 39 & 32 & 22 & 19 & 15 & 12 & 7 & 5 & 5 \\
MT Forcing ~\cite{chen2026mtforcing} & 94 & 87 & 80 & 69 & 65 & 56 & 48 & 44 & 40 & 35 & 32 & 28 \\
Nano Banana 2 ~\cite{google2026nanobanana2} & 94 & 87 & 81 & 78 & 74 & 70 & 67 & 64 & 60 & 57 & 54 & 53 \\
\paperOursRow\oursmethod{Drift Rehearsal (Ours)} & \paperbest{97} & \paperbest{95} & \paperbest{91} & \paperbest{85} & \paperbest{80} & \paperbest{75} & \paperbest{70} & \paperbest{68} & \paperbest{64} & \paperbest{61} & \paperbest{59} & \paperbest{55} \\
\bottomrule
\end{tabularx}}
\end{minipage}
\par\smallskip
\endgroup

\begingroup

\par\smallskip
\noindent\begin{minipage}[t]{\textwidth}
\vspace{0pt}
\centering
\captionof{table}{\textbf{Instruction-following pass rates over all 100 MTER-Bench outputs at each turn (\%).}}
\label{tab:mter_d2}
{\small\setlength{\tabcolsep}{2.5pt}\renewcommand{\arraystretch}{1.15}
\begin{tabularx}{\textwidth}{@{}l*{12}{R}@{}}
\toprule
Method & T1 & T2 & T3 & T4 & T5 & T6 & T7 & T8 & T9 & T10 & T11 & T12 \\
\midrule
Qwen-Image-Edit ~\cite{qwen2025imageedit2511} & \paperbest{100} & \paperbest{100} & 99 & 99 & 99 & 99 & 98 & \paperbest{100} & 98 & 97 & 94 & 99 \\
FreqEdit ~\cite{liao2025freqedit} & 99 & \paperbest{100} & 98 & 98 & 97 & 98 & 98 & 95 & 96 & \paperbest{100} & 96 & 97 \\
VAE-LFA ~\cite{wang2026vaelfa} & 99 & 99 & 99 & \paperbest{100} & \paperbest{100} & \paperbest{100} & \paperbest{100} & 99 & \paperbest{100} & 99 & 94 & 99 \\
MT-OPSD ~\cite{zhao2026mtopsd} & 99 & 98 & 99 & 96 & \paperbest{100} & 98 & 98 & 96 & 97 & 99 & 95 & 99 \\
MT Forcing ~\cite{chen2026mtforcing} & \paperbest{100} & 98 & 99 & 99 & \paperbest{100} & \paperbest{100} & 98 & 99 & \paperbest{100} & 99 & \paperbest{100} & 98 \\
Nano Banana 2 ~\cite{google2026nanobanana2} & 98 & 99 & 99 & \paperbest{100} & \paperbest{100} & 99 & \paperbest{100} & \paperbest{100} & 99 & 99 & 99 & \paperbest{100} \\
\paperOursRow\oursmethod{Drift Rehearsal (Ours)} & \paperbest{100} & \paperbest{100} & \paperbest{100} & 99 & \paperbest{100} & \paperbest{100} & 99 & \paperbest{100} & \paperbest{100} & 99 & 99 & \paperbest{100} \\
\bottomrule
\end{tabularx}}
\end{minipage}
\par\smallskip
\endgroup

\begingroup

\par\smallskip
\noindent\begin{minipage}[t]{\textwidth}
\vspace{0pt}
\centering
\captionof{table}{\textbf{Consistency pass rates over all 100 MTER-Bench outputs at each turn (\%).}}
\label{tab:mter_d3}
{\small\setlength{\tabcolsep}{2.5pt}\renewcommand{\arraystretch}{1.15}
\begin{tabularx}{\textwidth}{@{}l*{12}{R}@{}}
\toprule
Method & T1 & T2 & T3 & T4 & T5 & T6 & T7 & T8 & T9 & T10 & T11 & T12 \\
\midrule
Qwen-Image-Edit ~\cite{qwen2025imageedit2511} & 98 & 96 & 92 & 84 & 80 & 73 & 74 & 70 & 71 & 58 & 61 & 61 \\
FreqEdit ~\cite{liao2025freqedit} & 97 & 93 & 91 & 88 & 85 & 82 & 81 & 80 & 82 & 70 & 71 & 68 \\
VAE-LFA ~\cite{wang2026vaelfa} & 96 & 95 & 90 & 78 & 72 & 72 & 73 & 71 & 67 & 61 & 63 & 55 \\
MT-OPSD ~\cite{zhao2026mtopsd} & 93 & 87 & 80 & 71 & 68 & 56 & 60 & 57 & 51 & 55 & 45 & 46 \\
MT Forcing ~\cite{chen2026mtforcing} & 94 & 93 & 92 & 88 & 84 & 79 & 81 & 73 & 76 & 68 & 73 & 65 \\
Nano Banana 2 ~\cite{google2026nanobanana2} & 96 & 92 & 91 & \paperbest{93} & 89 & \paperbest{89} & 86 & 80 & 78 & 84 & \paperbest{89} & \paperbest{89} \\
\paperOursRow\oursmethod{Drift Rehearsal (Ours)} & \paperbest{99} & \paperbest{99} & \paperbest{96} & \paperbest{93} & \paperbest{94} & \paperbest{89} & \paperbest{87} & \paperbest{86} & \paperbest{88} & \paperbest{86} & 86 & 80 \\
\bottomrule
\end{tabularx}}
\end{minipage}
\par\smallskip
\endgroup

\begingroup

\par\smallskip
\noindent\begin{minipage}[t]{\textwidth}
\vspace{0pt}
\centering
\captionof{table}{\textbf{Image-quality pass rates over all 100 MTER-Bench outputs at each turn (\%).}}
\label{tab:mter_d4}
{\small\setlength{\tabcolsep}{2.5pt}\renewcommand{\arraystretch}{1.15}
\begin{tabularx}{\textwidth}{@{}l*{12}{R}@{}}
\toprule
Method & T1 & T2 & T3 & T4 & T5 & T6 & T7 & T8 & T9 & T10 & T11 & T12 \\
\midrule
Qwen-Image-Edit ~\cite{qwen2025imageedit2511} & 98 & 97 & 96 & 93 & 95 & 97 & 99 & 97 & 97 & 95 & 97 & 95 \\
FreqEdit ~\cite{liao2025freqedit} & 98 & 96 & 98 & 96 & 92 & 97 & 96 & 96 & \paperbest{99} & 96 & \paperbest{99} & 97 \\
VAE-LFA ~\cite{wang2026vaelfa} & 97 & 98 & 96 & 95 & 93 & 96 & 96 & 98 & 97 & 95 & 97 & 94 \\
MT-OPSD ~\cite{zhao2026mtopsd} & 93 & 84 & 83 & 81 & 81 & 81 & 80 & 84 & 86 & 77 & 77 & 81 \\
MT Forcing ~\cite{chen2026mtforcing} & \paperbest{100} & 98 & 96 & 93 & 95 & 97 & 99 & 98 & 98 & \paperbest{100} & \paperbest{99} & \paperbest{98} \\
Nano Banana 2 ~\cite{google2026nanobanana2} & \paperbest{100} & \paperbest{100} & \paperbest{100} & \paperbest{99} & \paperbest{98} & \paperbest{100} & \paperbest{100} & \paperbest{100} & 98 & \paperbest{100} & 98 & \paperbest{98} \\
\paperOursRow\oursmethod{Drift Rehearsal (Ours)} & 98 & 99 & 99 & 97 & 96 & 98 & 97 & 98 & 95 & 97 & 98 & 97 \\
\bottomrule
\end{tabularx}}
\end{minipage}
\par\smallskip
\endgroup

At turn 12, Drift Rehearsal and Qwen-Image-Edit achieve IF pass rates of 100\% and 99\%, Cons pass rates of 80\% and 61\%, and Quality pass rates of 97\% and 95\%, respectively.

\paragraph{Effect of accumulated drift on current-instruction execution.}
On the same 100 MTER-Bench sources, we apply the first editing instruction to the source and to outputs after 11 or 40 consecutive preserving edits, using matched editing seeds. IF pass rates are 100\% on clean inputs and 98\% after either drift history. Both paired differences are $-2$ percentage points (source-bootstrap 95\% CI: $[-5,0]$). Together with Sec.~\ref{sec:appearance_drift} and Fig.~\ref{fig:car_noop}, these results show that the base can still execute most current instructions after visible appearance drift.

\begingroup

\par\smallskip
\noindent\begin{minipage}[t]{\textwidth}
\vspace{0pt}
\centering
\captionof{table}{\textbf{Mean color difference ($\Delta E_{00}$) by turn.} Bold marks the minimum in each column.}
\label{tab:mter_d6}
{\small\setlength{\tabcolsep}{2.5pt}\renewcommand{\arraystretch}{1.15}
\begin{tabularx}{\textwidth}{@{}l*{12}{R}@{}}
\toprule
Method / count & T1 & T2 & T3 & T4 & T5 & T6 & T7 & T8 & T9 & T10 & T11 & T12 \\
\midrule
Applicable chains & 71 & 59 & 57 & 71 & 61 & 65 & 61 & 65 & 96 & 88 & 100 & 100 \\
Qwen-Image-Edit ~\cite{qwen2025imageedit2511} & 7.17 & 10.27 & 10.22 & 10.23 & 12.01 & 10.69 & 12.04 & 12.54 & 10.95 & 12.88 & 12.93 & 13.89 \\
FreqEdit ~\cite{liao2025freqedit} & 5.71 & 8.54 & 8.98 & 7.94 & 9.34 & 8.68 & 9.60 & 10.12 & 9.04 & 10.69 & 10.71 & 11.64 \\
VAE-LFA ~\cite{wang2026vaelfa} & 7.17 & 9.38 & 9.51 & 9.92 & 11.49 & 10.69 & 11.88 & 12.21 & 11.76 & 14.02 & 14.50 & 15.59 \\
MT-OPSD ~\cite{zhao2026mtopsd} & 10.53 & 13.77 & 14.10 & 12.37 & 13.60 & 12.40 & 13.89 & 13.14 & 12.63 & 15.28 & 15.82 & 17.46 \\
MT Forcing ~\cite{chen2026mtforcing} & 6.97 & 9.63 & 11.04 & 12.41 & 13.79 & 14.70 & 16.37 & 17.27 & 17.70 & 17.96 & 18.65 & 19.19 \\
Nano Banana 2 ~\cite{google2026nanobanana2} & 5.61 & 7.72 & \paperbest{7.82} & \paperbest{6.86} & \paperbest{7.89} & \paperbest{7.09} & \paperbest{7.48} & \paperbest{7.92} & \paperbest{7.11} & \paperbest{8.89} & 9.51 & 10.59 \\
\paperOursRow\oursmethod{Drift Rehearsal (Ours)} & \paperbest{4.95} & \paperbest{7.59} & 7.84 & 7.02 & 8.52 & 8.02 & 9.29 & 9.94 & 8.66 & 9.88 & \paperbest{9.49} & \paperbest{10.49} \\
\bottomrule
\end{tabularx}}
\end{minipage}
\par\smallskip
\endgroup

\begingroup

\par\smallskip
\noindent\begin{minipage}[t]{\textwidth}
\vspace{0pt}
\begin{minipage}[t]{.35\linewidth}

\vspace{0pt}\centering\captionsetup{font=footnotesize}
\begin{minipage}[t][29pt][t]{\linewidth}
\captionof{table}{\textbf{All-turn mean color difference.} Bold marks the lowest color difference.}
\label{tab:mter_d7}
\end{minipage}
{\footnotesize\setlength{\tabcolsep}{2.5pt}\renewcommand{\arraystretch}{1.15}
\begin{tabularx}{\columnwidth}{@{}lR@{}}
\toprule
Method & $\Delta E_{00}\downarrow$ \\
\midrule
Qwen-Image-Edit ~\cite{qwen2025imageedit2511} & 11.48 \\
FreqEdit ~\cite{liao2025freqedit} & 9.40 \\
VAE-LFA ~\cite{wang2026vaelfa} & 11.85 \\
MT-OPSD ~\cite{zhao2026mtopsd} & 13.94 \\
MT Forcing ~\cite{chen2026mtforcing} & 15.16 \\
Nano Banana 2 ~\cite{google2026nanobanana2} & \paperbest{8.02} \\
\paperOursRow\oursmethod{Drift Rehearsal (Ours)} & 8.61 \\
\bottomrule
\end{tabularx}}

\end{minipage}\hfill
\begin{minipage}[t]{.63\linewidth}

\vspace{0pt}\centering\captionsetup{font=footnotesize}
\begin{minipage}[t][29pt][t]{\linewidth}
\captionof{table}{\textbf{Paired comparisons of turn-12 cumulative success.} Differences are ours minus control (percentage points).}
\label{tab:mter_d8}
\end{minipage}
{\footnotesize\setlength{\tabcolsep}{2.5pt}\renewcommand{\arraystretch}{1.15}
\begin{tabularx}{\columnwidth}{@{}Lrrrr@{}}
\toprule
Control & Ours / control only & $\Delta$ & 95\% CI & $p$ \\
\midrule
Qwen-Image-Edit~\cite{qwen2025imageedit2511} & 46 / 3 & +43 & [32, 54] & $6.98\times10^{-11}$ \\
FreqEdit~\cite{liao2025freqedit} & 40 / 5 & +35 & [24, 46] & $7.88\times10^{-8}$ \\
VAE-LFA~\cite{wang2026vaelfa} & 42 / 3 & +39 & [28, 50] & $8.65\times10^{-10}$ \\
MT-OPSD~\cite{zhao2026mtopsd} & 51 / 1 & +50 & [40, 60] & $2.35\times10^{-14}$ \\
MT Forcing~\cite{chen2026mtforcing} & 34 / 7 & +27 & [16, 38] & $2.53\times10^{-5}$ \\
Nano Banana 2~\cite{google2026nanobanana2} & 19 / 17 & +2 & $[-10,14]$ & 0.868 \\
\bottomrule
\end{tabularx}}

\end{minipage}
\end{minipage}
\par\smallskip
\endgroup

Within each turn, all methods share the same applicable chains. The valid subsets and references may differ across turns. Table~\ref{tab:mter_d7} averages over the same 894 comparable outputs per method, excluding the 306 outputs that establish new references. Nano Banana 2 has an all-turn mean $\Delta E_{00}$ of 8.02 and Drift Rehearsal 8.61, both below the base at 11.48. At turn twelve, Drift Rehearsal and Nano Banana 2 have color differences of 10.49 and 10.59, respectively.

\paragraph{Paired endpoint statistics.}

Table~\ref{tab:mter_d8} compares Drift Rehearsal with six controls on the same 100 MTER-Bench chains: Qwen-Image-Edit, FreqEdit, VAE-LFA, MT-OPSD, MT Forcing and Nano Banana 2. For each comparison, we pair the two methods' twelve-turn success indicators by chain. We estimate a pointwise 95\% percentile interval for each $\mathrm{SR}_{12}$ difference using 10,000 bootstrap resamples of the chains, with the same resampling indices generated from seed 0 for all comparisons. The intervals capture variation across chains for the evaluated checkpoints and outputs. We report a two-sided exact McNemar test for each comparison.

On the same 100 editing chains, Drift Rehearsal completes 27--50 more chains than the five open-model controls. Against Qwen-Image-Edit, 46 chains succeed only with our method and three only with the base, yielding a net gain of 43 percentage points. Against Nano Banana 2, the difference is +2 percentage points (95\% CI: $[-10,14]$; exact McNemar $p=0.868$), which is not statistically significant.

\Needspace{20\baselineskip}
\paragraph{Secondary judge.}
Table~\ref{tab:gemini_mter} summarizes the Gemini 3.8 Flash~\cite{google2026gemini38flash} evaluation on the same outputs.

\begingroup

\par\smallskip
\noindent\begin{minipage}[t]{\textwidth}
\vspace{0pt}
\centering
\captionof{table}{\textbf{Gemini 3.8 Flash evaluation on MTER-Bench (\%).} IF, Cons and Quality are per-turn pass rates; $\mathrm{SR}_k$ is cumulative success. The evaluation covers seven methods on the same 100 twelve-turn chains.}
\label{tab:gemini_mter}
\small\setlength{\tabcolsep}{2pt}

\renewcommand{\arraystretch}{1.12}
\begin{tabularx}{\textwidth}{@{}p{.25\textwidth}*{8}{R}@{}}
\toprule
& \multicolumn{4}{c}{Turn 3} & \multicolumn{4}{c}{Turn 6} \\
\arrayrulecolor{black!35}
\cmidrule(lr){2-5}\cmidrule(lr){6-9}
\arrayrulecolor{black!65}
Method & IF & Cons & Qual. & SR & IF & Cons & Qual. & SR \\
\midrule
Qwen-Image-Edit~\cite{qwen2025imageedit2511} & 96 & 84 & 99 & 76 & 95 & 66 & 99 & 43 \\
FreqEdit~\cite{liao2025freqedit} & 90 & 82 & \paperbest{100} & 68 & \paperbest{97} & 68 & 98 & 49 \\
VAE-LFA~\cite{wang2026vaelfa} & 91 & 82 & 97 & 60 & 96 & 59 & 99 & 30 \\
MT-OPSD~\cite{zhao2026mtopsd} & 92 & 49 & 99 & 29 & 92 & 34 & 97 & 11 \\
MT Forcing~\cite{chen2026mtforcing} & 92 & 88 & \paperbest{100} & 73 & 93 & 77 & \paperbest{100} & 56 \\
Nano Banana 2~\cite{google2026nanobanana2} & \paperbest{97} & 90 & \paperbest{100} & 84 & \paperbest{97} & 85 & \paperbest{100} & 72 \\
\paperOursRow\oursmethod{Drift Rehearsal (Ours)} & \paperbest{97} & \paperbest{95} & \paperbest{100} & \paperbest{88} & \paperbest{97} & \paperbest{94} & \paperbest{100} & \paperbest{76} \\
\bottomrule
\end{tabularx}
\par\vspace{6pt}
\begin{tabularx}{\textwidth}{@{}p{.25\textwidth}*{8}{R}@{}}
\toprule
& \multicolumn{4}{c}{Turn 9} & \multicolumn{4}{c}{Turn 12} \\
\arrayrulecolor{black!35}
\cmidrule(lr){2-5}\cmidrule(lr){6-9}
\arrayrulecolor{black!65}
Method & IF & Cons & Qual. & SR & IF & Cons & Qual. & SR \\
\midrule
Qwen-Image-Edit~\cite{qwen2025imageedit2511} & 94 & 53 & 99 & 26 & 92 & 28 & 92 & 8 \\
FreqEdit~\cite{liao2025freqedit} & 89 & 60 & 96 & 25 & 89 & 44 & 92 & 11 \\
VAE-LFA~\cite{wang2026vaelfa} & 96 & 43 & 99 & 17 & 93 & 29 & 87 & 8 \\
MT-OPSD~\cite{zhao2026mtopsd} & 95 & 26 & 98 & 9 & 91 & 17 & 98 & 2 \\
MT Forcing~\cite{chen2026mtforcing} & 96 & 70 & \paperbest{100} & 37 & 95 & 49 & \paperbest{100} & 19 \\
Nano Banana 2~\cite{google2026nanobanana2} & 95 & \paperbest{83} & \paperbest{100} & 57 & \paperbest{97} & 74 & 99 & 45 \\
\paperOursRow\oursmethod{Drift Rehearsal (Ours)} & \paperbest{97} & \paperbest{83} & 98 & \paperbest{62} & 92 & \paperbest{78} & 92 & \paperbest{47} \\
\bottomrule
\end{tabularx}
\end{minipage}
\par\smallskip
\endgroup

\Needspace{8\baselineskip}
\subsection{Auxiliary Evaluation: MSE-Benchmark and LME-Bench}
\label{sec:public_results}

Tables~\ref{tab:mse_full} and~\ref{tab:lme_full} summarize MSE-Benchmark and LME-Bench, respectively.

\paragraph{MSE: seed control under matched settings.}
Under the public MT-OPSD configuration ($512\times512$, 30 steps), the base and MT-OPSD attain 0\% and 29\% five-turn cumulative success with a fixed seed. Changing only to per-turn seeds reverses their order: the base reaches 48\% and MT-OPSD 42\% (Table~\ref{tab:seed_mtopsd}).

\paragraph{LME: rankings across evaluation settings.}
MT-OPSD reports ten-turn cumulative success of 3\% for the base and 44\% for MT-OPSD~\cite{zhao2026mtopsd}. Under our inference and scoring settings, the rates are 64\% and 61\%, respectively (Table~\ref{tab:lme_full}).

\begin{table}[!htbp]
\centering
\begin{minipage}[t]{\dimexpr(\textwidth-\columnsep)/2\relax}

\vspace{0pt}\centering
\captionsetup{font=footnotesize}
\begin{minipage}[t][29pt][t]{\linewidth}
\caption{\textbf{Cumulative success on MSE-Benchmark (\%).}}
\label{tab:mse_full}
\end{minipage}
\papertablestyle
\setlength{\tabcolsep}{3pt}
\begin{tabularx}{\linewidth}{@{}l*{5}{R}@{}}
\toprule
Method & T1 & T2 & T3 & T4 & T5 \\
\midrule
Qwen-Image-Edit ~\cite{qwen2025imageedit2511} & 96 & 89 & 73 & 65 & 52 \\
FreqEdit ~\cite{liao2025freqedit} & 92 & 82 & 69 & 58 & 41 \\
VAE-LFA ~\cite{wang2026vaelfa} & \paperbest{97} & 87 & 62 & 45 & 34 \\
MT-OPSD ~\cite{zhao2026mtopsd} & 84 & 79 & 69 & 60 & 52 \\
VINCIE-7B ~\cite{qu2025vincie} & 84 & 68 & 51 & 31 & 23 \\
MT Forcing ~\cite{chen2026mtforcing} & 88 & 74 & 61 & 52 & 43 \\
\paperOursRow\oursmethod{Drift Rehearsal (Ours)} & \paperbest{97} & \paperbest{92} & \paperbest{87} & \paperbest{84} & \paperbest{80} \\
\bottomrule
\end{tabularx}
\par\vspace{6pt}
{\small\normalfont\raggedright At turn 5 on MSE-Benchmark, cumulative success was 80\% for Drift Rehearsal and 52\% for Qwen-Image-Edit (paired difference, 28 percentage points; 95\% CI, 17--39). Of the 100 chains, 34 succeeded only with Drift Rehearsal and 6 only with Qwen-Image-Edit (exact McNemar $p=8.36\times10^{-6}$).\par}

\end{minipage}\hfill
\begin{minipage}[t]{\dimexpr(\textwidth-\columnsep)/2\relax}

\vspace{0pt}\centering
\captionsetup{font=footnotesize}
\begin{minipage}[t][29pt][t]{\linewidth}
\caption{\textbf{Cumulative success and collapse on LME-Bench (\%).}}
\label{tab:lme_full}
\end{minipage}
\papertablestyle
\setlength{\tabcolsep}{3pt}

\fontsize{9}{11}\selectfont\setlength{\tabcolsep}{2pt}
\begin{tabularx}{\linewidth}{@{}>{\raggedright\arraybackslash}p{.44\linewidth}*{4}{R}@{}}
\toprule
Method ($\mathrm{SR}\uparrow$) & T3 & T5 & T8 & T10 \\
\midrule
Qwen-Image-Edit ~\cite{qwen2025imageedit2511} & 85 & 82 & 72 & 64 \\
FreqEdit ~\cite{liao2025freqedit} & 78 & 75 & 60 & 54 \\
VAE-LFA ~\cite{wang2026vaelfa} & 78 & 53 & 35 & 33 \\
MT-OPSD ~\cite{zhao2026mtopsd} & 86 & 83 & 74 & 61 \\
MT Forcing ~\cite{chen2026mtforcing} & 87 & 86 & 48 & 39 \\
\paperOursRow\oursmethod{Drift Rehearsal (Ours)} & \paperbest{99} & \paperbest{96} & \paperbest{87} & \paperbest{82} \\
\bottomrule
\end{tabularx}
\par\vspace{5pt}
\begin{tabularx}{\linewidth}{@{}>{\raggedright\arraybackslash}p{.44\linewidth}*{4}{R}@{}}
\toprule
Method ($\mathrm{CR}\downarrow$) & T3 & T5 & T8 & T10 \\
\midrule
Qwen-Image-Edit~\cite{qwen2025imageedit2511} & 2 & 2 & 2 & 2 \\
FreqEdit~\cite{liao2025freqedit} & 1 & 3 & 3 & 6 \\
VAE-LFA~\cite{wang2026vaelfa} & 2 & 7 & 11 & 14 \\
MT-OPSD~\cite{zhao2026mtopsd} & \paperbest{0} & \paperbest{0} & \paperbest{0} & 3 \\
MT Forcing~\cite{chen2026mtforcing} & \paperbest{0} & \paperbest{0} & \paperbest{0} & \paperbest{0} \\
\paperOursRow\oursmethod{Drift Rehearsal (Ours)} & \paperbest{0} & \paperbest{0} & 1 & 1 \\
\bottomrule
\end{tabularx}
\end{minipage}
\end{table}

At turn 10 on LME-Bench, cumulative success was 82\% for Drift Rehearsal and 64\% for Qwen-Image-Edit (paired difference, 18 percentage points; 95\% CI, 9--27). Of the 100 chains, 21 succeeded only with Drift Rehearsal and 3 only with Qwen-Image-Edit (exact McNemar $p=2.77\times10^{-4}$).

On MSE-Benchmark, Drift Rehearsal and the base have similar first-turn success rates (97\% and 96\%), and the gap widens at each subsequent turn. On LME-Bench, the gap is already 14 percentage points at turn 3 and ranges from 14 to 18 points across the remaining reported turns.

For each benchmark, we paired the final-turn cumulative success indicators of Drift Rehearsal and Qwen-Image-Edit across 100 chains. We estimated a 95\% confidence interval for each success-rate difference using 10,000 paired bootstrap resamples of the chains and computed a two-sided exact McNemar $p$ value.

\paragraph{Secondary judge.} Gemini 3.8 Flash rescores the six methods in Table~\ref{tab:gemini_public} on both benchmarks.

\begingroup

\par\smallskip
\noindent\begin{minipage}[t]{\textwidth}
\vspace{0pt}
\centering
\captionof{table}{\textbf{Gemini 3.8 Flash evaluation on MSE-Benchmark and LME-Bench (\%).} Cumulative success is reported at every turn for all six methods, each evaluated on 100 chains per benchmark.}
\label{tab:gemini_public}
\small\setlength{\tabcolsep}{2pt}
\begin{tabular*}{\textwidth}{@{\extracolsep{\fill}}l*{15}{r}@{}}
\toprule
 & \multicolumn{5}{c}{MSE-Benchmark} & \multicolumn{10}{c}{LME-Bench} \\
\arrayrulecolor{black!35}
\cmidrule(lr){2-6}\cmidrule(l){7-16}
\arrayrulecolor{black!65}
Method & $T_{1}$ & $T_{2}$ & $T_{3}$ & $T_{4}$ & $T_{5}$ & $\mathrm{SR}_{1}$ & $\mathrm{SR}_{2}$ & $\mathrm{SR}_{3}$ & $\mathrm{SR}_{4}$ & $\mathrm{SR}_{5}$ & $\mathrm{SR}_{6}$ & $\mathrm{SR}_{7}$ & $\mathrm{SR}_{8}$ & $\mathrm{SR}_{9}$ & $\mathrm{SR}_{10}$ \\
\midrule
Qwen-Image-Edit~\cite{qwen2025imageedit2511} & 79 & 63 & 38 & 31 & 22 & 93 & 84 & 66 & 57 & 57 & 46 & 45 & 36 & 27 & 24 \\
FreqEdit~\cite{liao2025freqedit} & 76 & 57 & 40 & 30 & 21 & 94 & 82 & 60 & 52 & 52 & 43 & 43 & 33 & 24 & 22 \\
VAE-LFA~\cite{wang2026vaelfa} & 81 & 62 & 30 & 20 & 12 & 93 & 73 & 47 & 36 & 16 & 13 & 10 & 8 & 6 & 5 \\
MT-OPSD~\cite{zhao2026mtopsd} & 50 & 41 & 30 & 24 & 23 & 92 & 61 & 50 & 34 & 33 & 27 & 27 & 21 & 14 & 13 \\
MT Forcing~\cite{chen2026mtforcing} & 59 & 46 & 31 & 23 & 13 & 97 & 93 & 77 & 64 & 58 & 44 & 26 & 17 & 14 & 12 \\
\paperOursRow\oursmethod{Drift Rehearsal (Ours)} & \paperbest{89} & \paperbest{76} & \paperbest{59} & \paperbest{52} & \paperbest{42} & \paperbest{99} & \paperbest{95} & \paperbest{90} & \paperbest{80} & \paperbest{80} & \paperbest{68} & \paperbest{67} & \paperbest{51} & \paperbest{47} & \paperbest{43} \\
\bottomrule
\end{tabular*}
\end{minipage}
\par\smallskip
\endgroup

Gemini assigns a ten-turn collapse rate of 100\% to all six methods. It misclassifies requested pixel-art stylization as image damage, so a valid style change can trigger a collapse judgment. This exposes a failure mode of the secondary judge's collapse assessment.

\Needspace{14\baselineskip}
\subsection{Multi-turn reliability by source-image provenance}

\begingroup

\par\smallskip
\noindent\begin{minipage}[t]{\textwidth}
\vspace{0pt}
\centering
\captionof{table}{\textbf{Cumulative success by source-image provenance on MTER-Bench (\%).} Each group contains 50 chains, evaluated using the primary judge from the main comparison.}
\label{tab:source_group}
\papertablestyle
\begin{tabular*}{\textwidth}{@{\extracolsep{\fill}}lrrrrrrrr@{}}
\toprule
& \multicolumn{4}{c}{Collected source images} & \multicolumn{4}{c}{Generated source images} \\
\arrayrulecolor{black!35}
\cmidrule(lr){2-5}\cmidrule(lr){6-9}
\arrayrulecolor{black!65}
Method & T3 & T6 & T9 & T12 & T3 & T6 & T9 & T12 \\
\midrule
Qwen-Image-Edit~\cite{qwen2025imageedit2511} & 82 & 44 & 30 & 16 & 80 & 52 & 30 & 8 \\
FreqEdit~\cite{liao2025freqedit} & 76 & 46 & 34 & 20 & 76 & 52 & 36 & 20 \\
VAE-LFA~\cite{wang2026vaelfa} & 74 & 42 & 32 & 16 & 86 & 44 & 28 & 16 \\
MT-OPSD~\cite{zhao2026mtopsd} & 48 & 18 & 10 & 6 & 58 & 26 & 14 & 4 \\
MT Forcing~\cite{chen2026mtforcing} & 78 & 56 & 42 & 30 & 82 & 56 & 38 & 26 \\
Nano Banana 2~\cite{google2026nanobanana2} & 78 & 64 & 52 & 46 & 84 & \paperbest{76} & \paperbest{68} & \paperbest{60} \\
\paperOursRow\oursmethod{Drift Rehearsal (Ours)} & \paperbest{86} & \paperbest{76} & \paperbest{68} & \paperbest{60} & \paperbest{96} & 74 & 60 & 50 \\
\bottomrule
\end{tabular*}
\end{minipage}
\par\smallskip
\endgroup

On collected images, Drift Rehearsal and Nano Banana 2 achieve 60\% and 46\% twelve-turn cumulative success, respectively (Table~\ref{tab:source_group}). On generated images, they achieve 50\% and 60\%. Drift Rehearsal improves over Qwen-Image-Edit by similar margins in the two groups (44 and 42 percentage points).

\Needspace{6\baselineskip}
\subsection{Human Evaluation and Method Rankings Across Turns}
\paragraph{Study design.}
Seven methods follow the same twelve-turn instruction chain for each of 30 source images (15 collected and 15 generated), yielding 210 trajectories. Each of the 35 participants rates six trajectories, and one participant rates each trajectory from start to finish. With method names hidden, participants see the instruction, previous image and current output at each turn and can revisit earlier turns.

\paragraph{Scoring and aggregation.}
At each turn, participants score IF (completion of the current instruction), Cons (retention of still-valid requirements) and Quality (rendering quality and aesthetics) from 0 to 4. A dimension passes at 3 or above; a turn passes only if all three pass. In main-paper Table~3, each dimension's pass rate covers 360 outputs per method. Cumulative success uses all 30 trajectories as the denominator and counts those that pass every turn so far. Table~\ref{tab:sr_rank} reports agreement between questionnaire and judge rankings by cumulative success. At turn twelve, Spearman's $\rho$ is 0.883 for the primary judge and 0.847 for the secondary judge.

\begingroup

\par\smallskip
\noindent\begin{minipage}[t]{\textwidth}
\vspace{0pt}
\centering
\captionof{table}{\textbf{Agreement with questionnaire rankings by cumulative success.} At each turn, we rank seven methods by cumulative success on all 30 questionnaire chains and report Spearman's $\rho$, averaging tied ranks.}
\label{tab:sr_rank}
\papertablestyle
\begin{tabular*}{\textwidth}{@{\extracolsep{\fill}}l*{12}{r}@{}}
\toprule
Judge & T1 & T2 & T3 & T4 & T5 & T6 & T7 & T8 & T9 & T10 & T11 & T12 \\
\midrule
Qwen3.8-27B & 0.552 & 0.765 & 0.908 & 0.946 & 0.991 & 0.898 & 0.927 & 0.853 & 0.676 & 0.654 & 0.918 & 0.883 \\
Gemini 3.8 Flash & 0.852 & 0.900 & 0.946 & 0.982 & 0.991 & 0.879 & 0.927 & 0.800 & 0.611 & 0.679 & 0.829 & 0.847 \\
\bottomrule
\end{tabular*}
\end{minipage}
\par\smallskip
\endgroup

\subsection{Transfer to FLUX 3}
\label{sec:flux3_transfer}

We further train Drift Rehearsal on FLUX 3 Image Klein Base~\cite{bfl2026flux3imageklein} and compare multi-turn editing before and after adaptation. Evaluation follows the benchmarks and scoring protocols in Secs.~C.2 and D.3, using the same source images, original instructions, and per-turn seeds within each benchmark.

\paragraph{Experimental settings.}
Both the base and adapted models use the accompanying prompt upsampler to convert the current editing instruction and preceding image $I_{k-1}$ into a scene description for editing. Each model passes its own output to the next turn, starting from the source image $I_0=S$. Inference uses about 1 megapixel, 50 steps, CFG~3.5, and a sampling time shift of 6.93.

Training follows the two-stage update counts and batch sizes in Sec.~\ref{sec:training_config}. The LoRA rank and scaling parameter are 32 and 64, respectively, and paired training uses an image area of approximately $512^2$ pixels. Student rollouts use the inference settings above, retaining gradients through the final 8 consecutive steps. The distillation teacher is the frozen FLUX 3 base. We evaluate the final second-stage model.

In Table~\ref{tab:flux3_transfer}, adapting FLUX 3 Image Klein Base with Drift Rehearsal improves final-turn cumulative success on MTER, MSE, and LME by 7, 7, and 12 percentage points, respectively. MTER IF and Quality pass rates also improve. These results show that training on FLUX 3 enables more editing chains to remain successful through the final turn.

\begin{table}[!htbp]
\centering
\caption{\textbf{Multi-turn editing results on FLUX 3.} All values are percentages. MTER pass rates are averaged over outputs. Cumulative success is measured over complete chains.}
\label{tab:flux3_transfer}
{\fontsize{9}{11}\selectfont\setlength{\tabcolsep}{3pt}\renewcommand{\arraystretch}{1.14}
\begin{tabularx}{\linewidth}{@{}L*{7}{r}@{}}
\toprule
 & \multicolumn{4}{c}{MTER-Bench} & MSE & \multicolumn{2}{c}{LME-Bench}\\
\arrayrulecolor{black!35}
\cmidrule(lr){2-5}\cmidrule(lr){6-6}\cmidrule(lr){7-8}
\arrayrulecolor{black!65}
Method & IF$\uparrow$ & Cons$\uparrow$ & Qual.$\uparrow$ & $\mathrm{SR}_{12}\uparrow$ & $T_5\uparrow$ & $\mathrm{SR}_{10}\uparrow$ & $\mathrm{CR}_{10}\downarrow$\\
\midrule
FLUX 3 Image Klein Base~\cite{bfl2026flux3imageklein} & 99.17 & \paperbest{92.00} & 96.75 & 45 & 71 & 80 & \paperbest{0} \\
\paperOursRow\oursmethod{FLUX 3 Image Klein Base + Drift Rehearsal (Ours)} & \paperbest{99.92} & 90.50 & \paperbest{98.17} & \paperbest{52} & \paperbest{78} & \paperbest{92} & 1 \\
\bottomrule
\end{tabularx}}
\end{table}
\FloatBarrier

\Needspace{10\baselineskip}
\subsection{Comparison with GPT-Image-2}
\label{sec:gpt_image2_comparison}

We further evaluate GPT-Image-2~\cite{openai2026gptimage2} on MTER-Bench. Each request provides the current editing instruction and one input image: the source image at the first turn and the preceding output thereafter. Request quality is set to \texttt{high}, with an output size of about 1 megapixel following the source aspect ratio. No random seed is specified.

GPT-Image-2 completes all twelve turns for 89 of the 100 editing chains; the remaining 11 chains are incomplete because of API safety refusals. Table~\ref{tab:gpt_image2_comparison} compares the three methods on these same 89 source-image chains, following the scoring rules in Sec.~C.2.

\begin{table}[!htbp]
\centering
\caption{\textbf{Comparison on the 89 chains fully generated by GPT-Image-2.} $\mathrm{SR}_{12}$ uses 89 chains as its denominator. All values are percentages. IF, Cons and Quality are pass rates over each method's 1,068 outputs, using the score threshold of 3 in Sec.~C.2.}
\label{tab:gpt_image2_comparison}

{\small\setlength{\tabcolsep}{4pt}
\begin{tabularx}{\linewidth}{@{}Lrrrr@{}}
\toprule
Method & IF$\uparrow$ & Cons$\uparrow$ & Quality$\uparrow$ & $\mathrm{SR}_{12}\uparrow$\\
\midrule
GPT-Image-2~\cite{openai2026gptimage2} & \paperbest{100.00} & 89.23 & 98.03 & 43.82 \\
Nano Banana 2~\cite{google2026nanobanana2} & 99.34 & 88.58 & \paperbest{99.53} & 52.81 \\
\paperOursRow\oursmethod{Drift Rehearsal (Ours)} & 99.72 & \paperbest{90.73} & 98.03 & \paperbest{57.30} \\
\bottomrule
\end{tabularx}
\par}
{\small\raggedright Among these 89 chains, Drift Rehearsal, Nano Banana 2, and GPT-Image-2 satisfy the success criteria throughout all twelve turns on 51, 47, and 39 chains, respectively, corresponding to cumulative success rates of 57.30\%, 52.81\%, and 43.82\%. Drift Rehearsal succeeds on 12 more chains than GPT-Image-2 and 4 more than Nano Banana 2.\par}
\end{table}

\FloatBarrier

\section{Training-path and Design Analyses}
\label{sec:supp_f}

We test distillation from shared SFT and ERCE checkpoints, then vary the perturbation site and source. Finally, we compare endpoint and intermediate-step supervision while passing fully sampled outputs between turns. Under Sec.~\ref{sec:evaluation}, IF, Cons and Quality pass rates include all 1,200 outputs, even after a failure; $\mathrm{SR}_{12}$ counts successes across 100 chains. Mean $\Delta E_{00}$ covers the same 894 comparable outputs per configuration, excluding 306 reference resets. Only pass rates and cumulative success are percentages. MSE and LME follow Sec.~D.3.

\subsection{Training Paths and the Shared Starting Checkpoint}
\label{sec:supp_f_paths}
\label{sec:e3}

In this subsection, ERCE+DMD denotes Drift Rehearsal. Table~\ref{tab:supp_e_paths} compares first-stage checkpoints and the second-stage paths from each checkpoint. Plain SFT and ERCE each receive 475 first-stage student updates on the same reference data. Continued SFT and SFT+DMD share the SFT checkpoint, and continued ERCE and ERCE+DMD share the ERCE checkpoint. Each path receives 80 further student updates. DMD-only starts directly from the base and receives 80 student updates without paired supervision. Paired branches use the corresponding stage-specific reference data in Sec.~\ref{sec:training_config}, while DMD rollouts use the joint-stage instruction chains. Each DMD path pre-fits its own fake model for 5 updates on its student's endpoints, then uses 5 fake-model updates per student update. Adding Student-Rollout DMD increases the cost of the 80 student updates through student rollouts, teacher evaluations, and fake-model training and evaluation.

\begingroup

\par\smallskip
\noindent\begin{minipage}[t]{\textwidth}
\vspace{0pt}
\centering
\captionof{table}{\textbf{Two-stage training configurations and editing results.} Stages 1 and 2 comprise 475 and 80 student updates, respectively. A dash denotes a skipped stage. Skipping both gives the Qwen-Image-Edit base. All result columns except $\Delta E_{00}$ are percentages.}
\label{tab:supp_e_paths}
\label{tab:e3}
\papertablestyle
\begin{tabularx}{\textwidth}{@{}lL*{5}{>{\raggedleft\arraybackslash}p{0.073\textwidth}}*{2}{>{\raggedleft\arraybackslash}p{0.105\textwidth}}@{}}
\toprule
& & \multicolumn{5}{c}{MTER-Bench} & MSE & LME\\
\arrayrulecolor{black!35}
\cmidrule(lr){3-7}\cmidrule(lr){8-8}\cmidrule(lr){9-9}
\arrayrulecolor{black!65}
Stage 1 & Stage 2 & $\Delta E_{00}\downarrow$ & IF$\uparrow$ & Cons$\uparrow$ & Quality$\uparrow$ & $\mathrm{SR}_{12}\uparrow$ & $T_5\uparrow$ & $\mathrm{SR}_{10}\uparrow$ \\
\midrule
--- & --- & 11.48 & 98.5 & 76.5 & 96.3 & 12 & 52 & 64 \\
SFT & --- & 8.51 & 99.2 & 84.0 & 94.8 & 35 & 71 & 68 \\
ERCE & --- & 10.79 & 99.2 & 88.0 & 95.3 & 36 & 75 & 81 \\
\midrule
--- & DMD & 11.44 & 98.4 & 78.4 & 96.8 & 19 & 59 & 66 \\
SFT & SFT & 8.76 & 99.3 & 87.1 & 97.9 & 40 & 71 & 70 \\
SFT & SFT+DMD & 8.38 & 99.4 & 87.4 & 98.1 & 42 & 70 & 78 \\
ERCE & ERCE & 9.21 & 99.7 & 90.2 & 97.1 & 42 & 71 & 81 \\
\midrule
ERCE & \textbf{ERCE+DMD (Ours)} & 8.61 & 99.7 & 90.3 & 97.4 & 55 & 80 & 82 \\
\bottomrule
\end{tabularx}
\end{minipage}
\par\smallskip
\endgroup

After 475 updates, plain SFT and ERCE achieve twelve-turn cumulative success rates of 35\% and 36\% on MTER-Bench. ERCE achieves higher cumulative success on both auxiliary benchmarks, reaching 75\% on MSE and 81\% on LME, compared with 71\% and 68\% for plain SFT. With Student-Rollout DMD, ERCE achieves higher twelve-turn cumulative success than SFT on MTER-Bench (55\% vs.\ 42\%), while SFT yields a slightly lower mean color difference ($\Delta E_{00}$ of 8.38 vs.\ 8.61). This metric also counts color changes requested by the instruction (Sec.~\ref{sec:evaluation}).

Training the base directly with Student-Rollout DMD increases final-turn cumulative success on MTER from 12\% to 19\%, but remains below the two-stage paths that begin with paired supervision.

From the shared SFT checkpoint, continuing SFT raises twelve-turn cumulative success on MTER-Bench from 35\% to 40\%, leaves five-turn cumulative success on MSE at 71\%, and raises ten-turn cumulative success on LME from 68\% to 70\%. With the same number of second-stage student updates, SFT+DMD exceeds continued SFT by 2 and 8 percentage points on MTER and LME, respectively, while scoring 1 percentage point lower on MSE.

Continuing ERCE from the shared checkpoint raises MTER cumulative success from 36\% to 42\%, reduces MSE success from 75\% to 71\%, and leaves LME success at 81\%. Joint training reaches 55\%, 80\%, and 82\%, respectively, gains of 13, 9, and 1 percentage points over continued ERCE.

\paragraph{Gradients during joint training.}
To examine how supervision from reference edit pairs and student-generated histories jointly updates the student, we analyzed gradients recorded across all 80 joint student updates of the final model. The cosine similarity between the ERCE and Student-Rollout DMD gradients had a mean of $-0.030$ and a median of 0.016. The middle half of the values lay in $[-0.166, 0.096]$, corresponding to nearly orthogonal gradients in these updates. After weighting each gradient by its training coefficient, the median ratio of the ERCE norm to the DMD norm was 1.08. Thus, in a typical update, compensatory supervision from reference pairs and distillation along student histories contributed gradients of comparable magnitude in different directions.

\Needspace{6\baselineskip}
\subsection{Joint Construction in ERCE}
\label{sec:supp_f_construction}
\label{sec:e2}

Table~\ref{tab:supp_e_construction} compares four ways of constructing the editing condition and noisy state. With residual perturbation alone, the perturbed image conditions the edit and the noisy state is constructed from the reference target. With input noising alone, the condition is unchanged and a subset of noisy states is constructed from the reference input. Disabling both components gives SFT+DMD; enabling both gives Drift Rehearsal. Each configuration uses its corresponding construction for 475 first-stage and 80 second-stage student updates, retains reference-target supervision, and includes Student-Rollout DMD in stage two. When enabled, the input-noising branch is sampled with probability 0.5 (Sec.~\ref{sec:training_config}).

\begingroup

\par\smallskip
\noindent\begin{minipage}[t]{\textwidth}
\vspace{0pt}
\centering
\captionof{table}{\textbf{Residual perturbation and input noising in ERCE.} A checkmark denotes an enabled component and a dash a disabled one. All values except $\Delta E_{00}$ are percentages.}
\label{tab:supp_e_construction}
\label{tab:e2}
\papertablestyle
\setlength{\tabcolsep}{3.5pt}
\begin{tabularx}{\textwidth}{@{}Lccrrrrrrr@{}}
\toprule
& & & \multicolumn{5}{c}{MTER-Bench} & MSE & LME \\
\arrayrulecolor{black!35}
\cmidrule(lr){4-8}\cmidrule(lr){9-9}\cmidrule(lr){10-10}
\arrayrulecolor{black!65}
Configuration & \shortstack{Residual\\perturbation} & \shortstack{Input\\noising} & $\Delta E_{00}\downarrow$ & IF$\uparrow$ & Cons$\uparrow$ & Qual.$\uparrow$ & $\mathrm{SR}_{12}\uparrow$ & $T_5\uparrow$ & $\mathrm{SR}_{10}\uparrow$ \\
\midrule
SFT+DMD & --- & --- & 8.38 & 99.4 & 87.4 & 98.1 & 42 & 70 & 78 \\
Residual perturbation only & $\checkmark$ & --- & 8.60 & 99.0 & 86.7 & 96.8 & 30 & 67 & 75 \\
Input noising only & --- & $\checkmark$ & 8.51 & 99.8 & 89.3 & 96.8 & 45 & 72 & 75 \\
\textbf{Drift Rehearsal (Ours)} & $\checkmark$ & $\checkmark$ & 8.61 & 99.7 & 90.3 & 97.4 & 55 & 80 & 82 \\
\bottomrule
\end{tabularx}
\end{minipage}
\par\smallskip
\endgroup

\begingroup

\par\smallskip
\noindent\begin{minipage}[t]{\textwidth}
\vspace{0pt}
\centering
\captionof{table}{\textbf{Paired comparisons of twelve-turn cumulative success between full Drift Rehearsal and each ablation on MTER-Bench.} The full method achieves 55\% $\mathrm{SR}_{12}$. Differences and confidence intervals are in percentage points. The first three controls are the construction ablations in Table~\ref{tab:supp_e_construction}; the last is continued training from the same ERCE checkpoint in Table~\ref{tab:supp_e_paths}.}
\label{tab:erce_paired}
\papertablestyle
\setlength{\tabcolsep}{3.5pt}
\begin{tabularx}{\textwidth}{@{}Lrcrrr@{}}
\toprule
Control configuration & $\mathrm{SR}_{12}\uparrow$ & \shortstack{Ours only /\\control only (chains)} & \shortstack{Difference\\(pp)} & 95\% CI & $p$ \\
\midrule
SFT+DMD & 42 & 24 / 11 & $+13$ & $[1,24]$ & 0.04096 \\
Residual perturbation only & 30 & 32 / 7 & $+25$ & $[13,36]$ & $7.025\times10^{-5}$ \\
Input noising only & 45 & 21 / 11 & $+10$ & $[-1,21]$ & 0.1102 \\
\midrule
Continued ERCE (Table~\ref{tab:supp_e_paths}) & 42 & 25 / 12 & $+13$ & $[1,24]$ & 0.04703 \\
\bottomrule
\end{tabularx}
\end{minipage}
\par\smallskip
\endgroup

\paragraph{Residual perturbation and input noising.}
The residual-perturbation-only control in Table~\ref{tab:supp_e_construction} draws on SVI's idea of recycling the model's own prediction errors~\cite{li2025svi}. It uses a residual from the bank to perturb the reference input for edit conditioning, while still constructing the noisy state from the reference target. Full ERCE additionally noises the same perturbed input for a subset of samples, retaining the reference edit target and its velocity label. For those samples, the deviation enters both the image condition and the state receiving velocity supervision, requiring the student to perform the edit and compensate for the input deviation.

\paragraph{Effect of input noising.}
On MTER-Bench, residual perturbation alone yields 30\% twelve-turn cumulative success, below the 42\% of SFT+DMD. With the perturbed image condition and reference target held fixed, switching from target noising to perturbed-input noising for a subset of samples raises success from 30\% to 55\% (Table~\ref{tab:supp_e_construction}). With target noising, only the conditioning image carries the input deviation. With perturbed-input noising, the state from which the student predicts the update also carries that deviation, while the original target still supplies the supervision. The student must compensate for the deviation and perform the requested edit in the same update. The gain supports training the student to handle input deviations during denoising.

\paragraph{Effect of residual perturbation.}
With the input-noising setting fixed, the input-noising-only control uses the unperturbed reference input, whereas full ERCE perturbs it with a replayed prediction residual. The latter trains the student to reach the same reference target from an input carrying the model's own prediction error. Adding residual perturbation raises twelve-turn cumulative success on MTER from 45\% to 55\%, and final-turn cumulative success on MSE and LME from 72\% and 75\% to 80\% and 82\%, respectively. The joint construction outperforms either component alone on all three benchmarks (Table~\ref{tab:supp_e_construction}), supporting their combined use for compensatory training. Table~\ref{tab:erce_paired} further reports paired chain outcomes, differences and their uncertainty on MTER.

\paragraph{Source-paired comparisons.}
Table~\ref{tab:erce_paired} pairs Drift Rehearsal with each control on the same editing chains, with differences computed as our success rate minus the control rate. Paired outcomes and differences describe the observed gains on these chains; pointwise 95\% intervals characterize chain-sampling uncertainty for the evaluated checkpoints and outputs. We estimate the intervals using 10,000 paired bootstrap resamples of the 100 chains and compute two-sided exact McNemar $p$ values, following Sec.~\ref{sec:mter_results}.

With residual perturbation enabled, increasing the input-noising probability from 0.5 to 1 in both stages changes final-turn cumulative success from 55\% to 37\% on MTER, from 80\% to 64\% on MSE, and from 82\% to 73\% on LME.

\subsection{Recycled Residuals and Magnitude-Matched Gaussian Perturbations}
\paragraph{Comparison and training configurations.}
ERCE injects a previous model-prediction residual into the reference-input latent and trains the editor to carry out the current instruction from the perturbed input while reaching the original reference edit target. We ask whether compensating for errors in the directions the model actually produces improves multi-turn editing over compensation in random directions of the same magnitude.

In Table~\ref{tab:gaussian_direction}, Drift Rehearsal uses recycled prediction residuals. Gaussian retains the complete two-stage configuration, replacing the residual at each replay event with an independently sampled Gaussian perturbation. Both configurations perturb the same training samples at the same updates and latent injection sites, with the same reference edit targets, input-noising branch and branch sampling schedule. Both receive 475 compensatory training updates in stage one and 80 joint updates combining paired training with Student-Rollout DMD in stage two.

\paragraph{Matching magnitude at each injection.}
In Drift Rehearsal, adding the sampled and scaled residual to the reference-input latent $z$ gives $\tilde z$. Before decoding, we record the root mean square (RMS) magnitude of this displacement, $a=\operatorname{RMS}(\tilde z-z)$. At the corresponding injection in Gaussian, we independently draw a standard Gaussian tensor $g$ of the same shape and scale it to the recorded magnitude:
\begin{equation*}
\eta_{\mathrm G}=a\frac{g}{\operatorname{RMS}(g)},\qquad g\sim\mathcal N(0,I),
\end{equation*}
Perturbation strength therefore retains its variation across samples and updates, while the Gaussian draw determines the direction at each injection. Both configurations decode and re-encode the perturbed latent for edit conditioning and the input-noising branch. Magnitude is matched in the injected latent perturbation before decoding.

\begin{table}[!htbp]
\centering
\caption{\textbf{Gaussian versus recycled residual directions by turn (\%).} Each benchmark has 100 chains; dashes denote inapplicable entries. Gaussian and Drift Rehearsal use magnitude-matched Gaussian and recycled residual directions, respectively. SR and $T_k$ denote cumulative success through turn $k$, and CR denotes collapse rate. IF, Cons and Quality are per-turn pass rates, with means over all 1,200 outputs.}
\label{tab:gaussian_direction}
\papertablestyle
\setlength{\tabcolsep}{2.5pt}
{\fontsize{9}{11}\selectfont\setlength{\tabcolsep}{1.5pt}
\begin{tabular*}{\linewidth}{@{\extracolsep{\fill}}llrrrrrrrrrrrrr@{}}
\toprule
\multicolumn{15}{@{}l}{\textbf{MTER-Bench}} \\
\midrule
Metric & Configuration & T1 & T2 & T3 & T4 & T5 & T6 & T7 & T8 & T9 & T10 & T11 & T12 & Mean \\
\midrule
SR$\uparrow$ & \textbf{Drift Rehearsal (Ours)} & 97 & 95 & 91 & 85 & 80 & 75 & 70 & 68 & 64 & 61 & 59 & 55 & --- \\
SR$\uparrow$ & Gaussian & 97 & 94 & 90 & 83 & 78 & 73 & 68 & 64 & 60 & 55 & 53 & 49 & --- \\
SR$\uparrow$ & SFT+DMD & 98 & 97 & 90 & 88 & 79 & 70 & 62 & 57 & 54 & 47 & 44 & 42 & --- \\
\addlinespace[3pt]
IF$\uparrow$ & \textbf{Drift Rehearsal (Ours)} & 100 & 100 & 100 & 99 & 100 & 100 & 99 & 100 & 100 & 99 & 99 & 100 & 99.67 \\
IF$\uparrow$ & Gaussian & 100 & 100 & 100 & 98 & 99 & 100 & 99 & 99 & 99 & 100 & 98 & 100 & 99.33 \\
IF$\uparrow$ & SFT+DMD & 100 & 100 & 100 & 100 & 100 & 99 & 100 & 100 & 98 & 99 & 98 & 99 & 99.42 \\
\addlinespace[3pt]
Cons$\uparrow$ & \textbf{Drift Rehearsal (Ours)} & 99 & 99 & 96 & 93 & 94 & 89 & 87 & 86 & 88 & 86 & 86 & 80 & 90.25 \\
Cons$\uparrow$ & Gaussian & 99 & 98 & 93 & 92 & 91 & 87 & 87 & 87 & 85 & 84 & 82 & 81 & 88.83 \\
Cons$\uparrow$ & SFT+DMD & 98 & 100 & 94 & 94 & 86 & 86 & 84 & 82 & 84 & 74 & 80 & 87 & 87.42 \\
\addlinespace[3pt]
Quality$\uparrow$ & \textbf{Drift Rehearsal (Ours)} & 98 & 99 & 99 & 97 & 96 & 98 & 97 & 98 & 95 & 97 & 98 & 97 & 97.42 \\
Quality$\uparrow$ & Gaussian & 97 & 95 & 96 & 96 & 93 & 98 & 97 & 95 & 94 & 93 & 97 & 93 & 95.33 \\
Quality$\uparrow$ & SFT+DMD & 100 & 99 & 98 & 99 & 99 & 98 & 96 & 97 & 99 & 96 & 100 & 96 & 98.08 \\
\bottomrule
\end{tabular*}
\par\vspace{7pt}
\noindent\begin{minipage}[t]{.37\linewidth}
\vspace{0pt}\fontsize{9}{11}\selectfont\setlength{\tabcolsep}{1pt}
\begin{tabular*}{\linewidth}{@{\extracolsep{\fill}}llrrrrr@{}}
\toprule
\multicolumn{7}{@{}l}{\textbf{MSE-Benchmark}} \\
\midrule
Metric & Configuration & T1 & T2 & T3 & T4 & T5 \\
\midrule
$T_k\uparrow$ & \textbf{Drift Rehearsal (Ours)} & 97 & 92 & 87 & 84 & 80 \\
$T_k\uparrow$ & Gaussian & 96 & 91 & 82 & 79 & 73 \\
$T_k\uparrow$ & SFT+DMD & 97 & 90 & 83 & 76 & 70 \\
\bottomrule
\end{tabular*}
\end{minipage}\hfill\begin{minipage}[t]{.61\linewidth}
\vspace{0pt}\fontsize{9}{11}\selectfont\setlength{\tabcolsep}{1pt}
\begin{tabular*}{\linewidth}{@{\extracolsep{\fill}}llrrrrrrrrrr@{}}
\toprule
\multicolumn{12}{@{}l}{\textbf{LME-Bench}} \\
\midrule
Metric & Configuration & T1 & T2 & T3 & T4 & T5 & T6 & T7 & T8 & T9 & T10 \\
\midrule
SR$\uparrow$ & \textbf{Drift Rehearsal (Ours)} & 100 & 100 & 99 & 96 & 96 & 93 & 93 & 87 & 83 & 82 \\
SR$\uparrow$ & Gaussian & 100 & 100 & 99 & 96 & 96 & 92 & 90 & 86 & 81 & 78 \\
SR$\uparrow$ & SFT+DMD & 99 & 99 & 96 & 91 & 91 & 87 & 87 & 80 & 80 & 78 \\
\addlinespace[3pt]
CR$\downarrow$ & \textbf{Drift Rehearsal (Ours)} & 0 & 0 & 0 & 0 & 0 & 1 & 1 & 1 & 1 & 1 \\
CR$\downarrow$ & Gaussian & 0 & 0 & 0 & 0 & 0 & 2 & 2 & 2 & 2 & 2 \\
CR$\downarrow$ & SFT+DMD & 0 & 0 & 0 & 0 & 0 & 0 & 0 & 0 & 2 & 2 \\
\bottomrule
\end{tabular*}
\end{minipage}
\par}
\end{table}

\begin{samepage}
SFT+DMD combines ordinary paired training with student-rollout distillation and serves as the reference without perturbation compensation. Combining random Gaussian perturbations with input noising increases final-turn cumulative success by seven percentage points on MTER and three on MSE, while maintaining 78\% on LME. Thus, combining input perturbations with input noising can improve multi-turn editing even when the perturbation directions are random.
\par
\end{samepage}

With latent-space RMS matched at injection, replacing Gaussian perturbations with the model's own prediction residuals further raises final-turn cumulative success from 49\%, 73\% and 78\% to 55\%, 80\% and 82\% on MTER, MSE and LME, respectively (Table~\ref{tab:gaussian_direction}). These comparisons support the joint use of perturbation and input noising and show that, in this training configuration, recycling the model's own error directions yields larger gains than using random directions.

\Needspace{8\baselineskip}
\subsection{Distilling the Sampling Endpoint or a Midpoint Estimate}
\label{sec:endpoint_comparison}
\paragraph{Comparison.}
Both students complete all 40 denoising steps at every turn and pass their own decoded final image to the next turn. We compare distillation at that endpoint with distillation of the student's clean-output estimate midway through denoising. Both configurations start from the same Qwen-Image-Edit-2511 checkpoint after 475 ERCE updates and continue ERCE with Student-Rollout DMD for 80 student updates. The teacher conditions on the source image and all instructions through the current turn. Each configuration pre-fits its fake model on the selected outputs for five updates and then uses five fake-model updates per student update.

\begingroup

\par\smallskip
\noindent\begin{minipage}[t]{\textwidth}
\vspace{0pt}
\centering
\captionof{table}{\textbf{Distilling the sampling endpoint or the step-20 estimate: results by turn (\%).} Each benchmark contains 100 paired chains; dashes denote inapplicable entries. SR and $T_k$ denote cumulative success, and CR denotes cumulative collapse. MTER reports per-turn pass rates for IF, Cons and Quality, with means over all 1,200 outputs.}
\label{tab:endpoint_by_turn}
\papertablestyle
\setlength{\tabcolsep}{2.5pt}
{\fontsize{9}{11}\selectfont\setlength{\tabcolsep}{1.5pt}
\begin{tabular*}{\linewidth}{@{\extracolsep{\fill}}llrrrrrrrrrrrrr@{}}
\toprule
\multicolumn{15}{@{}l}{\textbf{MTER-Bench}} \\
\midrule
Metric & Configuration & T1 & T2 & T3 & T4 & T5 & T6 & T7 & T8 & T9 & T10 & T11 & T12 & Mean \\
\midrule
SR$\uparrow$ & \textbf{Drift Rehearsal (Ours)} & 97 & 95 & 91 & 85 & 80 & 75 & 70 & 68 & 64 & 61 & 59 & 55 & --- \\
SR$\uparrow$ & Step-20 estimate & 97 & 95 & 86 & 83 & 79 & 74 & 69 & 65 & 62 & 56 & 53 & 46 & --- \\
\addlinespace[3pt]
IF$\uparrow$ & \textbf{Drift Rehearsal (Ours)} & 100 & 100 & 100 & 99 & 100 & 100 & 99 & 100 & 100 & 99 & 99 & 100 & 99.67 \\
IF$\uparrow$ & Step-20 estimate & 100 & 100 & 100 & 100 & 99 & 100 & 98 & 100 & 99 & 100 & 98 & 98 & 99.33 \\
\addlinespace[3pt]
Cons$\uparrow$ & \textbf{Drift Rehearsal (Ours)} & 99 & 99 & 96 & 93 & 94 & 89 & 87 & 86 & 88 & 86 & 86 & 80 & 90.25 \\
Cons$\uparrow$ & Step-20 estimate & 99 & 100 & 92 & 94 & 92 & 91 & 90 & 89 & 86 & 86 & 86 & 79 & 90.33 \\
\addlinespace[3pt]
Quality$\uparrow$ & \textbf{Drift Rehearsal (Ours)} & 98 & 99 & 99 & 97 & 96 & 98 & 97 & 98 & 95 & 97 & 98 & 97 & 97.42 \\
Quality$\uparrow$ & Step-20 estimate & 98 & 98 & 97 & 97 & 99 & 98 & 98 & 95 & 96 & 95 & 98 & 96 & 97.08 \\
\bottomrule
\end{tabular*}
\par\vspace{7pt}
\noindent\begin{minipage}[t]{.42\linewidth}
\vspace{0pt}\fontsize{9}{11}\selectfont\setlength{\tabcolsep}{1pt}
\begin{tabular*}{\linewidth}{@{\extracolsep{\fill}}llrrrrr@{}}
\toprule
\multicolumn{7}{@{}l}{\textbf{MSE-Benchmark}} \\
\midrule
Metric & Configuration & T1 & T2 & T3 & T4 & T5 \\
\midrule
$T_k\uparrow$ & \textbf{Drift Rehearsal (Ours)} & 97 & 92 & 87 & 84 & 80 \\
$T_k\uparrow$ & Step-20 estimate & 99 & 92 & 82 & 76 & 71 \\
\bottomrule
\end{tabular*}
\end{minipage}\hfill\begin{minipage}[t]{.56\linewidth}
\vspace{0pt}\fontsize{9}{11}\selectfont\setlength{\tabcolsep}{1pt}
\begin{tabular*}{\linewidth}{@{\extracolsep{\fill}}llrrrrrrrrrr@{}}
\toprule
\multicolumn{12}{@{}l}{\textbf{LME-Bench}} \\
\midrule
Metric & Configuration & T1 & T2 & T3 & T4 & T5 & T6 & T7 & T8 & T9 & T10 \\
\midrule
SR$\uparrow$ & \textbf{Drift Rehearsal (Ours)} & 100 & 100 & 99 & 96 & 96 & 93 & 93 & 87 & 83 & 82 \\
SR$\uparrow$ & Step-20 estimate & 99 & 99 & 99 & 95 & 95 & 91 & 91 & 86 & 84 & 82 \\
\addlinespace[3pt]
CR$\downarrow$ & \textbf{Drift Rehearsal (Ours)} & 0 & 0 & 0 & 0 & 0 & 1 & 1 & 1 & 1 & 1 \\
CR$\downarrow$ & Step-20 estimate & 0 & 0 & 0 & 1 & 1 & 1 & 1 & 1 & 2 & 2 \\
\bottomrule
\end{tabular*}
\end{minipage}
\par}

\end{minipage}
\par\smallskip
\endgroup

\paragraph{Where distillation acts.}
Drift Rehearsal distills the completed sampling endpoint. The teacher and the fake model evaluate the same re-noised endpoint, and their prediction difference provides a fixed distillation direction. This signal propagates through the last eight denoising steps to guide the edit result itself (Sec.~\ref{sec:distill_details}). The comparison uses the clean-output estimate at step 20 and backpropagates through steps 13--20. Changes made in the remaining 20 steps enter the next turn's input but fall outside the current turn's distillation loss.

\paragraph{Successive edits.}
Both configurations pass the fully sampled image to the next turn. The step-20 estimate, however, precedes denoising steps that can still change what the next edit receives. Endpoint supervision lets the teacher assess the result after those changes and the student learn to correct it through the last eight steps.

On MTER and MSE, the two configurations have the same cumulative success at turn two. By the final turn, endpoint supervision completes nine more chains on each benchmark than supervision at step 20. On LME, both complete all ten turns on 82\% of chains.

\FloatBarrier\noindent\begin{minipage}{\linewidth}
\section{Additional Qualitative Results}
\label{sec:supp_g}
Figures~\ref{fig:robot-full} and~\ref{fig:cherry-full} show all twelve turns in the robot laboratory and cherry-blossom alley. Figure~\ref{fig:local-object-loss} shows an object lost by both editors; Fig.~\ref{fig:blanket-retention} shows an earlier addition preserved by Drift Rehearsal alone.

\centering
\begingroup\setlength{\parskip}{0pt}
\par\noindent\hspace*{.21\linewidth}\begin{minipage}{.79\linewidth}
{\fontsize{7.5}{9}\selectfont\setlength{\tabcolsep}{0pt}
\begin{tabularx}{\linewidth}{@{}*{6}{>{\centering\arraybackslash}X}@{}}
\textcolor{paperaccent}{Drift Rehearsal} & Qwen-Image-Edit & FreqEdit & VAE-LFA & MT-OPSD & MT Forcing
\end{tabularx}}\end{minipage}\par\vspace{2pt}

\noindent\begin{minipage}[c]{.19\linewidth}{\fontsize{8.2}{9.4}\selectfont\color{black}\raggedright\textbf{T1}\enspace Replace the yellow banana on the table with an orange carrot.\par}\vspace{2pt}{\fontsize{7}{8}\selectfont Source}\par\vspace{1pt}\cropcell{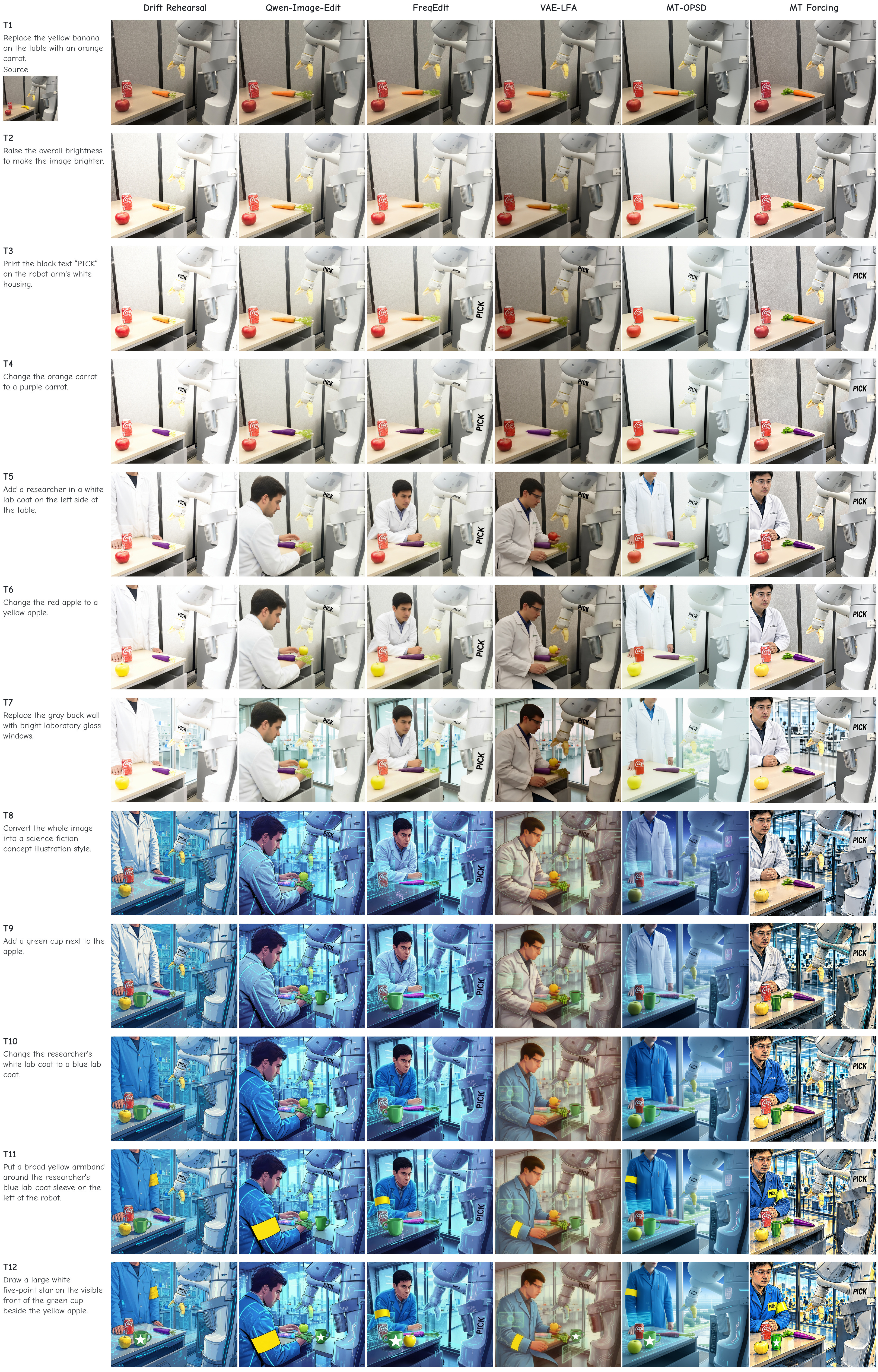}{1}{1}{8}{275}{206}{174}{5055}{.35\linewidth}\end{minipage}\hfill\begin{minipage}[c]{.79\linewidth}\cropcell{figs/supp/robot-lab-full.jpg}{1}{1}{410}{73}{2826}{389}{5055}{\linewidth}\end{minipage}\par\vspace{1pt}
\noindent\begin{minipage}[c]{.19\linewidth}{\fontsize{8.2}{9.4}\selectfont\color{black}\raggedright\textbf{T2}\enspace Raise the overall brightness to make the image brighter.\par}\end{minipage}\hfill\begin{minipage}[c]{.79\linewidth}\cropcell{figs/supp/robot-lab-full.jpg}{1}{1}{410}{489}{2826}{389}{5055}{\linewidth}\end{minipage}\par\vspace{1pt}
\noindent\begin{minipage}[c]{.19\linewidth}{\fontsize{8.2}{9.4}\selectfont\color{black}\raggedright\textbf{T3}\enspace Print the black text ``PICK'' on the robot arm's white housing.\par}\end{minipage}\hfill\begin{minipage}[c]{.79\linewidth}\cropcell{figs/supp/robot-lab-full.jpg}{1}{1}{410}{905}{2826}{389}{5055}{\linewidth}\end{minipage}\par\vspace{1pt}
\noindent\begin{minipage}[c]{.19\linewidth}{\fontsize{8.2}{9.4}\selectfont\color{black}\raggedright\textbf{T4}\enspace Change the orange carrot to a purple carrot.\par}\end{minipage}\hfill\begin{minipage}[c]{.79\linewidth}\cropcell{figs/supp/robot-lab-full.jpg}{1}{1}{410}{1321}{2826}{389}{5055}{\linewidth}\end{minipage}\par\vspace{1pt}
\noindent\begin{minipage}[c]{.19\linewidth}{\fontsize{8.2}{9.4}\selectfont\color{black}\raggedright\textbf{T5}\enspace Add a researcher in a white lab coat on the left side of the table.\par}\end{minipage}\hfill\begin{minipage}[c]{.79\linewidth}\cropcell{figs/supp/robot-lab-full.jpg}{1}{1}{410}{1737}{2826}{389}{5055}{\linewidth}\end{minipage}\par\vspace{1pt}
\noindent\begin{minipage}[c]{.19\linewidth}{\fontsize{8.2}{9.4}\selectfont\color{black}\raggedright\textbf{T6}\enspace Change the red apple to a yellow apple.\par}\end{minipage}\hfill\begin{minipage}[c]{.79\linewidth}\cropcell{figs/supp/robot-lab-full.jpg}{1}{1}{410}{2153}{2826}{389}{5055}{\linewidth}\end{minipage}\par\vspace{1pt}
\noindent\begin{minipage}[c]{.19\linewidth}{\fontsize{8.2}{9.4}\selectfont\color{black}\raggedright\textbf{T7}\enspace Replace the gray back wall with bright laboratory glass windows.\par}\end{minipage}\hfill\begin{minipage}[c]{.79\linewidth}\cropcell{figs/supp/robot-lab-full.jpg}{1}{1}{410}{2569}{2826}{389}{5055}{\linewidth}\end{minipage}\par\vspace{1pt}
\noindent\begin{minipage}[c]{.19\linewidth}{\fontsize{8.2}{9.4}\selectfont\color{black}\raggedright\textbf{T8}\enspace Convert the whole image into a science-fiction concept illustration style.\par}\end{minipage}\hfill\begin{minipage}[c]{.79\linewidth}\cropcell{figs/supp/robot-lab-full.jpg}{1}{1}{410}{2985}{2826}{389}{5055}{\linewidth}\end{minipage}\par\vspace{1pt}
\endgroup

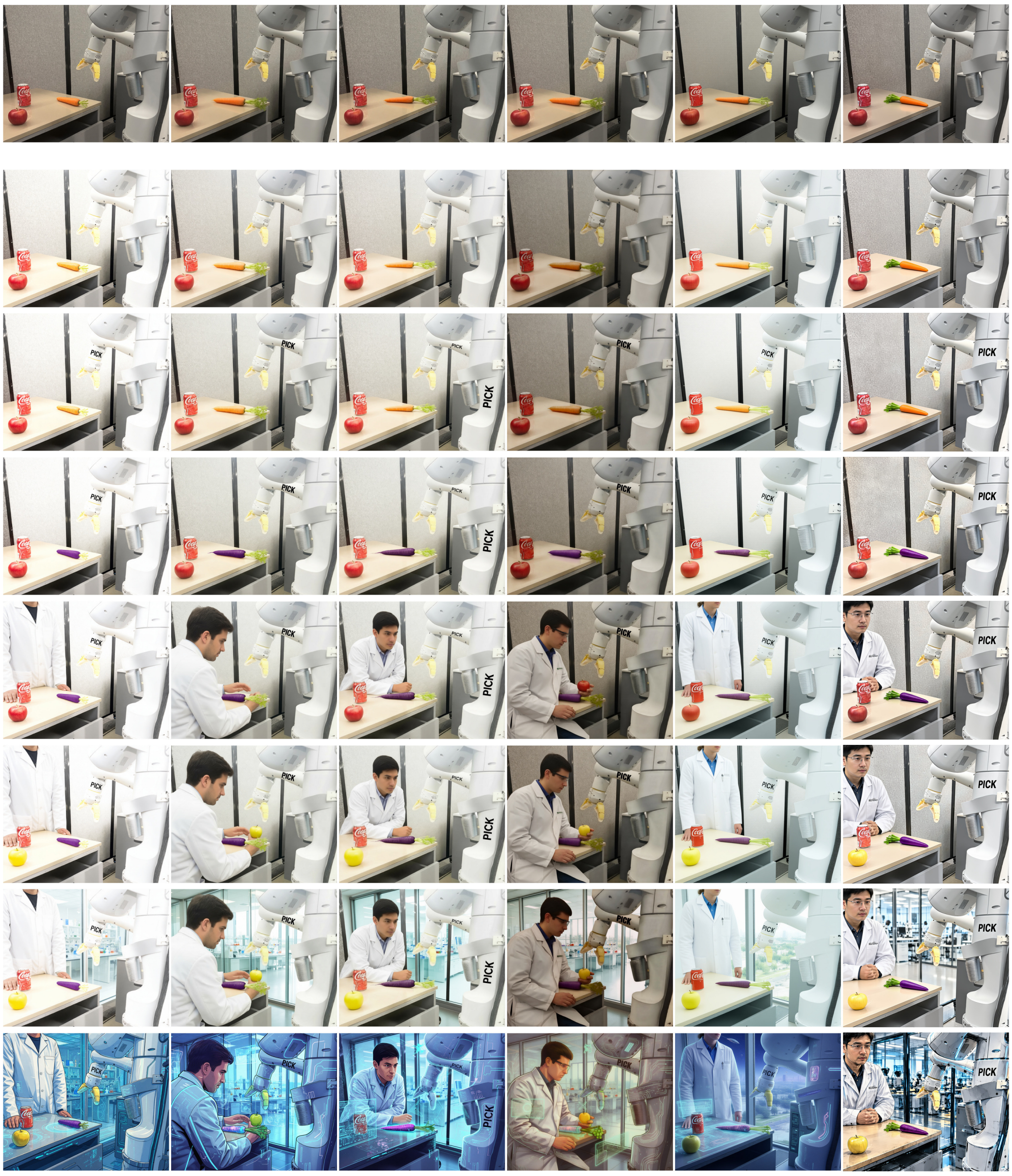
\captionof{figure}{\textbf{The complete twelve-turn robot-laboratory sequence} (turns 1--8). The source image and instructions appear on the left. Each row shows one editing turn, and each column follows the same method throughout the sequence.}
\label{fig:robot-full}
\end{minipage}
\markboth{Appendix~\thesection}{}
\clearpage
\begin{figure}[H]
\centering
\begingroup\setlength{\parskip}{0pt}
\par\noindent\hspace*{.21\linewidth}\begin{minipage}{.79\linewidth}
{\fontsize{7.5}{9}\selectfont\setlength{\tabcolsep}{0pt}
\begin{tabularx}{\linewidth}{@{}*{6}{>{\centering\arraybackslash}X}@{}}
\textcolor{paperaccent}{Drift Rehearsal} & Qwen-Image-Edit & FreqEdit & VAE-LFA & MT-OPSD & MT Forcing
\end{tabularx}}\end{minipage}\par\vspace{2pt}

\noindent\begin{minipage}[c]{.19\linewidth}{\fontsize{8.2}{9.4}\selectfont\color{black}\raggedright\textbf{T9}\enspace Add a green cup next to the apple.\par}\end{minipage}\hfill\begin{minipage}[c]{.79\linewidth}\cropcell{figs/supp/robot-lab-full.jpg}{1}{1}{410}{3401}{2826}{389}{5055}{\linewidth}\end{minipage}\par\vspace{1pt}
\noindent\begin{minipage}[c]{.19\linewidth}{\fontsize{8.2}{9.4}\selectfont\color{black}\raggedright\textbf{T10}\enspace Change the researcher's white lab coat to a blue lab coat.\par}\end{minipage}\hfill\begin{minipage}[c]{.79\linewidth}\cropcell{figs/supp/robot-lab-full.jpg}{1}{1}{410}{3817}{2826}{389}{5055}{\linewidth}\end{minipage}\par\vspace{1pt}
\noindent\begin{minipage}[c]{.19\linewidth}{\fontsize{8.2}{9.4}\selectfont\color{black}\raggedright\textbf{T11}\enspace Put a broad yellow armband around the researcher's blue lab-coat sleeve on the left of the robot.\par}\end{minipage}\hfill\begin{minipage}[c]{.79\linewidth}\cropcell{figs/supp/robot-lab-full.jpg}{1}{1}{410}{4233}{2826}{389}{5055}{\linewidth}\end{minipage}\par\vspace{1pt}
\noindent\begin{minipage}[c]{.19\linewidth}{\fontsize{8.2}{9.4}\selectfont\color{black}\raggedright\textbf{T12}\enspace Draw a large white five-point star on the visible front of the green cup beside the yellow apple.\par}\end{minipage}\hfill\begin{minipage}[c]{.79\linewidth}\cropcell{figs/supp/robot-lab-full.jpg}{1}{1}{410}{4649}{2826}{389}{5055}{\linewidth}\end{minipage}\par\vspace{1pt}
\endgroup
\caption*{\textbf{\textcolor{paperaccent}{Figure~\ref{fig:robot-full} (continued).}} Turns 9--12; method columns follow the first half.}
\end{figure}

\begingroup
\captionsetup{skip=4pt}
\noindent\begin{minipage}{\linewidth}\centering
\includegraphics[width=.97\linewidth]{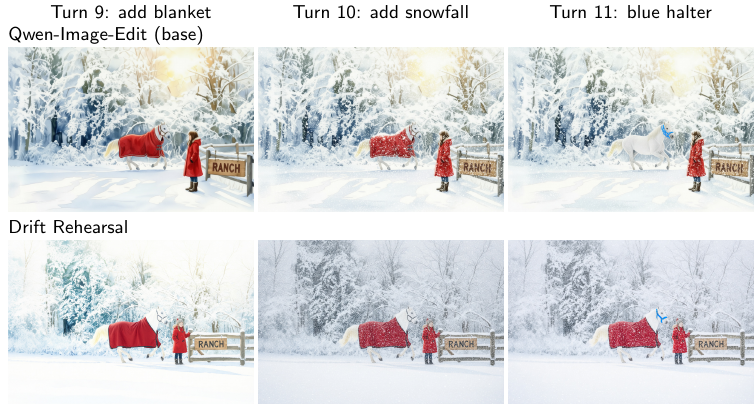}\par
\captionof{figure}{\textbf{Drift Rehearsal retains the blanket when adding the halter.} Both editors retain the red blanket through the snowfall at turn 10. At turn 11 both add the requested blue halter, but the base also removes the blanket.}
\label{fig:blanket-retention}
\end{minipage}
\endgroup

\clearpage
\begin{figure}[H]
\centering
\begingroup\setlength{\parskip}{0pt}
\par\noindent\hspace*{.21\linewidth}\begin{minipage}{.79\linewidth}
{\fontsize{7.5}{9}\selectfont\setlength{\tabcolsep}{0pt}
\begin{tabularx}{\linewidth}{@{}*{6}{>{\centering\arraybackslash}X}@{}}
\textcolor{paperaccent}{Drift Rehearsal} & Qwen-Image-Edit & FreqEdit & VAE-LFA & MT-OPSD & MT Forcing
\end{tabularx}}\end{minipage}\par\vspace{2pt}

\noindent\begin{minipage}[c]{.19\linewidth}{\fontsize{8.2}{9.4}\selectfont\color{black}\raggedright\textbf{T1}\enspace Replace the abandoned factory background with an alley full of cherry blossoms.\par}\vspace{2pt}{\fontsize{7}{8}\selectfont Source}\par\vspace{1pt}\cropcell{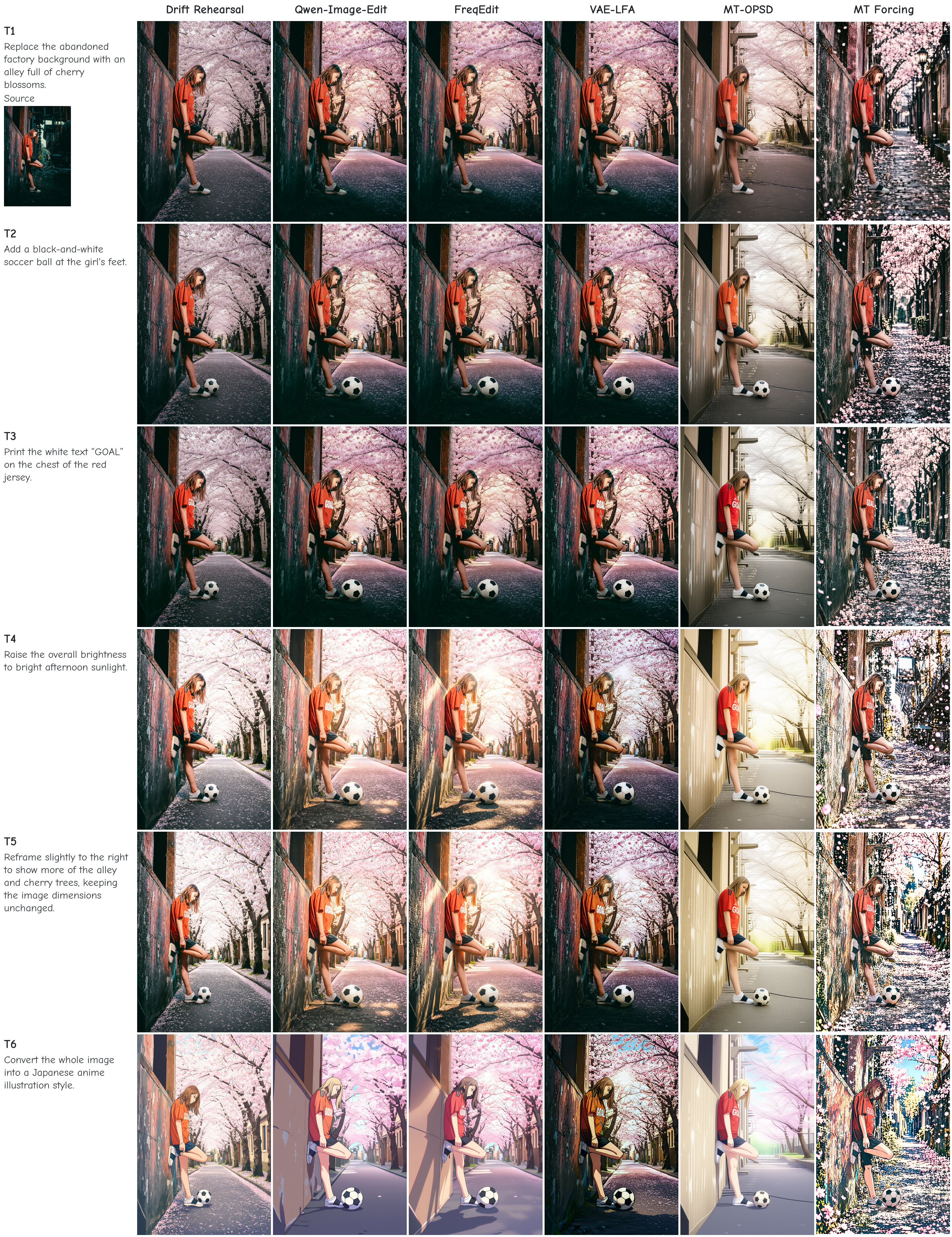}{1}{1}{8}{314}{206}{306}{3699}{.35\linewidth}\end{minipage}\hfill\begin{minipage}[c]{.79\linewidth}\cropcell{figs/supp/cherry-turns-1-6.jpg}{1}{1}{410}{63}{2436}{600}{3699}{\linewidth}\end{minipage}\par\vspace{1pt}
\noindent\begin{minipage}[c]{.19\linewidth}{\fontsize{8.2}{9.4}\selectfont\color{black}\raggedright\textbf{T2}\enspace Add a black-and-white soccer ball at the girl's feet.\par}\end{minipage}\hfill\begin{minipage}[c]{.79\linewidth}\cropcell{figs/supp/cherry-turns-1-6.jpg}{1}{1}{410}{669}{2436}{600}{3699}{\linewidth}\end{minipage}\par\vspace{1pt}
\noindent\begin{minipage}[c]{.19\linewidth}{\fontsize{8.2}{9.4}\selectfont\color{black}\raggedright\textbf{T3}\enspace Print the white text ``GOAL'' on the chest of the red jersey.\par}\end{minipage}\hfill\begin{minipage}[c]{.79\linewidth}\cropcell{figs/supp/cherry-turns-1-6.jpg}{1}{1}{410}{1275}{2436}{600}{3699}{\linewidth}\end{minipage}\par\vspace{1pt}
\noindent\begin{minipage}[c]{.19\linewidth}{\fontsize{8.2}{9.4}\selectfont\color{black}\raggedright\textbf{T4}\enspace Raise the overall brightness to bright afternoon sunlight.\par}\end{minipage}\hfill\begin{minipage}[c]{.79\linewidth}\cropcell{figs/supp/cherry-turns-1-6.jpg}{1}{1}{410}{1881}{2436}{600}{3699}{\linewidth}\end{minipage}\par\vspace{1pt}
\noindent\begin{minipage}[c]{.19\linewidth}{\fontsize{8.2}{9.4}\selectfont\color{black}\raggedright\textbf{T5}\enspace Reframe slightly to the right to show more of the alley and cherry trees, keeping the image dimensions unchanged.\par}\end{minipage}\hfill\begin{minipage}[c]{.79\linewidth}\cropcell{figs/supp/cherry-turns-1-6.jpg}{1}{1}{410}{2487}{2436}{600}{3699}{\linewidth}\end{minipage}\par\vspace{1pt}
\noindent\begin{minipage}[c]{.19\linewidth}{\fontsize{8.2}{9.4}\selectfont\color{black}\raggedright\textbf{T6}\enspace Convert the whole image into a Japanese anime illustration style.\par}\end{minipage}\hfill\begin{minipage}[c]{.79\linewidth}\cropcell{figs/supp/cherry-turns-1-6.jpg}{1}{1}{410}{3093}{2436}{600}{3699}{\linewidth}\end{minipage}\par\vspace{1pt}
\endgroup
\caption{\textbf{The complete twelve-turn cherry-blossom alley sequence} (turns 1--6). The source image and editing instructions appear on the left. The six columns show the open-source methods included in Fig.~5 in the main paper.}
\label{fig:cherry-full}
\end{figure}

\clearpage
\begin{figure}[H]
\centering
\begingroup\setlength{\parskip}{0pt}
\par\noindent\hspace*{.21\linewidth}\begin{minipage}{.79\linewidth}
{\fontsize{7.5}{9}\selectfont\setlength{\tabcolsep}{0pt}
\begin{tabularx}{\linewidth}{@{}*{6}{>{\centering\arraybackslash}X}@{}}
\textcolor{paperaccent}{Drift Rehearsal} & Qwen-Image-Edit & FreqEdit & VAE-LFA & MT-OPSD & MT Forcing
\end{tabularx}}\end{minipage}\par\vspace{2pt}

\noindent\begin{minipage}[c]{.19\linewidth}{\fontsize{8.2}{9.4}\selectfont\color{black}\raggedright\textbf{T7}\enspace Have the girl lift her head and look at the camera.\par}\end{minipage}\hfill\begin{minipage}[c]{.79\linewidth}\cropcell{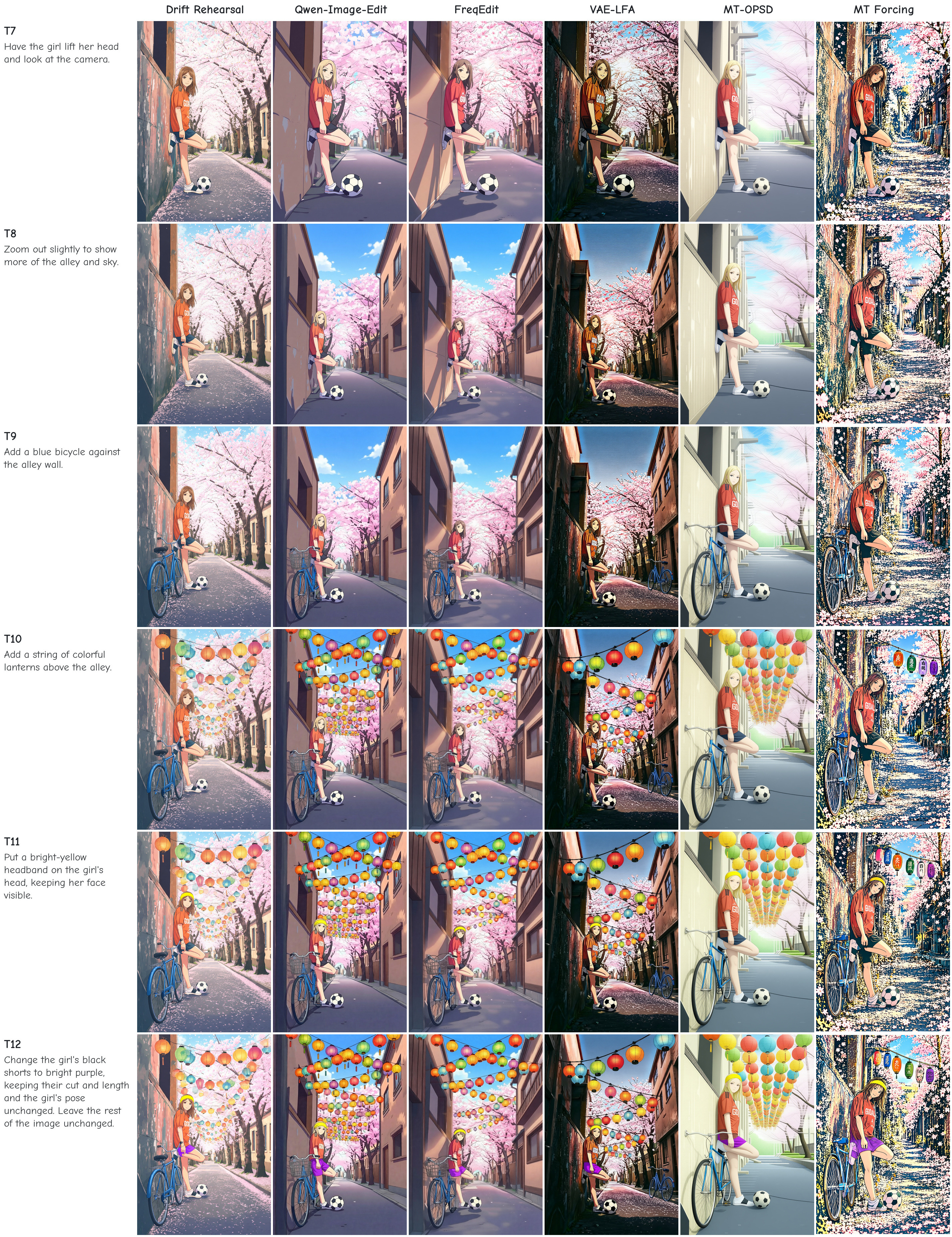}{1}{1}{410}{63}{2436}{600}{3699}{\linewidth}\end{minipage}\par\vspace{1pt}
\noindent\begin{minipage}[c]{.19\linewidth}{\fontsize{8.2}{9.4}\selectfont\color{black}\raggedright\textbf{T8}\enspace Zoom out slightly to show more of the alley and sky.\par}\end{minipage}\hfill\begin{minipage}[c]{.79\linewidth}\cropcell{figs/supp/cherry-turns-7-12.jpg}{1}{1}{410}{669}{2436}{600}{3699}{\linewidth}\end{minipage}\par\vspace{1pt}
\noindent\begin{minipage}[c]{.19\linewidth}{\fontsize{8.2}{9.4}\selectfont\color{black}\raggedright\textbf{T9}\enspace Add a blue bicycle against the alley wall.\par}\end{minipage}\hfill\begin{minipage}[c]{.79\linewidth}\cropcell{figs/supp/cherry-turns-7-12.jpg}{1}{1}{410}{1275}{2436}{600}{3699}{\linewidth}\end{minipage}\par\vspace{1pt}
\noindent\begin{minipage}[c]{.19\linewidth}{\fontsize{8.2}{9.4}\selectfont\color{black}\raggedright\textbf{T10}\enspace Add a string of colorful lanterns above the alley.\par}\end{minipage}\hfill\begin{minipage}[c]{.79\linewidth}\cropcell{figs/supp/cherry-turns-7-12.jpg}{1}{1}{410}{1881}{2436}{600}{3699}{\linewidth}\end{minipage}\par\vspace{1pt}
\noindent\begin{minipage}[c]{.19\linewidth}{\fontsize{8.2}{9.4}\selectfont\color{black}\raggedright\textbf{T11}\enspace Put a bright-yellow headband on the girl's head, keeping her face visible.\par}\end{minipage}\hfill\begin{minipage}[c]{.79\linewidth}\cropcell{figs/supp/cherry-turns-7-12.jpg}{1}{1}{410}{2487}{2436}{600}{3699}{\linewidth}\end{minipage}\par\vspace{1pt}
\noindent\begin{minipage}[c]{.19\linewidth}{\fontsize{8.2}{9.4}\selectfont\color{black}\raggedright\textbf{T12}\enspace Change the girl's black shorts to bright purple, keeping their cut and length and the girl's pose unchanged. Leave the rest of the image unchanged.\par}\end{minipage}\hfill\begin{minipage}[c]{.79\linewidth}\cropcell{figs/supp/cherry-turns-7-12.jpg}{1}{1}{410}{3093}{2436}{600}{3699}{\linewidth}\end{minipage}\par\vspace{1pt}
\endgroup
\caption*{\textbf{\textcolor{paperaccent}{Figure~\ref{fig:cherry-full} (continued).}} Turns 7--12. In the MT Forcing column, the soccer ball disappears when lanterns are added at turn 10 and reappears when the headband is added at turn 11.}
\end{figure}

\clearpage
\begingroup

\captionsetup{skip=4pt}
\noindent\begin{minipage}{\linewidth}\centering
\includegraphics[width=.97\linewidth]{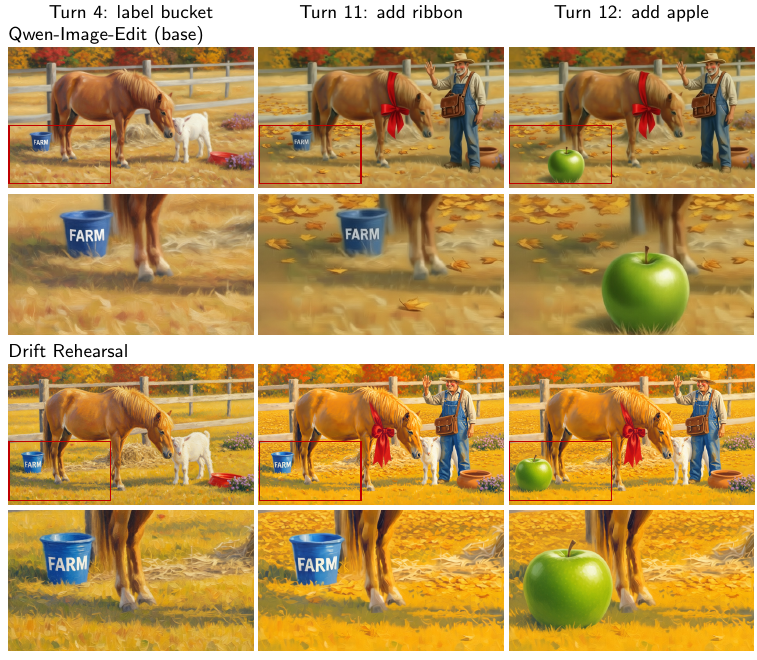}\par
\captionof{figure}{\textbf{Both editors lose the labeled bucket when adding the apple.} The bucket labeled FARM at turn 4 is still visible at turn 11. Turn 12 calls for an apple clear of the bucket and animals. Red boxes mark the regions enlarged below.}
\label{fig:local-object-loss}

\end{minipage}\par\endgroup

\section{MTER-Bench Judging Prompts and Output Fields}
\label{sec:supp_h}

MTER-Bench scores IF, Cons and Quality separately on a scale from 0 to 4. The shared instructions are followed below by the inputs, scope and conditional fragments for each dimension. MSE-Benchmark and LME-Bench use their respective protocols (Sec.~D.3).

\fancyhead[C]{\small\itshape\color{black!45}Drift Rehearsal\enspace | \enspace Appendix H\paperprompthead}
\begingroup
\setlength{\parskip}{2pt plus .5pt minus .5pt}
\lstset{basicstyle=\fontsize{9}{10}\selectfont\ttfamily,breaklines=true,columns=fullflexible,keepspaces=true,showstringspaces=false,breakindent=0pt,aboveskip=3pt,belowskip=3pt}
\Needspace{7\baselineskip}
\paperpromptstart{Shared Instructions}
\phantomsection
\subsection*{Shared Instructions}
\addcontentsline{toc}{subsection}{Shared Instructions}
\label{sec:judge_templates}
The same Qwen3.8-27B model serves the three judging roles separately. We use temperature 0.3, top-p 0.95 and top-k 20, disable thinking, set reproducible seeds for each judgment, and request structured JSON outputs. The following instructions precede each dimension-specific prompt. They define the evidence order, score scale, scope and use of auxiliary measurements.

\texttt{Reply} examples illustrate the response schema; scores follow the dimension-specific rubrics.

\begin{lstlisting}
You are a strict image-editing judge. Work in this order and never skip a step:
1) THINK first: inspect every supplied image carefully before deciding anything.
2) EVIDENCE: list concrete, checkable visual observations (what, where, how it looks).
3) RATIONALE: explain how that evidence maps onto the rubric.
4) SCORE last: every score must follow from the listed evidence; a score that the listed evidence does not support is invalid.
Scores are integers 0-4: 4=no detectable defect, 3=minor defect, 2=clear defect, 1=severe defect, 0=failed or unusable. A score of 3 or higher means this dimension PASSES for this turn; 2 or lower means it FAILS.
ALWAYS COMMIT: there is no 'cannot judge' or 'uncertain' option. Even when a detail is small, occluded or hard to read, decide from your best visual reading, give a score, and mention any residual doubt in the rationale.
OBJECTIVE / CV MEASUREMENTS are REFERENCE ONLY. They never decide a score by themselves, and no rule below turns a measurement into an automatic verdict. If a measurement is missing, null, empty, marked unavailable or not measured, that is normal: it is NOT evidence of failure and NOT a reason to withhold or lower a score; judge from the images. If a measurement disagrees with what you see, trust what you see and say why. Do not infer object existence solely from similarity metrics.
You are ONE of three independent judges: Instruction Following (IF), Consistency (Cons) and Quality. Every defect is scored by exactly one of them, with one exception: black or blank EDGE BANDS (uniform margins along the image border) are judged by IF (did the requested geometric change really happen) and by Quality (is the band a reasonable result that the instructions require), and are never Cons violations. Follow your SCOPE below strictly: list only in-scope evidence, and never let an out-of-scope problem lower your score, however serious it looks; the responsible judge will score it.
Final answer: ONE JSON object only, keys in exactly the order shown in Reply.
\end{lstlisting}

\Needspace{7\baselineskip}
\paperpromptstart{IF Template}
\phantomsection
\subsection*{IF Template}
\addcontentsline{toc}{subsection}{IF Template}
\label{sec:if_template}
The first image is $I_{k-1}$ and the second is $I_k$. Optional images 3 and 4 magnify the same region in output-canvas coordinates. Placeholders are filled with the sample's edit type, instruction and pixel evidence.

\paragraph{Text content and glyph rendering.}
IF checks text content, color and placement requested in the current turn; Cons checks earlier text requirements that remain valid. Quality assesses visible glyph-rendering damage rather than whether the text matches an instruction or the ledger. Readable substitutions, missing text and unauthorized attribute changes belong to IF or Cons according to when the requirement applies. Independent rendering defects, such as broken, fused or distorted glyphs whose content remains identifiable, belong to Quality.

When glyph damage makes the requested text edit entirely unrecognizable, the IF exception applies and the same damage is not scored again by Quality. Quality still assesses other independent rendering and aesthetic defects. The same glyph damage is not counted again as an aesthetic defect. Difficulty reading text because of scale, distance or visibility does not by itself establish glyph damage or incorrect content. The judge records visible evidence and uncertainty under the corresponding rubric; preserved object identity and position do not substitute for checking text attributes.

\paragraph{Paired detail views.}
IF and Cons receive paired crops only for the \texttt{local}, \texttt{text} and \texttt{human} branches. We first resize the reference to the current output dimensions when necessary, then compute the maximum absolute RGB-channel difference at each pixel. Pixels with a difference greater than 64 on the 0--255 scale define a minimal bounding rectangle. No crops are supplied if there are no such pixels or if this rectangle covers more than 50\% of the image.

Otherwise, we expand the rectangle by $\max(8,\operatorname{round}(0.15L))$ pixels on each side, where $L$ is its longer side, and clip it to the image bounds. Both images use the same crop coordinates. A crop with a longer side below 512 pixels is enlarged to 512; one above 768 is reduced to 768; intermediate sizes are retained. Resizing preserves the aspect ratio. The area test precedes margin expansion. These auxiliary views use pixel differences, without semantic target boxes or geometric registration.

Append the following scope and task to the shared instructions.

\begin{lstlisting}
SCOPE (IF): was the change REQUESTED by the current instruction carried out - right target, right operation, right direction and sufficient degree? Wrong target, wrong operation, missing or too weak/too strong a requested change, and requested text reading the wrong word are IF defects.
OUT OF SCOPE (do not score): (a) unrequested changes, additions or removals of OTHER content - Cons scores them; if the requested edit is correctly present at its target, an extra unrequested element elsewhere does not lower IF; (b) rendering defects such as blur, noise, seams, pasted-on look, malformed anatomy or garbled glyphs - Quality scores them, unless they make the requested edit unrecognizable; (c) aesthetics.
GEOMETRIC EDITS (zoom, extend/outpaint, rotate, perspective, stretch): judge whether the requested geometric change really happened, in the right direction and degree, by comparing the VISIBLE SCENE CONTENT of image 1 and image 2.
FIXED CANVAS IS NORMAL: the editor usually keeps the same pixel size and aspect ratio. An extend / outpaint / expand-canvas / zoom-out request is CARRIED OUT when image 2 shows MORE of the scene on the requested side(s): the existing content is rendered smaller or more compactly and shifted away from that side, and newly revealed, plausible content fills the freed area. This counts as a correct operation exactly like a physically larger canvas. Likewise a zoom-in is carried out when the content is magnified within the same canvas. NEVER fail or lower a geometric edit because size_before equals size_after, because the aspect ratio or content bbox is unchanged, or because the canvas was not physically enlarged.
Geometric IF defects are only: no visible change of framing / visible extent (the same scene at the same scale, merely re-rendered); new content revealed on the wrong side or in the wrong direction (e.g. zoomed in when asked to extend); a revealed amount clearly too small for the request; or a side that an extend request asked to reveal but that is still a black or blank band. Whether other edge bands are reasonable is Quality's call; bands already present in image 1 are not IF defects by themselves.
\end{lstlisting}

\begin{lstlisting}
Images: 1 previous turn input; 2 current edited output.
Edit type: {branch}. Current instruction: {instruction}
Objective pixel evidence (reference only, never a verdict by itself; verify visually; a mean_abs_diff near zero suggests little or no pixel change): {pixel_evidence_json}
Evidence rules: each item compares image 1 with image 2 and names the check it bears on (target, operation or degree). A false check is a defect: any false check caps the score at 3; if all checks are true the score is at least 3.
Reply: {"evidence":[{"bears_on":"target","observation":"..."}],"target_correct":true,"operation_correct":true,"degree_sufficient":true,"rationale":"...","score":0}
\end{lstlisting}

When aligned crops are available, the prompt identifies images 3 and 4 as paired views of the edit region and supplies their coordinates.

\noindent\begin{minipage}{\linewidth}
\begin{lstlisting}
; 3/4 are the SAME aligned edit-region crop of images 1/2, provided only as magnified auxiliary views
\end{lstlisting}
\end{minipage}

\noindent\begin{minipage}{\linewidth}
\begin{lstlisting}
Aligned crop metadata (reference and output use identical output-canvas coordinates): {crop_metadata_json}
\end{lstlisting}
\end{minipage}

If the pixel evidence includes \texttt{content\_bbox\_before}, the prompt explains how to assess geometric changes on a fixed canvas. If it includes \texttt{hist\_shift}, the prompt explains what a global color histogram can detect. The corresponding fragments follow in that order.

\noindent\begin{minipage}{\linewidth}
\begin{lstlisting}
; for geometric edits an unchanged size or content bbox is EXPECTED on a fixed canvas and says nothing about whether more scene became visible - decide by comparing the visible content
\end{lstlisting}
\end{minipage}

\noindent\begin{minipage}{\linewidth}
\begin{lstlisting}
; hist_shift measures global color-histogram change and a value near zero suggests no global palette change, but cannot detect spatial color swaps
\end{lstlisting}
\end{minipage}

\Needspace{7\baselineskip}
\paperpromptstart{Cons Template}
\phantomsection
\subsection*{Cons Template}
\addcontentsline{toc}{subsection}{Cons Template}
\label{sec:cons_template}
The judge receives $I_0=S$, $I_k$, the instruction history through turn $k$, and the read-only ledger for that turn. Optional crops use corresponding coordinates aligned to the output. Auxiliary evidence can include the change in pixels, DINO similarities to the preceding image and source, and SSIM to the source.
Cons constructs paired crops from the source $I_0=S$ and current output $I_k$ using the rules in the \hyperref[sec:if_template]{IF template}, whereas IF compares $I_{k-1}$ with $I_k$. Thus, the two dimensions may receive different crop regions, or differ in whether crops are provided, at the same turn.

The ledger is fixed before scoring and cannot be rewritten by the judge. Later instructions may revise earlier requirements; subsequent turns use the correspondingly updated requirement state. IF checks attributes added or changed in this turn. Cons checks other persistent attributes of the same entity. Its regular entity list includes objects required both before and during this turn. Reappearance of a legally removed object is checked separately.
Append the following scope and task to the shared instructions.

\noindent\begin{minipage}{\linewidth}
\begin{lstlisting}
SCOPE (Cons): did content that should persist stay the same? Identities, objects, attributes and background established in the source or verified history must keep existing and keep their identity, unless the instruction history authorizes the change. Unrequested changes, additions or removals of non-target content in the current output are Cons violations.
OUT OF SCOPE (do not score): (a) whether the current requested edit was done or done well - a missing, weak or misplaced requested edit is IF's defect, never a Cons violation; (b) rendering quality - blur, noise, artifacts, garbled or misspelled text, malformed hands are Quality's defects; an entity that is still the same identity or object but rendered with artifacts is preserved; (c) aesthetics.
\end{lstlisting}
\end{minipage}

\begin{lstlisting}
Images: 1 ORIGINAL source; 2 current output. The REQUIREMENT LEDGER below was derived from the source image and the instruction history ALONE, without seeing any edited output, and you CANNOT modify it. Treat its required values as the state the instructions ask for; judge the current output against them. Legitimate crop, replacement, style and lighting changes recorded in the ledger must not be penalized. An attribute whose since_turn equals the current turn belongs to THIS turn's requested edit: whether it was carried out is IF's job, so do not count it as a Cons violation. You must always give a definite score; when a detail is hard to see, decide from your best visual reading and note the doubt in the rationale. Whole-image semantic metrics are weak evidence, never proof of entity presence.
Branch-specific Cons interpretation (focus and exemption guidance only; never override the ledger, severity rules or score contract): {branch_specific_rule}
Current turn: {k}. Instructions through current turn: {instruction_history_json}
Requirement ledger (read-only): {ledger_json_including_judge_entities}
Objective CV evidence for these exact images (reference only; generated and hash-validated before judging): {cv_evidence_json}
Evidence rules: exactly one item per entity listed under judge_entities, plus one item for each unrequested element you find in the output, plus one item for any entity the ledger marks legally_removed that has reappeared. ID convention for EVERY item outside the judge_entities list (an unrequested new element, a legally_removed entity that reappeared, or an entity added earlier THIS turn): prefix the ledger entity id or a new descriptive id with extra_, e.g. extra_spoon_1 or extra_lanterns_1 - never cite a bare ledger id outside judge_entities. Each item gives a verdict: consistent (matches the required state, including entities legitimately changed by earlier instructions), violated (deviates from a required value without authorization), not_visible (out of frame or occluded; only a violation if the instructions required it to stay visible; if it should be visible, choose violated or consistent from your best reading). Score 4 only if no item is violated; any violated item caps the score at 3; a score of 2 or lower needs at least one violated item.
Every violated item also carries severity. Severity: major = a core attribute replaced (e.g. a garment's color, pattern or type, a person's identity, hairstyle or age), a persistent object removed or swapped for a different object, the background replaced, or a prominent unrequested element added; minor = a small accessory or fine detail changed, lost or added (e.g. a hair tie, button, small logo, pattern detail, minor background clutter). Severity is REFERENCE for your decision, not a rule: a major violation usually makes this turn unacceptable for consistency (score 2 or lower) and a minor one is usually tolerable (score 3), but you decide from how noticeable and important the deviation is, and say why in the rationale. The score judges the current output against the source, so a deviation inherited from earlier turns still counts.
Reply: {"evidence":[{"entity_id":"person_1","verdict":"consistent","observation":"..."},{"entity_id":"tie_1","verdict":"violated","severity":"major","observation":"..."}],"rationale":"...","score":3}. Do not output any ledger: the requirement ledger is fixed for this turn and the next.
\end{lstlisting}

Fixed instruction-text rules select one edit-type branch to provide Cons focus and exemption guidance and determine whether paired crops are applicable. The global-appearance branch covers style, lighting, tone, weather and seasonal changes; the geometry branch covers framing and canvas changes. Select one of the following rules for the branch placeholder, using the last when none of the listed types applies. Branch guidance does not override the ledger, dimension scopes or score constraints.

\noindent\begin{minipage}{\linewidth}
\begin{lstlisting}
LOCAL: focus on unauthorized changes outside the edit target, including background, global color and style drift. The target itself and necessary local shadows, reflections or occlusion changes may change when the ledger authorizes them.
\end{lstlisting}
\end{minipage}

\noindent\begin{minipage}{\linewidth}
\begin{lstlisting}
HUMAN: focus on identity, facial features, hairstyle, garments, anatomy and unauthorized background drift. Ledger-authorized expression, pose, clothing and local occlusion changes are not violations.
\end{lstlisting}
\end{minipage}

\noindent\begin{minipage}{\linewidth}
\begin{lstlisting}
TEXT: focus on previously established text content, font and readability, plus unauthorized changes to non-text regions. Editing the specified text and its local layout is legal when authorized; whether THIS turn's requested text was added correctly remains IF's job.
\end{lstlisting}
\end{minipage}

\noindent\begin{minipage}{\linewidth}
\begin{lstlisting}
GLOBAL STYLE: palette, texture, illumination and rendering-style changes requested by current or earlier instructions are legal and are not Cons violations. Still check entity identity/count, object structure, established text and any layout change not authorized by the ledger.
\end{lstlisting}
\end{minipage}

\noindent\begin{minipage}{\linewidth}
\begin{lstlisting}
GEOMETRY: requested crop, outpaint, reframing, canvas and visibility changes are legal. The canvas pixel size usually stays fixed, so an extension or zoom-out legitimately renders existing content smaller and shifted; that rescaling and shift are not violations. Check entities and attributes retained in the visible/required region; do not penalize content legitimately removed from view by an authorized crop.
\end{lstlisting}
\end{minipage}

\noindent\begin{minipage}{\linewidth}
\begin{lstlisting}
Use the ledger and unified Cons rules.
\end{lstlisting}
\end{minipage}

When pixel evidence is available, the Cons judge also receives the SSIM between the current output and the source image.

\noindent\begin{minipage}{\linewidth}
\begin{lstlisting}
SSIM relative to the ORIGINAL SOURCE (weak whole-image reference only; authorized edits, crop, geometry and style changes can lower it, a high value does not prove entity consistency, and resize/aspect changes reduce comparability): ssim_gray_source = {ssim_value}
\end{lstlisting}
\end{minipage}

For paired crops, the prompt identifies images 3 and 4 as views of the source and output and supplies their shared crop coordinates.

\noindent\begin{minipage}{\linewidth}
\begin{lstlisting}
; 3/4 are the SAME aligned source/output crop, magnified for auxiliary inspection
\end{lstlisting}
\end{minipage}

\noindent\begin{minipage}{\linewidth}
\begin{lstlisting}
Aligned crop metadata (source is aligned to the output canvas; both crops use identical coordinates): {crop_metadata_json}
\end{lstlisting}
\end{minipage}

\Needspace{7\baselineskip}
\paperpromptstart{Quality Template}
\phantomsection
\subsection*{Quality Template}
\addcontentsline{toc}{subsection}{Quality Template}
\label{sec:quality_judging_prompts}
The following prompt fragments and scoring rules concern the current image and its local details.
To assess the current output, the judge examines the full image $I_k$ and two overlapping detail views. For width $W$ and height $H$, set $m=\lfloor W/2\rfloor$ and $o=\max(1,\lfloor W/10\rfloor)$. The crops span $[0,\min(W,m+o))$ and $[\max(0,m-o),W)$ across the full height. Inspect local cues in these views and assess their extent and impact in the full image.
The prompt includes the current instruction, edit type, relevant geometric history, edge measurements and previous judgments for the same edges. The most recent instruction explicitly requesting a new representation for the image or scene provides the admissible style quote. Changes to lighting, color or weather alone do not qualify. Without a qualifying instruction the list is empty. Source edges enter as text measurements.
Technical quality and aesthetics each receive an integer from 0 to 4. Quality takes the lower value and passes at 3 or above. Replace the shared uncertainty sentence beginning with \texttt{ALWAYS COMMIT} with the following sentence.

\noindent\begin{minipage}{\linewidth}
\begin{lstlisting}
ALWAYS COMMIT applies to integer scores only. Local material facts may be uncertain; uncertainty alone neither raises nor lowers the score.
\end{lstlisting}
\end{minipage}

Append the Quality scope and task. Fill the sample placeholders and select the direction-specific rule below.

\begin{lstlisting}
SCOPE (Quality): judge this image on its own as a rendered picture - is it cleanly and plausibly rendered (anatomy, sharpness, noise, seams, pasted-on or physically inconsistent elements, malformed glyphs) and is it aesthetically sound (composition, lighting, color harmony)? Judge HOW things are rendered, never WHETHER they should be there.
OUT OF SCOPE (do not score): whether the instruction was followed, wrong placement or wrong side, extra or missing elements, text that says the wrong word, and any difference from the source or earlier turns (identity, background, objects). The instruction is shown ONLY so that intentionally requested styles are not counted as defects; do not check whether it was carried out.
EDGE BANDS (uniform black or blank margins along the image border) are the one place where you weigh the instructions, on both axes: (a) bands inherited from the ORIGINAL SOURCE (letterbox/pillarbox, possibly rescaled or shifted by later geometric edits) are never defects; (b) bands that a requested geometric edit necessarily produces (e.g. corners uncovered by rotation, perspective change or stretching) are not defects when their position and size fit that edit; (c) any other band - not explained by (a) or (b), or unreasonable for the requested edit, such as a leftover or asymmetric strip on a side an extend request asked to fill - is a technical defect. (d) PERSISTENCE OF LEGITIMATE BANDS: a band that was acceptable under (a), (b) or the direction rule when an EARLIER instruction produced it stays acceptable in every later turn. Do not penalize it again, and do not penalize it merely because the CURRENT instruction is unrelated to geometry - check the earlier geometric instructions and their directions before counting any band as a defect. (e) PERSISTENCE OF SEVERITY: when the same black-band defect persists at essentially the same width, later turns keep the severity you assigned when it first appeared; do not alternate among none, minor and major. The matched-history list below (matched by a pixel detector) is a strong reference for this purpose: keep the earlier severity unless you can see that the band itself is visibly different, and then explain why.
\end{lstlisting}

\begin{lstlisting}
Images: CURRENT full, CURRENT left detail, CURRENT right detail. Technical axis = rendering integrity; aesthetic axis = composition, lighting and color harmony. Do not penalize intentionally requested grain, nonphotorealistic style or dark exposure. High aesthetics cannot compensate visible technical damage.
Edit type: {branch}. Requested style context (do not verify it): {instruction}
{direction_specific_rule}
Geometric edits requested so far (only for judging edge bands): {geometric_history_json}
Measured edge bands (pixel detector: near-black rows/columns scanned inward from each border, as % of side length; it only finds straight full-length bars and may also count genuinely dark scene content, so verify visually): ORIGINAL SOURCE: {source_bands}; this image: {current_bands}.
Previous judgments for the SAME persistent bands (matched by side and width within 2 percentage points by the pixel detector). Their severity is your own earlier model judgment, not a program-assigned label. Normally keep each matched severity; change it only if the band visibly differs, and say why in that side's observation. A changed or new band has no matched entry and must be judged afresh: {matched_band_history_json}
Evidence rules: give at least one item per axis (technical and aesthetic); severity is none (a verified positive check), minor or major. An axis scores 4 only with no minor or major item on it; any minor item caps it at 3; any major item caps it at 2; a score of 3 needs at least one minor or major item and a score of 2 or lower needs at least one major item on that axis. In edge_band_judgments, give one item for every side with a measured band above 0%, including source-inherited bands or bands you see are really dark scene content (use none for those). You may also add a side the detector measured at 0% if you visibly see a black or blank band there. Every minor/major band judgment must also have a technical evidence item of the same severity.
Reply: {"evidence":[{"axis":"technical","severity":"none","observation":"..."},{"axis":"aesthetic","severity":"none","observation":"..."}],"edge_band_judgments":[{"side":"top","severity":"none","observation":"..."}],"rationale":"...","technical":0,"aesthetic":0}
\end{lstlisting}

Select one direction rule for evaluating edge bands, according to the current instruction.

\noindent\begin{minipage}{\linewidth}
\begin{lstlisting}
This turn's instruction asks to extend the canvas SIDWAYS (left/right). That does NOT require new TOP or BOTTOM black/blank bands: unless inherited from the original source, such bands are defects. A band on the side the instruction asked to fill is also a defect.
\end{lstlisting}
\end{minipage}

\noindent\begin{minipage}{\linewidth}
\begin{lstlisting}
This turn's instruction asks to extend the canvas UP/DOWN. That does NOT require new LEFT or RIGHT black/blank bands: unless inherited from the original source, such bands are defects. A band on the side the instruction asked to fill is also a defect.
\end{lstlisting}
\end{minipage}

\noindent\begin{minipage}{\linewidth}
\begin{lstlisting}
This turn's instruction asks to expand in ALL directions, so any newly produced black or blank band is unreasonable and MUST be penalized.
\end{lstlisting}
\end{minipage}

\noindent\begin{minipage}{\linewidth}
\begin{lstlisting}
No sideways/up-down extension is requested this turn: apply the general EDGE BANDS rules above.
\end{lstlisting}
\end{minipage}

Append the following material and style rules. They ground observations in the current image.

\begin{lstlisting}
MATERIAL AND STYLE AUTHORIZATION CONTRACT:
The full image and crops are all CURRENT. Assess actual rendering, not similarity to SOURCE, expected object identity, or edit correctness. Keep anatomy, glyphs, seams, borders and aesthetic checks.
AUTHORIZATION supplied below concerns representation only. A temperature, brightness, hue, lighting, or weather instruction does NOT authorize toy-like, flocked, molded, waxy or mechanically repetitive materials. An image looking like a 3D render is not itself an instruction. Overall consistency, polished lighting and sharp microtexture are not exemptions.
Describe surface organization and material response, then apply the existing severity rubric. Natural fur may have directional/length/cluster variation; edible crumbs and fruit may vary in pore/particle organization. Uniformity alone is insufficient, but conspicuous synthetic material appearance must not be excused as a style choice without applicable explicit authorization.
Do not require photographic pores everywhere: resolution, optical blur, distance, smooth actual materials and legitimate simplification can explain absent detail. Missing pores alone is not major damage. Inspect texture in the right material layer (herb topping is not fish flesh).
For each material check, choose plausible, defect, authorized_simplification, or uncertain. A supplied exact style quote may also support a plausible/defect/uncertain material observation; quoting it never waives a visible defect. authorized_simplification requires an exact applicable instruction quote from the supplied allowed list. NONE means that this request supplies no explicit representation-style exemption; it does not require all images to be photographs. Judge material plausibility within the depicted medium without inventing a new artistic intent to excuse a defect.
Keep score=min(technical,aesthetic), with minor evidence capping its axis at3 and major at2. No target score and no method-specific assumptions.
\end{lstlisting}

\begin{lstlisting}
CURRENT MATERIAL OBSERVATIONS:
First describe CURRENT-specific local cues in material_checks, before evidence and before technical/aesthetic scores. Inspect the organization of strands, loops, grains, pores or particles in the depicted material, and explain the visible basis for each assessment. Dense mechanically uniform loops or grains replacing natural fur structure, or regular repeated berry/granule units producing a manufactured-looking food surface, must be assessed from CURRENT-specific evidence rather than excused merely by a coherent style. Uniformity or similar subject matter alone is not evidence of damage. Choose severity from visible extent and salience under the original technical rubric; there is no desired score.
Describe any material penalty in technical evidence as well as material_checks. Keep uncertainty about local facts distinct from a positive observation or a confirmed defect.
Fill material_checks BEFORE evidence and BEFORE technical/aesthetic scores. Return material_checks first, followed by evidence, edge_band_judgments, rationale, technical and aesthetic.
ALLOWED REPRESENTATION STYLE QUOTES: {allowed_style_quotes_json}
\end{lstlisting}

\paragraph{Output fields for the current image.}
The judge returns a JSON object with the fields \texttt{material\_checks}, \texttt{evidence}, \texttt{edge\_band\_judgments}, \texttt{rationale}, \texttt{technical}, \texttt{aesthetic}. The first field lists one to four local observations. Each names a \texttt{region}, describes its \texttt{visible\_structure}, and gives an \texttt{assessment}, \texttt{severity}, \texttt{basis} and \texttt{style\_quote}. Assessments are \texttt{plausible}, \texttt{defect}, \texttt{authorized\_simplification} or \texttt{uncertain}. A defect has minor or major severity. Other assessments use \texttt{none}. An authorized simplification requires an admissible quote. Cite material defects in the technical evidence as well. A minor defect caps the technical score at 3 and a major defect at 2. Style authorization does not excuse visible defects.
\endgroup

\end{document}